%% file: main_arxiv.tex
\def\qcoverarxiv{}
\pdfoutput=1
\documentclass[11pt]{article}

\ifdefined\qcoverarxiv
  \usepackage[preprint]{acl}
\else
  \usepackage[review]{acl}
  \ifdefined\pdfsuppressptexinfo \pdfsuppressptexinfo=-1 \fi
  \makeatletter
  \@ifpackageloaded{lineno}{%
    \IfFormatAtLeastTF{2025-06-01}{%
      \RemoveFromHook{build/column/before}[lineno]%
      \AtBeginDocument{%
        \def\@LN@makecol{%
          \@LN@orig@makecol
          \setbox\@outputbox\vbox{%
            \boxmaxdepth\@maxdepth
            \protected@write\@auxout{}{\string\def\string\@LN@column{\if@firstcolumn1\else2\fi}}%
            \box\@outputbox}}%
        \if@twocolumn\let\@makecol\@LN@makecol\fi}%
    }{}%
  }{}
  \makeatother
\fi
\usepackage{times}
\usepackage{latexsym}
\usepackage[T1]{fontenc}
\usepackage[utf8]{inputenc}
\usepackage{microtype}
\usepackage{inconsolata}
\usepackage{graphicx}
\usepackage{booktabs}
\usepackage{amsmath}
\usepackage{amssymb}
\usepackage{amsthm}
\usepackage{algorithm}
\usepackage{algpseudocode}

\usepackage{multirow}
\usepackage{colortbl}
\usepackage{hhline}
\usepackage{listings}  %
\usepackage[skins]{tcolorbox}  %
\definecolor{prompttitle}{RGB}{70,70,70}
\definecolor{promptblue}{RGB}{31,78,180}
\definecolor{promptorange}{RGB}{204,95,0}
\definecolor{promptgray}{gray}{0.93}
\newcommand{\promptvar}[1]{\textcolor{promptblue}{\textbf{\{#1\}}}}   %
\newcommand{\prompttag}[1]{\textcolor{promptorange}{\ttfamily #1}}    %
\newcommand{\promptrole}[1]{\par\vspace{2pt}\noindent\textbf{#1}\par}
\NewDocumentEnvironment{promptbox}{m O{\footnotesize}}
  {\begin{tcolorbox}[enhanced, title={#1}, fonttitle=\bfseries\small, colbacktitle=prompttitle, coltitle=white,
    colframe=prompttitle, colback=white, arc=2mm, boxrule=0.6pt, left=2mm, right=2mm, top=1mm, bottom=1mm,
    middle=1mm, segmentation style={dashed, prompttitle}, fontupper=#2, fontlower=#2]}
  {\end{tcolorbox}}
\lstdefinestyle{prompt}{columns=fullflexible, keepspaces=true, breaklines=true, breakatwhitespace=true,
  breakindent=0pt, breakautoindent=false, aboveskip=0pt, belowskip=2pt, showstringspaces=false, upquote=true,
  basicstyle=\rmfamily, escapeinside=``, literate={-}{{-}}1 {*}{{*}}1}
\lstdefinestyle{promptoutput}{style=prompt, basicstyle=\ttfamily, backgroundcolor=\color{promptgray}}
\usepackage{enumitem}  %
\definecolor{headergray}{HTML}{E6E6E6}
\definecolor{qbaserow}{HTML}{F3F8F9}  %
\definecolor{graphrefinerow}{HTML}{E8F1F3}  %
\definecolor{oursrow}{HTML}{CFE2E6}
\definecolor{appendixred}{RGB}{214,40,40}  %
\definecolor{blockbeige}{HTML}{F3EBD9}  %

\theoremstyle{plain}
\newtheorem{theorem}{Theorem}
\newtheorem{lemma}[theorem]{Lemma}
\newtheorem{proposition}[theorem]{Proposition}
\newtheorem{corollary}[theorem]{Corollary}
\theoremstyle{definition}

\input{macros}

\newcommand{\TBD}[1]{\textcolor{red}{\textbf{TBD}}}

\makeatletter
\AddToHook{env/thebibliography/begin}{\let\@noitemerr\relax}
\makeatother

\title{QCover: Coverage-Guaranteed Query Synthesis for\\Knowledge Self-Improvement}
\author{Yang Wei\textsuperscript{1*}, Haoyu Huang\textsuperscript{1*}, Yisen Gao\textsuperscript{1},
  Jiaxin Bai\textsuperscript{2}, Yangqiu Song\textsuperscript{1\dag} \\
  \textnormal{\textsuperscript{1}HKUST \quad \textsuperscript{2}HKBU} \\
  \textnormal{Hong Kong SAR, China} \\[2pt]
  \href{https://github.com/HKUST-KnowComp/QCover}{%
    \raisebox{-0.12em}{\includegraphics[height=0.94em]{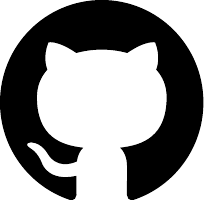}}%
    \kern0.23em\textcolor[HTML]{D21875}{\textnormal{Project}}}}

\begin{document}

\maketitle
\ifdefined\qcoverarxiv
  \begin{NoHyper}  %
  {\renewcommand{\thefootnote}{*}\footnotetext{Equal contribution. Contact: yweicd@connect.ust.hk}}
  {\renewcommand{\thefootnote}{\dag}\footnotetext{Corresponding author: yqsong@ust.hk}}
  \end{NoHyper}
\fi

\input{sections/00_abstract}

\input{sections/01_intro}
\input{sections/02_related}
\input{sections/03_problem}
\input{sections/04_method}

\input{sections/05_setup}
\raggedbottom
\input{sections/07_conclusion}
\input{sections/limitations}

\bibliography{custom}

\appendix
\input{sections/appendix_contents}

\input{sections/appendix}

\end{document}

%% file: macros.tex
\newcommand{\KG}{G}                          %
\newcommand{\w}[1]{w_{#1}}                   %
\newcommand{\corpus}{\mathcal{D}}            %
\newcommand{\prov}[1]{\sigma(#1)}            %
\newcommand{\Qset}{\mathcal{Q}}              %
\newcommand{\budget}{N}                      %
\newcommand{\Eind}[1]{E[#1]}                 %

\newcommand{\hubs}{H}                        %
\newcommand{\Hrel}{\hubs_{\mathrm{rel}}}     %
\newcommand{\Hlit}{\hubs_{\mathrm{lit}}}     %
\newcommand{\Nset}{\mathcal{N}}              %
\newcommand{\Gp}{G'}                         %
\newcommand{\hl}[1]{h(#1)}                   %
\renewcommand{\mp}{m'}                       %
\newcommand{\load}[1]{\mathrm{load}(#1)}     %
\newcommand{\capA}{B}                        %
\newcommand{\capB}{b}                        %
\newcommand{\Pone}{P_1}                      %
\newcommand{\Ptwo}{P_2}                      %
\newcommand{\Cut}[1]{\mathrm{Cut}(#1)}       %
\newcommand{\Cov}[1]{\mathrm{Cov}(#1)}       %
\newcommand{\core}{C}                        %
\newcommand{\Ttot}{T_{\mathrm{tot}}}         %
\newcommand{\wset}[1]{w(#1)}                 %
\newcommand{\TP}{\textsc{TP}}                %
\newcommand{\loadT}[2]{\mathrm{load}_{#1}(#2)} %
\newcommand{\Topt}[1]{T_{\mathrm{opt}}(#1)}  %
\newcommand{\res}[1]{\mathrm{res}(#1)}       %
\newcommand{\Apart}{A}                       %
\newcommand{\Asingle}{A_{\mathrm{single}}}   %
\newcommand{\TreeDP}{\textup{\textsc{TreeDP}}} %
\newcommand{\CovOPT}{\mathrm{Cov}_{\mathrm{OPT}}} %
\newcommand{\coreL}{C_L}                     %

\newcommand{\hb}[1]{h_{\capB}(#1)}           %
\newcommand{\Gpone}{G'_1}                    %
\newcommand{\ctx}[1]{\Pi(#1)}                %
\newcommand{\QS}[1]{\Qset_{#1}}              %

\newcommand{\topk}{k}                        %
\newcommand{\qbase}{DeepRefine}
\newcommand{\ours}{QCover}                   %
\newcommand{\graphrefine}{GraphRefine}       %

\definecolor{insightorange}{RGB}{204,95,0}
\newcounter{insight}
\newcommand{\insight}[2]{\refstepcounter{insight}\label{#1}%
  \paragraph{\textcolor{insightorange}{Insight~\#\theinsight:} \textit{#2}}}

\newcommand{\edits}{\Delta}                  %

%% file: sections/00_abstract.tex
\begin{abstract}
Knowledge bases (KBs), such as knowledge graphs, ground large language models
(LLMs) in knowledge beyond their parameters for retrieval-augmented generation
and agent memory.
Yet LLM-constructed KBs contain defects such as missing and incorrect facts,
which persist and degrade downstream performance.
Source-checking refiners do little for downstream use, while those that target
downstream use depend on external queries, which are scarce, cover only part of
the KB, and are seldom written to expose its defects.
We study knowledge self-improvement, where a deployed KB improves using only
itself and its corpus, and present \ours{}, which refines a KB with synthesized
queries.
\ours{} has three components: (1) a coverage-guaranteed partition that exploits
the near-tree structure of LLM-extracted KBs to divide a KB into regions that fit
one LLM call, with a two-sided bound on their coverage, (2) defect-oriented query
synthesis that targets possibly missing or incorrect facts in each region, and
(3) region-batched refinement that processes all queries of a region in one call,
so refinement takes one batch per region.
Experiments on four benchmarks with four retrievers show that \ours{}
consistently improves downstream performance and outperforms strong baselines on
questions unseen during refinement, while using no benchmark questions for
refinement.
\end{abstract}

%% file: sections/01_intro.tex
\section{Introduction}
\label{sec:intro}

Large language models (LLMs) have shown strong capabilities in
knowledge-intensive tasks, and retrieval-augmented generation (RAG) grounds them
in external knowledge bases (KBs) beyond their parameters
\citep{lewis2020rag,gao2023ragsurvey}.
Graph-based RAG further organizes external knowledge into graph-structured KBs,
such as knowledge graphs (KGs), which explicitly encode the relational and
multi-hop dependencies among facts
\citep{edge2024graphrag,jimenezgutierrez2024hipporag,han2025graphrag}.
Such KBs, which have also become a common form of memory for LLM agents
\citep{yang2026graphmemory}, are typically extracted from a corpus by LLM-based
constructors once and remain static at serving time.

\begin{figure}[t]
  \centering
  \includegraphics[width=\columnwidth]{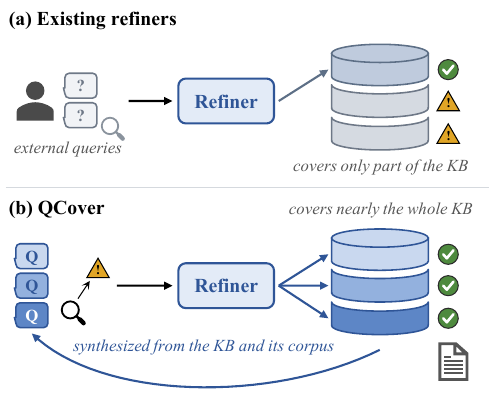}
  \caption{Existing refiners vs.\ \ours{}. (a) Existing refiners rely on external queries, which reach only part of the KB. (b) \ours{} synthesizes queries from the KB and its corpus, each targeting a possibly missing or incorrect fact, and its partition covers over 97\% of the facts of the KB.}
  \label{fig:intro}
\end{figure}

Recent agent memory systems such as Zep~\citep{rasmussen2025zep},
Mem0~\citep{chhikara2025mem0}, and A-Mem~\citep{xu2025amem} update their KBs as
new interactions arrive, and self-evolving agents and models keep improving from
experience and data they generate themselves
\citep{gao2026selfevolving,wang2023selfinstruct,zhao2025absolutezero}.
The KB itself, however, changes only when new documents, interactions, or
queries arrive from outside.

Such KBs often exhibit systematic quality defects, such as missing and
incorrect facts \citep{ghanem2025enhancing,misra2026kgcqual}, which compound and
degrade both retrieval fidelity and end-task performance
\citep{huang2026deeprefine}.
Improving quality at construction time, for example through schema induction or
constructors trained for downstream use
\citep{bai2025autoschemakg,tsang2025autographr1}, requires retraining or
replacing the constructor and rebuilding the KB, which discards any updates
made to the deployed KB, motivating post-construction refinement.
Refiners such as \graphrefine{}~\citep{kim2026graphrefine} check each fact
against its source passage,
which improves faithfulness, yet consistency with the source alone does little
for downstream use.
Refiners such as DeepRefine~\citep{huang2026deeprefine} and
TRAIL~\citep{zhao2025trail} instead refine the KB for downstream tasks, but they
work through queries supplied by users or benchmarks.
This leaves open refinement that targets downstream use yet improves the whole
KB from the KB and its corpus alone, which we term knowledge self-improvement.

Achieving knowledge self-improvement presents two core challenges, the second
arising from the solution to the first.
\textbf{(1) Limited and misaligned external queries}: refiners that target
downstream use can only refine what their queries ask about, yet such queries
are scarce, accumulate only as users ask, and are written to test reasoning,
which seldom exposes the defects of the KB.
The queries of \qbase{} cover only
8.6\% to 27.2\% of the entities of the KB (Figure~\ref{fig:intro}(a)), and
refinement cannot start before any query arrives.
\textbf{(2) Coverage with bounded subgraphs}: once queries are synthesized from
the KB and its corpus instead, they must cover the whole KB, although each query
is synthesized from a region small enough for one LLM call and only a limited
number of calls is affordable. A fact whose entities fall into different regions
is left uncovered, and partitioning the KB into size-bounded regions that cover
as many facts as possible is NP-hard.

To address these challenges, we propose \ours{}, a framework for knowledge
self-improvement that refines a pre-constructed KB with queries synthesized from
the KB and its corpus (Figure~\ref{fig:intro}(b)).
After moving out hub entities, such as general categories and literal values,
most links between entities of an LLM-extracted KB lie in a forest, which \ours{}
partitions exactly by dynamic programming, leaving the remaining core to
recursive spectral bisection. This yields a two-sided bound on coverage.
\ours{} then synthesizes queries for small groups within each region, each
targeting a fact that may be missing or incorrect, and refines the KG with all
queries of a region in a single call.

Our main contributions are as follows:
\begin{itemize}[leftmargin=*,nosep]
\item To the best of our knowledge, \ours{} is the first framework that
synthesizes refinement queries from a KB and its corpus with guaranteed coverage
of the KB, requiring no external queries.
\item We design a three-stage pipeline including \textbf{Coverage-Guaranteed
Partition}, \textbf{Defect-Oriented Query Synthesis}, and \textbf{Region-Batched
Refinement}.
We further formulate query synthesis for refinement as capacitated graph
partitioning and prove a two-sided bound on the coverage of our partition.
\item We conduct experiments on four datasets of factual question answering and
agent memory with four retrievers, showing that \ours{} consistently improves
downstream performance and outperforms strong baselines on questions unseen
during refinement, with gains from both the partition and the synthesized
queries.
\end{itemize}

%% file: sections/02_related.tex
\section{Related Work}
\label{sec:related}

\paragraph{Knowledge base construction and management.}
LLM-based constructors improve KG quality at construction time through schema
induction and canonicalization \citep{zhang2024edc,bai2025autoschemakg}, entity
clustering \citep{mo2025kggen}, or training constructors for downstream use
\citep{tsang2025autographr1}, yet extracted KGs still contain hallucinated facts
and omissions \citep{ghanem2025enhancing,misra2026kgcqual}.
Once built, a KB is either used as a static artifact or, in agent memory systems
\citep{rasmussen2025zep,chhikara2025mem0,xu2025amem}, updated only when new
documents or interactions arrive, while self-evolution has been studied for
agent components such as models and memory, driven by new data and experience
\citep{gao2026selfevolving}.
We study knowledge self-improvement, in which a deployed KB is improved using
only itself and its source corpus.

\paragraph{Knowledge refinement.}
Knowledge refinement aims to mitigate the incompleteness, incorrectness, and
redundancy of KGs \citep{paulheim2017refinement,subagdja2024refining}, and
classical methods complete curated KGs through link prediction
\citep{bordes2013transe,yao2019kgbert,saeedizade2022kgrefiner}.
\citet{dong2025refining} detect and correct noisy triples with LLMs, and
KGER~\citep{maoliniyazi2026kger} with reinforcement learning over KG embeddings.
For KGs extracted by LLMs, \graphrefine{}~\citep{kim2026graphrefine} checks each
triple against its source passage, which improves faithfulness, but consistency
with the source does little for downstream use.
Others refine the KG for downstream tasks through given questions, such as
TRAIL~\citep{zhao2025trail}, which updates a KG while reasoning over questions,
and DeepRefine~\citep{huang2026deeprefine}, which learns refinement policies with
a downstream reward, so their edits stay within what these questions cover.
\ours{} instead synthesizes its queries from the KB and its corpus, over a
partition with guaranteed coverage.

\paragraph{Query synthesis from knowledge sources.}
Queries are commonly synthesized from knowledge sources to evaluate or train
models \citep{petroni2019lama,sun2024headtotail,dai2023promptagator,chen2025graphgen},
and models can even generate training data for themselves
\citep{wang2023selfinstruct,zhao2025absolutezero}.
Closest to our setting, CoEvoKG~\citep{li2026coevokg} generates questions from
KG entity chains to train search agents and writes the verified evidence back to
the KG.
These methods differ from ours in two respects: their queries serve a model, so
any improvement of the knowledge source is a by-product, and they sample the
knowledge source rather than cover it, so even in CoEvoKG the KG improves only
along the sampled chains.

%% file: sections/03_problem.tex
\section{Problem Formulation}
\label{sec:problem}

We use KGs constructed from a corpus as the KBs, and formalize knowledge
self-improvement as synthesizing queries that drive the refinement of a KG.
We treat the KG as an undirected weighted simple graph $\KG=(V,E)$: $V$ is the
set of entities, and each pair of entities linked by at least one triple forms
an edge $e$ whose weight $\w{e}$ is the number of such triples. For an edge set
$X$, we write $\wset{X}=\sum_{e\in X}\w{e}$.
This abstraction drops relation labels and direction, which the partition does
not use. The refiner still receives the original triples.
The KG may be produced from a corpus $\corpus$ by any LLM-based
constructor~\citep{bai2025autoschemakg,tsang2025autographr1}.
\ours{} refines the KG in place: the KG is given, and its constructor is not
rerun.
We keep for each edge $e$ its provenance $\prov{e}\subseteq\corpus$, the
passages its triples were extracted from.

\begin{figure*}[t]
  \centering
  \includegraphics[width=\textwidth]{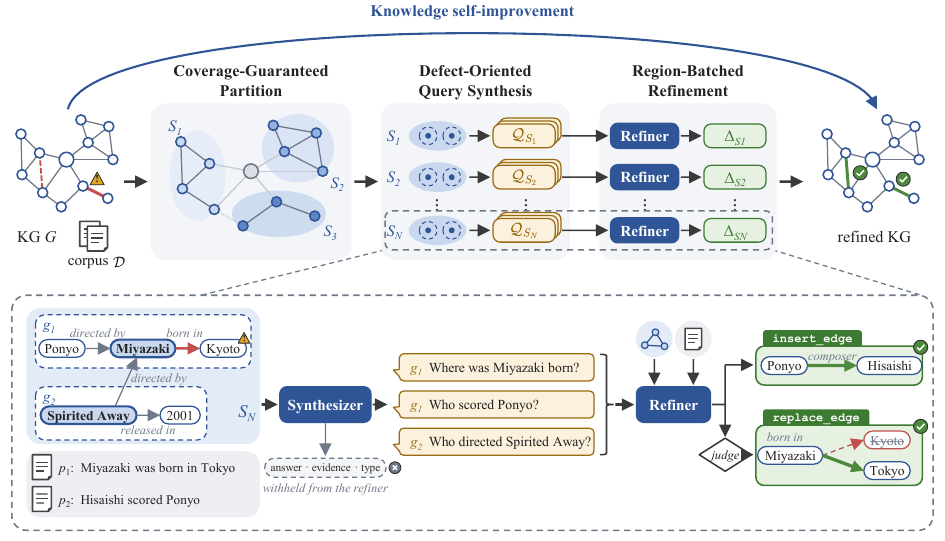}
  \caption{Overview of \ours{}. The KG is partitioned into disjoint regions, each split further into groups. Queries are synthesized per group and processed in one call per region.}
  \label{fig:overview}
\end{figure*}

Each query is synthesized from a subgraph of the KG together with its supporting
passages, and each subgraph is processed in a single LLM call, which bounds its
size.
Covering the KG thus requires a partition $P$ of $V$ into regions, which must be
disjoint so that each entity is examined and edited by exactly one batch.
A region $S$ induces the internal triple set $\Eind{S}$, the edges with both
endpoints in $S$. A triple whose endpoints fall into different regions is left
uncovered, since attaching it to either region would place its other endpoint in
two calls.
We maximize the covered fraction
\begin{gather*}
  \Cov{P}=\frac{\sum_{S\in P}\wset{\Eind{S}}}{\wset{E}}\\
  \text{subject to}\quad
  \load{S}=\wset{\Eind{S}}\le\capA\ \ \forall S\in P,
\end{gather*}
and write $\CovOPT$ for the optimal value.
Each region is the unit of one refinement call (Section~\ref{sec:refine}), so
$\capA$ bounds how much of the KG a call refines, and the number of regions with
queries equals the number of refinement batches. Given a budget $\budget$, we choose $\capA$
so that the number of non-empty regions is as close as possible to $\budget$
(Section~\ref{sec:partition}).
This capacitated graph partitioning problem is NP-hard even with unit weights
and $\capA=3$ (Proposition~\ref{prop:nphard} in Appendix~\ref{app:nphard}), but
LLM-extracted KGs are sparse and nearly tree-structured, which \ours{} exploits.

%% file: sections/04_method.tex
\section{Method}
\label{sec:method}

Figure~\ref{fig:overview} illustrates the three stages of \ours{}.

\subsection{Coverage-Guaranteed Partition}
\label{sec:partition}

Hub entities, such as general categories and literal values, link entities that
are otherwise unrelated.
We therefore fix a hub set $\hubs$ in advance and partition only $\Gp=\KG-\hubs$
(Appendix~\ref{app:hubs}).
A hub triple is charged to the region holding its non-hub endpoint $x$ through
the hub load $\hl{x}$, the number of triples between $x$ and $\hubs$, so the load
of a region becomes $\load{S}=\wset{\Eind{S}}+\sum_{x\in S}\hl{x}$, and the
coverage denominator becomes $\mp$, the number of triples that do not have both
endpoints in $\hubs$.

We then separate the tree-like part of $\Gp$ from the rest, since trees can be
partitioned optimally while the general problem is NP-hard.
Taking the 2-core of $\Gp$ leaves the core $\core$, the part that contains all
cycles, and the other edges form a forest (Appendix~\ref{app:structure}).
Most edges of $\Gp$ lie in the forest: 87.8\% to 96.1\% on the four datasets
(Table~\ref{tab:coverage-practice}).
Each connected component of $\Gp$ whose load exceeds $\capA$, which we call a
large component, is partitioned by dynamic programming on its forest
part~\citep{lukes1974efficient}, which is exact, and by recursive spectral
bisection on its core~\citep{fiedler1973algebraic,pothen1990partitioning}.
The two parts are joined at the core nodes: each core node enters the core
partition together with the forest block left attached to it, so the forest is
cut only where dynamic programming cuts it, and every other cut falls on a core
edge.
Smaller components are packed into regions by first-fit bin packing, which cuts
nothing (Algorithm~\ref{alg:partition} in Appendix~\ref{app:algorithm}).

\raggedbottom
The coverage of the partition is bounded from both sides.
Let $\Ttot=\sum_T\Topt{T}$, where $T$ ranges over the trees solved by dynamic
programming and $\Topt{T}$ is the minimum weight of a cut that splits $T$ into
blocks of load at most $\capA$, and let $\coreL$ be the union of the cores of
the large components.

\begin{theorem}[Two-sided bound]
\label{thm:partition}
Suppose $\hl{x}\le\capA$ for every $x\in V\setminus\hubs$ and the core
partitioner satisfies the capacity condition in Appendix~\ref{app:capcond}, as
recursive spectral bisection does.
Then the output $\Pone$ of the partition satisfies
\begin{align*}
  1-\frac{\Ttot+\wset{E(\coreL)}}{\mp}
  &\le \Cov{\Pone} \le \CovOPT \\
  &\le 1-\frac{\Ttot}{\mp}.
\end{align*}
\end{theorem}
The proof is in Appendix~\ref{app:proof}.
The gap $\wset{E(\coreL)}/\mp$ is between 0.0044 and 0.0916 on the four datasets
(Table~\ref{tab:coverage-practice}).
Removing hubs beforehand shrinks the core, which bounds this gap from above, by
40\% to 97\% (Appendix~\ref{app:hubs}).
The bound thus certifies, before any LLM call, how much of the KG refinement
will cover.
To meet a budget $\budget$, we search $\capA$ upward from $\max_x\hl{x}$, which
satisfies the premise of Theorem~\ref{thm:partition}, and take the value whose
number of non-empty regions is closest to $\budget$.

\subsection{Defect-Oriented Query Synthesis}
\label{sec:querygen}

A single query cannot check a whole region, so we partition each region a second
time into groups, running the same procedure on each of its connected components
with a smaller capacity $\capB$. Components are not packed together, so that no
query mixes unrelated knowledge.
The synthesizer for a group receives the triples and passages of its region,
with the group's own entities and triples marked, and is asked to examine every
entity of the group against the passages and write one question for each missing
or incorrect fact it finds. When it finds none, it writes a coverage question on
the group's anchor, the entity with the most triples in the group
(Appendix~\ref{app:prompts}).
Passages are added with those of the anchors first, up to 1,500 words per region,
which bounds the cost of synthesis (Appendix~\ref{app:second}).
The number of questions per group is not limited, so the density of the query
set is controlled by $\capB$ alone.
We remove verbatim duplicates within a group.
The synthesizer also returns an answer, a supporting passage, and a defect type
for each question, none of which reach the refiner.
The refiner must thus cite its own evidence from the passages, and errors of the
synthesizer do not enter the KG directly.

\subsection{Region-Batched Refinement}
\label{sec:refine}

DeepRefine~\citep{huang2026deeprefine} processes queries one at a time: for each
query, it retrieves a subgraph, judges whether the query is answerable, and edits
the KG.
\ours{} instead uses a prompted LLM without RL training and refines the KG with
all queries of a region in one call.
The call receives the triples of $S$ (its internal edges together with its hub
triples), the region passages $\ctx{S}$, and the query set $\QS{S}$, and returns
a set of edits $\edits_S$ (Appendix~\ref{app:prompts}).
Retrieval and the per-query answerability judgment are dropped, as the partition
already fixes the scope of each call.
Since regions are disjoint, the batches can run in parallel, and their number
equals the number of regions with queries.
The refiner uses two operators: \texttt{insert\_edge()} adds a fact stated in the
passages but absent from the triples, and \texttt{replace\_edge()} rewrites an
existing triple and is accepted only when a separate judgment does not find the
existing triple supported by the passages.
Every edit must cite a passage of $\ctx{S}$ as evidence, and at most
$\min(240,\max(30,n))$ edits are accepted per batch, where $n$ is the number of
queries in the batch (Appendix~\ref{app:refine-details}).

%% file: sections/05_setup.tex
\section{Experiments}
\label{sec:setup}
\label{sec:experiments}

\subsection{Experimental Settings}
\label{sec:settings}

\paragraph{Implementation Details.}
We use DeepSeek-V4.1-Flash~\citep{deepseekai2026deepseekv41flash} for both query
synthesis and refinement. All calls use temperature 0 with reasoning disabled.
Following DeepRefine, we use Qwen3-Embedding-0.6B for vector search and
Llama-3.1-8B-Instruct~\citep{grattafiori2024llama3} as the reader.
We set the number of regions $\budget$ to the number of questions used by
\qbase{} and $\capB=5$. The hub threshold and other settings are given in
Appendix~\ref{app:datasets}.

\paragraph{Baselines and Retrievers.}
We compare \ours{} with the original KG and two refiners.
\qbase{}~\citep{huang2026deeprefine} processes the given questions one at a time
and accumulates edits in question order, with up to three rounds of subgraph
retrieval, including the initial top-10 retrieval.
To separate the effect of the queries from that of the backbone, we run it with
prompts instead of the RL-trained policy, with the same LLM as \ours{} and its
full action space.
It refines the KG on all questions of the seen half, with at most five actions
per question, the default of its official evaluation script.
\graphrefine{}~\citep{kim2026graphrefine} checks each triple against the passage
it was extracted from, and we reimplement it with the same LLM
(Appendix~\ref{app:baselines}).
To test whether the gains hold across retrievers, we use two triple retrievers,
Subgraph Retriever~\citep{bai2025autoschemakg} and
ToG~\citep{sun2024thinkongraph}, and two graph-based text retrievers,
HippoRAG~\citep{jimenezgutierrez2024hipporag} and
HippoRAG2~\citep{jimenezgutierrez2025hipporag2}, all with the implementations and
default settings of the AutoSchemaKG toolkit~\citep{bai2025autoschemakg} and
top-$\topk=10$.
We extend the retrieval settings of DeepRefine with 2-hop subgraphs for
Subgraph, capped at 30,000 tokens, and with top-$\topk=20$ for ToG.

\paragraph{Evaluation Datasets.}
We use three multi-hop QA benchmarks, 2WikiMultihopQA~\citep{ho2020constructing},
HotpotQA~\citep{yang2018hotpotqa}, and MuSiQue~\citep{trivedi2022musique}, whose
corpora are built from the passages of their evaluation questions following
\citet{jimenezgutierrez2024hipporag}.
We use the conversation QA benchmark LOCOMO~\citep{maharana2024locomo},
which evaluates the long-term memory of LLM agents over multi-session dialogues.
For LOCOMO, the corpus consists of the dialogue turns, observations, and session
summaries, and we use 1,000 of its questions.
All KGs are extracted in the AutoSchemaKG triple format (statistics in
Appendix~\ref{app:datasets}).
We split the questions of each dataset into two halves, which play the role of
historical and future queries: \qbase{} refines the KG
with the first, so the second contains only questions unseen during refinement,
while \ours{} uses no benchmark questions during refinement.
We report token-level F1 on each half, and the ablations use all questions.
We average F1 over retrievers for each question and test differences with a
paired permutation test (10,000 permutations).

\subsection{Experimental Results}
\label{sec:main-results}

\input{tables/main_table}

\insight{ins:gains}{\ours{} brings consistent downstream gains in every retrieval
setting, and these gains carry over to unseen questions, whereas the gains of
both baselines on unseen questions are small.}
All three refiners use the same LLM, and \graphrefine{} even examines every
triple, yet their downstream gains differ widely, so the gains depend less on
the backbone or on how much of the KG is checked than on which queries drive
refinement and how it is organized.

As shown in Table~\ref{tab:main}, \ours{} improves the original KG in every
retrieval setting when averaged over the four datasets (significantly in all
settings but HippoRAG2, on both halves, Table~\ref{tab:significance}).
The gains on LOCOMO show that \ours{} also applies to the KG-based
memory of LLM agents.
On average, the gains are larger for triple retrievers than for text retrievers (e.g., 4.9
vs.\ 1.3 points on unseen questions for ToG and HippoRAG2), since \ours{} edits
triples and leaves the passages unchanged. On LOCOMO, they concentrate in triple
retrievers, while HippoRAG changes by less than 0.4 points.

\qbase{} gains up to 14.4 points on the questions it has seen but at most 1.3 on
unseen ones when averaged over the four datasets, and close to zero on
2WikiMultihopQA and HotpotQA, as its edits stay within the subgraphs retrieved
for the given questions and rarely reach the facts that future questions need.
On MuSiQue, \qbase{} also improves unseen questions, by 3.6 points on average,
and \ours{} performs on par with it there.
\graphrefine{} changes F1 by less than one point in most settings on both
halves (Insight~\#\ref{ins:unit}).
\ours{} improves both halves by similar margins and outperforms
both baselines on unseen questions in all six settings, significantly so in all
but HippoRAG2.
As \ours{} uses no benchmark questions during refinement, these gains reflect
improvements to the KG itself rather than to specific questions.

\input{tables/coverage}

\input{tables/reextract}

\insight{ins:coverage}{\ours{}'s gains over DeepRefine come from planned coverage
and defect-oriented queries, whereas refinement driven by historical queries
stays within the part of the KG they ask about.}
Historical queries cover little of the KG, and \qbase{} narrows this coverage
further, as it processes one query per call and edits only the subgraph retrieved
for that query.
\ours{} instead partitions the KG first and synthesizes queries for every group,
so the coverage of the query set is planned rather than incidental.
With a similar number of refinement units, the queries of \qbase{} cover only
8.6\% to 27.2\% of the entities and lead to edits on 1.5\% to 2.1\% of the
entities.
On LOCOMO, they lead to edits on 16.5\% of the entities, as its node
replacements rename entities across all their triples.
The queries of \ours{} cover 59.6\% to 99.4\% of the entities and lead to edits
on 27.6\% to 37.7\% (Table~\ref{tab:coverage-entities}, see also
Table~\ref{tab:coverage-full}).
Historical queries are also written to test reasoning, so even within the part
of the KG they cover, they expose a defect only when it happens to break a
reasoning chain, whereas each query of \ours{} is synthesized to check a fact
that may be missing or incorrect (Appendix~\ref{app:edit-quality}).

As its queries can be synthesized as soon as the KG is built, \ours{} needs no
query history.
Although it synthesizes 30 to 196 times more queries than \qbase{}, batching
them by region keeps the number of refinement units about equal, and since regions are
disjoint, these calls can run in parallel, whereas \qbase{} accumulates edits
question by question and must run sequentially.
As a result, \ours{} takes 0.25 to 0.64 times as long as \qbase{} with 128
parallel calls, including query synthesis (Table~\ref{tab:coverage-entities}).
In total, \ours{} uses 9 to 57 times as many tokens as \qbase{}
(Appendix~\ref{app:cost}).

Planned coverage lets refinement cover most of the KG, and
defect-oriented queries direct it to what needs fixing, which is why the gains
of \ours{} carry over to future queries.
We verify the role of coverage by removing the partition in
Insight~\#\ref{ins:partition}.

\input{tables/ablation}

\insight{ins:unit}{Consistency with the source is not enough: \ours{} refines the
KG so that its queries can be answered, and does so region by region, which
turns its edits into downstream gains.}
\graphrefine{} checks every triple against the passage it was extracted from and
keeps, deletes, fixes, or rewrites it, yet it changes downstream F1 by less than
one point in most settings (Table~\ref{tab:main}).
Checking each triple for consistency with its source thus does little for
downstream use.

The main difference lies in what drives refinement.
\ours{} refines the KG from the perspective of downstream use: each synthesized
query asks something the KG should be able to answer, and the refiner edits the
triples so that they can answer it.
A triple can agree with its source yet leave a question unanswerable, and a fact
stated in the passages may be missing from the triples altogether.
\graphrefine{} revises only the triples that already exist, so it cannot notice
such gaps, whereas the queries of \ours{} point the refiner to them.

The unit of refinement also differs.
Each judgment of \graphrefine{} sees only the document of a single triple, so it
cannot relate facts about the same entity that appear in different documents,
whereas \ours{} passes the triples and passages of a whole region to a single
call, so the refiner can compare facts across documents, with one call per
region instead of one per triple.
We separate the contributions of the queries and of region-level refinement by
removing query synthesis in Insight~\#\ref{ins:queries}.

\insight{ins:reextract}{\ours{} complements knowledge extraction even when both
use the same LLM.}
The original KGs are built by 3B extractors (Appendix~\ref{app:datasets}),
whereas \ours{} uses DeepSeek-V4.1-Flash, so part of its gains could come from
the stronger LLM.
We therefore also build each KG with DeepSeek-V4.1-Flash as the extractor,
keeping the constructor and prompt unchanged. The resulting KGs contain 1.8 to
2.8 times as many triples (Appendix~\ref{app:reextract}).
We apply \ours{} to them with region packing and duplicate handling adapted to
their size (Table~\ref{tab:reextract}).
Changing the extractor alone improves F1 by 6.93 points, more than \ours{} on the
original KGs (4.62).
\ours{} further improves the KGs built by DeepSeek-V4.1-Flash by 1.28 points
($p<0.001$), with gains of 0.98 to 1.59 points on all four datasets.
The gains of \ours{} thus do not come from a stronger LLM alone.

\subsection{Ablation Study}
\label{sec:ablation}

We compare \ours{} with two variants.
\textbf{\ours{} \textit{w/o Query Synthesis}} removes the query synthesis stage,
including the second-level partition, so that each call receives only the
triples and passages of its region (prompt in Appendix~\ref{app:prompts}). Since
group anchors no longer exist, its passages are ordered by the degree of their
title entities.
\textbf{\ours{} \textit{w/o Partition}} replaces the two-level partition with
random connected regions, each grown by breadth-first search from random seeds
until its load reaches $\capA$, with the same number of regions as \ours{}.
Both variants use the same refiner and number of refinement batches as \ours{}.
\ours{} \emph{w/o Query Synthesis} keeps the per-region edit cap of \ours{}, and \ours{} \emph{w/o Partition} applies the same cap formula to
the queries of its own regions (Appendix~\ref{app:edit-budget}).
We report the average of the two triple retrievers on all questions, as they
reflect the changes to the KG most directly (Insight~\#\ref{ins:gains}).
We vary the capacity $\capB$ of the second-level partition, which sets
how many triples each query group covers, to study how the granularity of query
synthesis affects \ours{}.

\insight{ins:partition}{The coverage planned by the partition is essential to
the downstream gains.}
As shown in Table~\ref{tab:ablation}, removing the partition causes the largest
drop, 2.42 points on average and up to 4.98 on HotpotQA.
Random regions cover only 37.4\% to 55.4\% of the triples, against 97.4\% to
99.1\% for \ours{} (Appendix~\ref{app:partition-compare}), and many triples fall
into several regions.
The same budget is thus spent repeatedly on part of the KG, while the rest is
never examined.

\insight{ins:queries}{The synthesized queries direct refinement toward downstream
use.}
As shown in Table~\ref{tab:ablation}, removing query synthesis lowers F1 on all
four datasets, by 1.62 points on average, and the drop is significant over all
questions of the four datasets (paired permutation test, $p<0.001$).
The variant without queries still improves the original KG on all four
datasets, as it refines each region as a whole and can insert facts across
documents.
The synthesized queries add to this gain: each asks what the KG should be able
to answer and serves as an explicit hypothesis about a possibly missing or
incorrect fact of the region.
Under the same edit cap, the refiner without queries proposes 37\% to 67\% as many
edits (Appendix~\ref{app:edit-budget}): the synthesized queries lead it to edits
it would otherwise miss.

\insight{ins:granularity}{A moderate query granularity works best.}
As shown in Figure~\ref{fig:b_sweep} (Appendix~\ref{app:datasets}), the default
$\capB=5$ performs best on both
HotpotQA and 2WikiMultihopQA.
On 2WikiMultihopQA, $\capB=5$ is significantly better than both $\capB=3$ and
$\capB=20$ ($p<0.02$) and than \ours{} \textit{w/o Query Synthesis} ($p<0.01$),
whereas on both datasets $\capB=20$ shows no detectable gain over
\ours{} \textit{w/o Query Synthesis}.
With $\capB=3$, each group covers at most three triples, and its queries show no
detectable gain over \ours{} \textit{w/o Query Synthesis}, as a group this small
leaves the synthesizer little to ask about.
With $\capB=20$, each group spans many entities, and on HotpotQA the synthesized
queries become fewer (81.5k vs.\ 90.9k) and lead to fewer accepted edits,
suggesting that each query is harder to tie to a specific defect.
A group must thus be large enough to yield useful queries, yet small enough for
each query to target a local defect.

%% file: tables/main_table.tex
\begin{table*}[t]
\centering
\scriptsize
\setlength{\tabcolsep}{5.5pt}
\setlength{\aboverulesep}{0pt}\setlength{\belowrulesep}{0pt}
\renewcommand{\arraystretch}{1.15}
\caption{Main results (F1, \%) on seen and unseen questions. The best result within each retriever is in bold and the second best is underlined. Arrows in the Avg.\ columns give the change over the original KG.}
\label{tab:main}
\begin{tabular}{l|cccccc|cc|cc}
\toprule
\rowcolor{headergray} & \multicolumn{6}{c|}{Multi-hop QA} & \multicolumn{2}{c|}{Conversation QA} & \multicolumn{2}{c}{Overall} \\
\hhline{>{\arrayrulecolor{headergray}}-|>{\arrayrulecolor{black}}------|--|--}
\rowcolor{headergray} & \multicolumn{2}{c}{2WikiMultihopQA} & \multicolumn{2}{c}{HotpotQA} & \multicolumn{2}{c|}{MuSiQue} & \multicolumn{2}{c|}{LOCOMO} & \multicolumn{2}{c}{Avg.} \\
\hhline{>{\arrayrulecolor{headergray}}-|>{\arrayrulecolor{black}}------|--|--}
\rowcolor{headergray}\multirow{-3}{*}{Methods} & Seen & Unseen & Seen & Unseen & Seen & Unseen & Seen & Unseen & Seen$^\dagger$ & \cellcolor{oursrow}Unseen$^\dagger$ \\
\midrule
Subgraph & 43.26 & 37.26 & 33.64 & 36.53 & 14.86 & 12.06 & 24.66 & \underline{26.41} & 29.11 & \cellcolor{graphrefinerow}28.07 \\
\cellcolor{qbaserow}Subgraph + \qbase & \textbf{47.50} & 36.69 & \textbf{43.38} & 35.98 & \textbf{21.35} & 13.04 & \underline{28.34} & 21.32 & \textbf{35.14}\,{\tiny\textcolor{red}{$\uparrow$6.04}} & \cellcolor{graphrefinerow}26.76\,{\tiny\textcolor{blue}{$\downarrow$1.31}} \\
\cellcolor{graphrefinerow}Subgraph + \graphrefine & 43.22 & \underline{39.00} & 36.50 & \underline{37.04} & 15.15 & \underline{13.97} & 24.78 & 24.79 & 29.91\,{\tiny\textcolor{red}{$\uparrow$0.81}} & \cellcolor{graphrefinerow}\underline{28.70}\,{\tiny\textcolor{red}{$\uparrow$0.64}} \\
\cellcolor{oursrow}Subgraph + \ours & \underline{45.20} & \textbf{40.75} & \underline{39.08} & \textbf{42.86} & \underline{17.44} & \textbf{15.16} & \textbf{28.52} & \textbf{28.19} & \underline{32.56}\,{\tiny\textcolor{red}{$\uparrow$3.46}} & \cellcolor{graphrefinerow}\textbf{31.74}\,{\tiny\textcolor{red}{$\uparrow$3.68}} \\
\midrule
ToG & 47.55 & 40.82 & 32.62 & 35.14 & 13.14 & 12.18 & 21.65 & 23.32 & 28.74 & \cellcolor{graphrefinerow}27.87 \\
\cellcolor{qbaserow}ToG + \qbase & \textbf{60.11} & 41.09 & \textbf{47.26} & 35.47 & \textbf{27.55} & \underline{15.83} & \underline{27.62} & 23.11 & \textbf{40.64}\,{\tiny\textcolor{red}{$\uparrow$11.90}} & \cellcolor{graphrefinerow}\underline{28.88}\,{\tiny\textcolor{red}{$\uparrow$1.01}} \\
\cellcolor{graphrefinerow}ToG + \graphrefine & 49.05 & \underline{42.26} & 31.65 & \underline{35.57} & 14.35 & 12.64 & 21.66 & \underline{24.15} & 29.18\,{\tiny\textcolor{red}{$\uparrow$0.44}} & \cellcolor{graphrefinerow}28.66\,{\tiny\textcolor{red}{$\uparrow$0.79}} \\
\cellcolor{oursrow}ToG + \ours & \underline{52.60} & \textbf{45.06} & \underline{36.94} & \textbf{42.65} & \underline{17.10} & \textbf{16.28} & \textbf{27.81} & \textbf{26.98} & \underline{33.61}\,{\tiny\textcolor{red}{$\uparrow$4.87}} & \cellcolor{graphrefinerow}\textbf{32.74}\,{\tiny\textcolor{red}{$\uparrow$4.88}} \\
\midrule
HippoRAG & 43.41 & 45.09 & 47.07 & \underline{47.38} & 20.07 & 20.16 & 30.88 & \underline{31.23} & 35.36 & \cellcolor{graphrefinerow}35.97 \\
\cellcolor{qbaserow}HippoRAG + \qbase & \textbf{50.66} & \underline{46.05} & \textbf{59.39} & 46.66 & \textbf{33.98} & \textbf{25.07} & \textbf{34.48} & 29.31 & \textbf{44.63}\,{\tiny\textcolor{red}{$\uparrow$9.27}} & \cellcolor{graphrefinerow}\underline{36.77}\,{\tiny\textcolor{red}{$\uparrow$0.81}} \\
\cellcolor{graphrefinerow}HippoRAG + \graphrefine & 44.15 & 44.14 & 49.14 & 47.36 & 19.54 & 21.57 & \underline{31.28} & 30.12 & 36.03\,{\tiny\textcolor{red}{$\uparrow$0.67}} & \cellcolor{graphrefinerow}35.80\,{\tiny\textcolor{blue}{$\downarrow$0.17}} \\
\cellcolor{oursrow}HippoRAG + \ours & \underline{49.57} & \textbf{49.46} & \underline{52.42} & \textbf{51.58} & \underline{25.43} & \underline{24.35} & 30.78 & \textbf{31.60} & \underline{39.55}\,{\tiny\textcolor{red}{$\uparrow$4.19}} & \cellcolor{graphrefinerow}\textbf{39.25}\,{\tiny\textcolor{red}{$\uparrow$3.28}} \\
\midrule
HippoRAG2 & 55.09 & \underline{53.86} & \underline{63.29} & \underline{59.48} & 32.22 & 29.95 & 33.35 & 34.80 & 45.99 & \cellcolor{graphrefinerow}44.52 \\
\cellcolor{qbaserow}HippoRAG2 + \qbase & \underline{56.70} & 53.20 & \textbf{66.44} & 58.63 & \textbf{38.73} & \textbf{34.72} & \textbf{38.76} & \underline{35.15} & \textbf{50.16}\,{\tiny\textcolor{red}{$\uparrow$4.17}} & \cellcolor{graphrefinerow}\underline{45.43}\,{\tiny\textcolor{red}{$\uparrow$0.90}} \\
\cellcolor{graphrefinerow}HippoRAG2 + \graphrefine & 55.63 & \textbf{53.88} & 62.99 & 59.08 & \underline{34.32} & \underline{32.21} & 32.61 & 34.60 & 46.39\,{\tiny\textcolor{red}{$\uparrow$0.40}} & \cellcolor{graphrefinerow}44.94\,{\tiny\textcolor{red}{$\uparrow$0.42}} \\
\cellcolor{oursrow}HippoRAG2 + \ours & \textbf{57.59} & 53.72 & 62.55 & \textbf{60.62} & 32.99 & 32.07 & \underline{35.43} & \textbf{36.76} & \underline{47.14}\,{\tiny\textcolor{red}{$\uparrow$1.15}} & \cellcolor{graphrefinerow}\textbf{45.79}\,{\tiny\textcolor{red}{$\uparrow$1.27}} \\
\midrule
\rowcolor{headergray}\multicolumn{11}{c}{\textit{Extended retrieval settings}} \\
\midrule
Subgraph (2-hop) & 49.59 & 47.76 & 34.84 & 34.85 & 15.30 & 12.16 & 24.12 & \underline{25.53} & 30.96 & \cellcolor{graphrefinerow}30.08 \\
\cellcolor{qbaserow}Subgraph (2-hop) + \qbase & \textbf{62.76} & 47.74 & \textbf{56.60} & 34.96 & \textbf{33.75} & \textbf{17.26} & \underline{28.44} & 22.16 & \textbf{45.39}\,{\tiny\textcolor{red}{$\uparrow$14.43}} & \cellcolor{graphrefinerow}30.53\,{\tiny\textcolor{red}{$\uparrow$0.46}} \\
\cellcolor{graphrefinerow}Subgraph (2-hop) + \graphrefine & 50.18 & \underline{49.54} & 36.64 & \underline{39.68} & 17.32 & 15.72 & 23.85 & 24.59 & 32.00\,{\tiny\textcolor{red}{$\uparrow$1.04}} & \cellcolor{graphrefinerow}\underline{32.38}\,{\tiny\textcolor{red}{$\uparrow$2.31}} \\
\cellcolor{oursrow}Subgraph (2-hop) + \ours & \underline{56.23} & \textbf{50.98} & \underline{43.19} & \textbf{45.48} & \underline{18.53} & \underline{16.46} & \textbf{29.06} & \textbf{29.22} & \underline{36.75}\,{\tiny\textcolor{red}{$\uparrow$5.79}} & \cellcolor{graphrefinerow}\textbf{35.54}\,{\tiny\textcolor{red}{$\uparrow$5.46}} \\
\midrule
ToG (top-20) & 47.60 & 44.19 & 28.49 & 34.75 & 13.18 & 12.45 & 24.04 & 24.54 & 28.33 & \cellcolor{graphrefinerow}28.98 \\
\cellcolor{qbaserow}ToG (top-20) + \qbase & \textbf{58.38} & \underline{44.35} & \textbf{46.61} & 35.78 & \textbf{30.25} & \textbf{16.55} & \textbf{29.55} & 24.42 & \textbf{41.20}\,{\tiny\textcolor{red}{$\uparrow$12.87}} & \cellcolor{graphrefinerow}\underline{30.28}\,{\tiny\textcolor{red}{$\uparrow$1.29}} \\
\cellcolor{graphrefinerow}ToG (top-20) + \graphrefine & 50.17 & 42.58 & 33.07 & \underline{37.41} & 14.18 & 12.27 & 23.60 & \underline{25.50} & 30.26\,{\tiny\textcolor{red}{$\uparrow$1.93}} & \cellcolor{graphrefinerow}29.44\,{\tiny\textcolor{red}{$\uparrow$0.46}} \\
\cellcolor{oursrow}ToG (top-20) + \ours & \underline{53.64} & \textbf{47.00} & \underline{42.11} & \textbf{41.54} & \underline{17.69} & \underline{15.90} & \underline{28.24} & \textbf{29.22} & \underline{35.42}\,{\tiny\textcolor{red}{$\uparrow$7.09}} & \cellcolor{graphrefinerow}\textbf{33.42}\,{\tiny\textcolor{red}{$\uparrow$4.43}} \\
\bottomrule
\end{tabular}
\par\vspace{3pt}
\parbox{\textwidth}{$^\dagger$ Seen and unseen refer to \qbase{}, which refines the KG with the questions of the seen half. \ours{} uses no benchmark questions during refinement.}
\end{table*}

%% file: tables/coverage.tex
\begin{table}[t]
\centering
\scriptsize
\setlength{\tabcolsep}{2pt}
\setlength{\aboverulesep}{0pt}\setlength{\belowrulesep}{0pt}
\renewcommand{\arraystretch}{1.15}
\caption{Query coverage (\%), entities edited (\%), and total time (s) $\downarrow$ of \qbase{} and \ours{}. Time includes query synthesis, with 128 parallel calls for \ours{} and sequential calls for \qbase{} (Appendices~\ref{app:coverage-def} and~\ref{app:cost}).}
\label{tab:coverage-entities}
\begin{tabular}{l|cccc}
\toprule
\rowcolor{headergray}Methods & 2WikiMultihopQA & HotpotQA & MuSiQue & LOCOMO \\
\midrule
\rowcolor{headergray}\multicolumn{5}{c}{\textit{Queries}} \\
\midrule
\cellcolor{qbaserow}\qbase & 500 & 472 & 500 & 500 \\
\cellcolor{oursrow}\ours & 42,652 & 90,933 & 98,044 & 14,937 \\
\midrule
\rowcolor{headergray}\multicolumn{5}{c}{\textit{Query coverage (\%)}} \\
\midrule
\cellcolor{qbaserow}\qbase & 27.2 & 10.3 & 8.6 & 9.6 \\
\cellcolor{oursrow}\ours & 91.4 & 66.4 & 59.6 & 99.4 \\
\midrule
\rowcolor{headergray}\multicolumn{5}{c}{\textit{Entities edited (\%)}} \\
\midrule
\cellcolor{qbaserow}\qbase & 1.5 & 2.1 & 1.7 & 16.5 \\
\cellcolor{oursrow}\ours & 30.8 & 37.7 & 31.7 & 27.6 \\
\midrule
\rowcolor{headergray}\multicolumn{5}{c}{\textit{Total time (s)}} \\
\midrule
\cellcolor{qbaserow}\qbase & 1,787 & 1,992 & 2,196 & 1,720 \\
\cellcolor{oursrow}\ours & 824 & 1,216 & 1,408 & 424 \\
\bottomrule
\end{tabular}
\end{table}

%% file: tables/reextract.tex
\begin{table*}[t]
\centering
\small
\setlength{\tabcolsep}{6pt}
\setlength{\aboverulesep}{0pt}\setlength{\belowrulesep}{0pt}
\renewcommand{\arraystretch}{1.15}
\caption{\ours{} on KGs built by the original extractors and by
DeepSeek-V4.1-Flash, the LLM of \ours{}. F1 (\%) is averaged over Subgraph and
ToG (top-20) on all questions. Arrows give the change over the KG above.}
\label{tab:reextract}
\begin{tabular}{l|l|cccc|c}
\toprule
\rowcolor{headergray}KG extractor & Refiner & 2WikiMultihopQA & HotpotQA & MuSiQue & LOCOMO & Overall \\
\midrule
\multirow{2}{*}{Original (3B)} & -- & 43.08 & 33.36 & 13.14 & 24.91 & 28.55 \\
 & \cellcolor{oursrow}\ours{} & \cellcolor{oursrow}46.65\,{\tiny\textcolor{red}{$\uparrow$3.57}} & \cellcolor{oursrow}41.40\,{\tiny\textcolor{red}{$\uparrow$8.04}} & \cellcolor{oursrow}16.55\,{\tiny\textcolor{red}{$\uparrow$3.41}} & \cellcolor{oursrow}28.54\,{\tiny\textcolor{red}{$\uparrow$3.63}} & \cellcolor{oursrow}33.17\,{\tiny\textcolor{red}{$\uparrow$4.62}} \\
\midrule
\multirow{2}{*}{DeepSeek-V4.1-Flash} & -- & \underline{47.55} & \underline{44.69} & \underline{20.49} & \underline{29.71} & \underline{35.48} \\
 & \cellcolor{oursrow}\ours{} & \cellcolor{oursrow}\textbf{48.94}\,{\tiny\textcolor{red}{$\uparrow$1.39}} & \cellcolor{oursrow}\textbf{45.66}\,{\tiny\textcolor{red}{$\uparrow$0.98}} & \cellcolor{oursrow}\textbf{21.63}\,{\tiny\textcolor{red}{$\uparrow$1.13}} & \cellcolor{oursrow}\textbf{31.30}\,{\tiny\textcolor{red}{$\uparrow$1.59}} & \cellcolor{oursrow}\textbf{36.76}\,{\tiny\textcolor{red}{$\uparrow$1.28}} \\
\bottomrule
\end{tabular}
\end{table*}

%% file: tables/ablation.tex
\begin{table*}[t]
\centering
\small
\setlength{\tabcolsep}{6pt}
\setlength{\aboverulesep}{0pt}\setlength{\belowrulesep}{0pt}
\renewcommand{\arraystretch}{1.15}
\caption{Ablations of \ours. F1 (\%) is averaged over Subgraph and ToG (top-10). Partition coverage is the share of triples that lie in at least one region. Arrows give the change over \ours.}
\label{tab:ablation}
\begin{tabular}{l|cccc|c}
\toprule
\rowcolor{headergray} & \multicolumn{3}{c|}{Multi-hop QA} & \multicolumn{1}{c|}{Conversation QA} & Overall \\
\hhline{>{\arrayrulecolor{headergray}}-|>{\arrayrulecolor{black}}---|-|-}
\rowcolor{headergray}\multirow{-2}{*}{Variants} & 2WikiMultihopQA & HotpotQA & MuSiQue & LOCOMO & Avg. \\
\midrule
\ours\ \textit{w/o Query Synthesis} & 43.21 & 38.87 & 14.90 & 27.15 & 31.04\,{\scriptsize\textcolor{blue}{$\downarrow$1.62}} \\
\cellcolor{graphrefinerow}\ours\ \textit{w/o Partition} & 43.60 & 35.40 & 14.62 & 27.32 & 30.24\,{\scriptsize\textcolor{blue}{$\downarrow$2.42}} \\
\cellcolor{oursrow}\ours & \textbf{45.90} & \textbf{40.38} & \textbf{16.49} & \textbf{27.88} & \textbf{32.66} \\
\midrule
\rowcolor{headergray}\multicolumn{6}{c}{\textit{Partition coverage (\%)}} \\
\midrule
\cellcolor{graphrefinerow}\ours\ \textit{w/o Partition} & 55.4 & 40.4 & 37.4 & 53.5 & 46.7\,{\scriptsize\textcolor{blue}{$\downarrow$51.7}} \\
\cellcolor{oursrow}\ours & 97.4 & 99.1 & 98.5 & 98.8 & 98.4 \\
\bottomrule
\end{tabular}
\end{table*}

%% file: sections/07_conclusion.tex
\section{Conclusion}
\label{sec:conclusion}

We propose \ours{}, a framework for knowledge self-improvement that refines a
pre-constructed KB with queries synthesized from the KB and its corpus.
\ours{} partitions the KB with a coverage guarantee, reaching over 97\% of its
facts, and synthesizes defect-oriented queries for its regions, without
external queries.
Experiments on four benchmarks show consistent downstream gains that carry over
to questions unseen during refinement, where \ours{} outperforms strong
baselines.
\ours{} further improves KGs extracted by the same LLM, suggesting that
extraction and refinement are complementary.

%% file: sections/limitations.tex
\section*{Limitations}
The corpora of the multi-hop benchmarks are built from the passages of their
questions, so the KGs are smaller than KBs built from large corpora, and we do not
evaluate \ours{} at a larger scale.
\ours{} also uses more computation than refiners driven by given queries, since
it synthesizes its own queries over the whole KG (Appendix~\ref{app:cost}).

%% file: sections/appendix_contents.tex
\clearpage
\newsavebox\appcontentsleft \newsavebox\appcontentsright  %
\begingroup
\makeatletter
\newif\ifappcontents
\def\appcontentson{\appcontentstrue}
\hypersetup{linktoc=all}                     %
\c@tocdepth=2                                %
\let\appcontents@ref\ref
\def\ref#1{\appcontents@ref*{#1}}
\def\appcontents@page#1{{\def\@linkcolor{black}\normalcolor\mdseries #1}}
\def\appcontents@dots{\leaders\hbox{$\m@th\mkern 4.5mu\hbox{.}\mkern 4.5mu$}\hfill}
\def\appcontents@sep{\def\appcontents@sep{\addvspace{5pt}}}
\newif\ifappcontents@keep
\renewcommand*\l@section[2]{\ifappcontents
    \par\appcontents@sep
    {\parindent\z@ \leftskip 1.5em \rightskip 2.6em plus 1fil \parfillskip -\rightskip \interlinepenalty\@M
     \def\@linkcolor{appendixred}%
     \def\numberline##1{\hb@xt@1.5em{##1\hfil}}%
     \leavevmode\hskip -1.5em {\bfseries #1}\nobreak\appcontents@dots
     \nobreak\hb@xt@1.6em{\hfil\appcontents@page{#2}}\par}%
    \appcontents@keeptrue
  \fi}
\renewcommand*\l@subsection[2]{\ifappcontents
    \par\ifappcontents@keep \nobreak \global\appcontents@keepfalse \else \vskip 1pt \fi
    {\parindent\z@ \leftskip 3.8em \rightskip 2.6em plus 1fil \parfillskip -\rightskip \interlinepenalty\@M
     \mdseries \def\@linkcolor{appendixred}%
     \def\numberline##1{\hb@xt@2.3em{##1\hfil}}%
     \leavevmode\hskip -2.3em #1\nobreak\appcontents@dots
     \nobreak\hb@xt@1.6em{\hfil\appcontents@page{#2}}\par}%
  \fi}
\setbox\z@\vbox{%
  \ifdefined\nolinenumbers \nolinenumbers \fi
  \hsize\columnwidth \normalsize
  \@starttoc{toc}}
\vbadness\@M \splittopskip\z@ \splitmaxdepth\maxdimen
\dimen@\dimexpr(\ht\z@+\dp\z@)/2\relax
\loop
  \setbox\appcontentsright\copy\z@
  \setbox\appcontentsleft\vsplit\appcontentsright to \dimen@
  \setbox\appcontentsleft\vbox{\unvbox\appcontentsleft}%
  \@tempswafalse
  \ifdim\ht\appcontentsright>\ht\appcontentsleft \ifdim\dimen@<\ht\z@ \@tempswatrue \fi\fi
\if@tempswa \advance\dimen@ 1pt \repeat
\twocolumn[{\centering\Large\bfseries Appendix of \ours{}\par}\vspace{1.4em}
  \hbox to\textwidth{\vtop{\vskip\z@\unvcopy\appcontentsleft}\hfil\vtop{\vskip\z@\unvcopy\appcontentsright}}%
  \vspace{2.2em}]
\addtocontents{toc}{\protect\appcontentson}
\endgroup

%% file: sections/appendix.tex
\section{NP-Hardness of the Partition Problem}
\label{app:nphard}

\begin{proposition}
\label{prop:nphard}
The problem of Section~\ref{sec:problem} is NP-hard, even when all edge
weights are $1$ and $\capA=3$.
\end{proposition}

\begin{proof}
We reduce from \textsc{Partition into Triangles}~\citep[GT11]{garey1979computers}:
given a simple graph $\KG=(V,E)$, decide whether $V$ can be partitioned into
sets of three nodes that each induce a triangle.
We use the same graph with $\w{e}=1$ for all $e\in E$ and $\capA=3$, and ask
whether some feasible partition $P$ covers at least $|V|$ triples, i.e.,
whether $\max_P\Cov{P}\ge|V|/\wset{E}$.

For every region $S$ with $\load{S}=|\Eind{S}|\le3$, we have
$|\Eind{S}|\le|S|$, with equality only if $S$ induces a triangle:
if $|S|=1$, then $|\Eind{S}|=0$,
if $|S|=2$, then $|\Eind{S}|\le1$,
if $|S|=3$, then $|\Eind{S}|\le3$, with equality exactly for a triangle,
if $|S|\ge4$, then $|\Eind{S}|\le3<|S|$.
Summing over the regions of a feasible partition $P$ gives
$\sum_{S\in P}|\Eind{S}|\le\sum_{S\in P}|S|=|V|$, with equality only if every
region induces a triangle.

If $V$ can be partitioned into triangles, this partition is feasible (each
load is $3$) and covers $|V|$ triples.
Conversely, if a feasible partition covers at least $|V|$ triples, equality
holds above, so every region is a triangle.
The reduction takes polynomial time, so the problem is NP-hard.
\end{proof}

\section{Hub Rule}
\label{app:hubs}

The hub set $\hubs$ is fixed from the KG alone, before query synthesis,
refinement, and evaluation.
It is the union $\hubs=\Hrel\cup\Hlit$ of
relational hubs and literal hubs.

\paragraph{Hubs in the partition.}
Hub nodes denote a general category or a literal value, and they connect nodes
that are unrelated to each other.
For example, in 2WikiMultihopQA the entity \emph{film director} is linked to
121 triples, so directors with no actual relation sit two hops apart.
To simplify the KG structure and tighten the guarantee, we fix a hub set
$\hubs$ in advance and partition only $\Gp=\KG-\hubs$.
A hub triple is still accounted for: it is charged to the region holding its
non-hub endpoint through the hub load $\hl{x}$, the number of triples between
$x$ and $\hubs$.
Hubs are thus treated as attribute values rather than as entities to be
refined: a triple between $x$ and a hub is examined as a fact about $x$ in the
region holding $x$, and triples between two hubs are left out of the coverage
objective.
The load of a region $S\subseteq V\setminus\hubs$ is therefore
$\load{S}=\wset{\Eind{S}}+\sum_{x\in S}\hl{x}$, and the coverage denominator
becomes $\mp$, the total number of triples minus those with both endpoints in
$\hubs$:
\[
  \Cov{P}=\frac{\sum_{S\in P}\load{S}}{\mp}.
\]
This refines $\Cov{P}$ and $\load{S}$ of Section~\ref{sec:problem}.
Removing hubs shrinks the core from 6,497 to 3,926 triples on 2WikiMultihopQA,
and from 4,794 to 1,944 on HotpotQA, and by 56\% on MuSiQue and 97\% on LOCOMO.

\paragraph{Relational hubs.}
A node is in $\Hrel$ if it is the object of a type relation and
its weighted degree in $\KG$, the total weight of its edges, is at least a
threshold.
The threshold is the 99th percentile of the weighted degree over all nodes of
$\KG$: 15 on 2WikiMultihopQA and 10 on HotpotQA.
A relation is a type relation if its string, lowercased and stripped, falls
into one of four families.
The extractor emits free-form relation strings, so each family covers several
surface forms:
\begin{itemize}
  \item \emph{is-a}: a form of \emph{be} (\emph{is}, \emph{are}, \emph{was},
  \emph{were}) followed by \emph{a} or \emph{an}, optionally separated by a
  space or a hyphen, \emph{isa}, \emph{instance of}, \emph{type of}, or
  \emph{a} alone,
  \item \emph{occupation}: strings containing \emph{occupation},
  \emph{profession}, \emph{worked as}, \emph{works as}, \emph{career}, or
  \emph{job},
  \item \emph{genre}: \emph{genre}, or strings containing \emph{genres},
  \item \emph{role}: strings containing \emph{served as}, \emph{acts as},
  \emph{role}, \emph{position}, or \emph{title held}.
\end{itemize}

\paragraph{Literal hubs.}
A node is in $\Hlit$ if its whole name, after stripping, is a
literal value: a year (three or four digits, optionally preceded by \emph{c.},
\emph{ca.}, or \emph{circa} and optionally followed by \emph{s}), a date
(day--month--year, month--day--year, month--year, or numeric formats such as
1943-10-24 and 24/10/1943), a range of two years joined by \emph{and},
\emph{to}, \emph{until}, or a dash, or a number, with optional thousands
separators and decimals.
Names that contain digits along with other words, such as \emph{Apollo 11} or
\emph{1911 Revolution}, are not literals.
Literal hubs have no degree threshold.

\paragraph{Scope of the threshold.}
The degree threshold applies only to the candidates of $\Hrel$.
Taking every node whose weighted degree reaches the 99th percentile as a hub
gives a different $\hubs$.
The rule is syntactic and needs no manual labeling. In exchange, it misses a
few nodes that act as hubs semantically.
The largest hub load among non-hub nodes is 16, on the HotpotQA node
\emph{Year} (weighted degree 20), which is neither the object of a type
relation nor a literal.
The search for $\capA$ starts from the largest hub load
(Section~\ref{sec:partition}), so such nodes still satisfy
$\hl{x}\le\capA$.

\paragraph{Entities excluded from anchors.}
Anchors (Section~\ref{sec:querygen}) are not taken from the set $\Nset$ of the
objects of type relations, with no degree threshold, and of nationality
relations.
A relation is a nationality relation if its string contains
\emph{nationalit}, \emph{citizen}, \emph{ethnic}, \emph{country of origin}, or
\emph{country of birth}, or equals \emph{is from} or \emph{hails from}. Strings
longer than 40 characters, \emph{country of release}, and \emph{country of
residence} are excluded.
Unlike hubs, the entities of $\Nset$ that are not hubs stay in the partition.
They are too generic to serve as the focus of a query.

\section{Proof of Theorem~\ref{thm:partition}}
\label{app:proof}

\subsection{Capacity Condition}
\label{app:capcond}
The guarantee holds for any core partitioner $\Apart$ whose groups
$M_1,\dots,M_t$ satisfy, for every group $M_j$, the capacity condition
\begin{equation}
  \wset{E(\core)\cap\Eind{M_j}}+\sum_{x\in M_j}\res{x}\le\capA,
  \tag{$\star$}\label{eq:star}
\end{equation}
where $\res{x}$ is the load of the forest block left at core node $x$
(Algorithm~\ref{alg:partition}, line~\ref{alg:res}).
Recursive spectral bisection satisfies~\eqref{eq:star}
(Proposition~\ref{prop:spectral} in Appendix~\ref{app:remarks}).

\subsection{Notation}
\label{app:notation}

We use the definitions of Sections~\ref{sec:problem}
and~\ref{sec:partition}: the hub set $\hubs$, $\Gp=\KG-\hubs$, the hub load
$\hl{x}$, the denominator $\mp$, the load
$\load{S}=\wset{\Eind{S}}+\sum_{x\in S}\hl{x}$, the capacity $\capA$, the core
$\core$, the attached trees $T_r$, $\Topt{T}$, $\res{x}$, and
condition~\eqref{eq:star}.
Below, $\Eind{S}$ denotes the edges of $\Gp$ with both endpoints in $S$.

\paragraph{Partitions and coverage.}
A partition $P=\{S_i\}$ is a partition of $V\setminus\hubs$ into regions.
Regions need not be connected.
$P$ is \emph{feasible} if $\load{S}\le\capA$ for every $S\in P$, and
$\Cut{P}$ is the set of edges of $\Gp$ whose endpoints lie in different
regions.
Every edge of $\Gp$ lies either in $\Eind{S}$ for exactly one $S\in P$ or in
$\Cut{P}$, and every hub triple $(x,y)$, $y\in\hubs$, is counted in the load of
the region holding $x$.
Hence $\sum_{S\in P}\load{S}=\mp-\wset{\Cut{P}}$, and
\[
  \Cov{P}=1-\frac{\wset{\Cut{P}}}{\mp}.
\]
$\CovOPT$ is the maximum of $\Cov{P}$ over feasible partitions. It is defined
for the fixed $\hubs$ and the accounting above.

\paragraph{Core--periphery decomposition.}
We take the 2-core of $\Gp$, obtained by repeatedly deleting nodes with at most
one neighbor.
What remains is the part of the graph that contains all its cycles, which we
call the core $\core$, with core edges $E(\core)$. The other edges form a
forest: trees attached to the core and tree components without core nodes.
A \emph{tree component} is a connected component of $\Gp$ that contains no node
of $\core$. Isolated nodes are tree components.
A \emph{periphery node} is a node outside $\core$ in a component that contains
a core node.
For a core node $r$, the attached tree $T_r$ consists of $r$ and the periphery
nodes attached to $r$, rooted at $r$. The core edges at $r$ are not in $T_r$
(Lemma~\ref{lem:structure} makes this precise).

\paragraph{Tree partitioning.}
An instance of the tree partitioning problem $\TP$ is a tree $T$ with node
weights $\hl{v}\ge0$, edge weights $\w{e}\ge1$, and capacity $\capA$.
A cut set $F\subseteq E(T)$ splits $T$ into blocks, the connected components of
$T-F$. The load of a block $Y$ is
\[
  \loadT{T}{Y}=\sum_{v\in Y}\hl{v}+\wset{E_T(Y)},
\]
where $E_T(Y)$ is the set of tree edges with both endpoints in $Y$: nodes count
only their hub load, and an edge counts only if it is kept.
$F$ is feasible if every block has load at most $\capA$, and $\Topt{T}$ is the
minimum of $\wset{F}$ over feasible $F$.
For an attached tree $T_r$, the root $r$ has weight $\hl{r}$.

\paragraph{Components.}
Let $K_1,\dots,K_p$ be the connected components of $\Gp$, with
$\load{K}=\wset{E(K)}+\sum_{x\in K}\hl{x}$.
A component is \emph{large} if $\load{K}>\capA$ and \emph{small} otherwise. $L$
is the set of large components.
For a component $K$, $\core_K$, $\Ttot(K)$, and $\mp(K)$ are the 2-core, the
sum of $\Topt{T}$ over the tree components and attached trees, and the number of
triples ($\wset{E(K)}+\sum_{x\in K}\hl{x}$), all computed on $\Gp[K]$.
Thus $\coreL=\bigcup_{K\in L}\core_K$.
The \emph{split} of $K$ is the output of the branch of
Algorithm~\ref{alg:partition} for large components, run on $\Gp[K]$. The proofs
below apply it to any component.

\begin{lemma}[Tree fact]
\label{lem:treefact}
Let $F$ be a cut set of a tree $T$.
If $e\in F$, the endpoints of $e$ lie in different blocks of $T-F$.
Equivalently, a tree edge with both endpoints in one block is not in $F$.
\end{lemma}
\begin{proof}
A tree has a unique path between any two nodes. For the endpoints of $e$, this
path is $e$ itself, which $T-F$ does not contain.
\end{proof}

\subsection{Structure after Peeling}
\label{app:structure}

\begin{proposition}[Peeling]
\label{prop:peel}
Let $X\subseteq V(\Gp)$ be such that every node of $\Gp[X]$ has at least two
neighbors in $\Gp[X]$.
Then $X\subseteq\core$, for any order of deleting nodes with at most one
neighbor.
\end{proposition}
\begin{proof}
Suppose the peeling deletes a node of $X$, and let $x$ be the first such node.
When $x$ is deleted, it has at most one neighbor.
No node of $X$ has been deleted yet, so the at least two neighbors of $x$ in
$\Gp[X]$ are still present, a contradiction.
\end{proof}

\begin{corollary}[Order independence]
\label{cor:order}
Peeling in two different orders leaves the same node set. Hence $\core$ is well
defined.
\end{corollary}
\begin{proof}
Let the two orders leave $C_1$ and $C_2$.
Peeling stops when no node has at most one neighbor, so every node of
$\Gp[C_1]$ has at least two neighbors in $\Gp[C_1]$.
Proposition~\ref{prop:peel} applied to the second order gives
$C_1\subseteq C_2$, and symmetrically $C_2\subseteq C_1$.
\end{proof}

\begin{corollary}[Tree components]
\label{cor:treecomp}
Every connected component of $\Gp$ without a core node is a tree.
\end{corollary}
\begin{proof}
If such a component contained a cycle $Z$, every node of $\Gp[V(Z)]$ would have
at least two neighbors, and Proposition~\ref{prop:peel} would give
$V(Z)\subseteq\core$, a contradiction.
\end{proof}

\begin{lemma}[Structure]
\label{lem:structure}
Let $K$ be a connected component of $\Gp$ that contains a core node, and $J$ a
connected component of $K-\core$.
Then $J$ is a tree and has exactly one edge to $\core$.
Consequently:
(i) every periphery node belongs to exactly one $T_r$,
(ii) all neighbors of a periphery node lie in its $T_r$,
(iii) $E(\Gp)$ is the disjoint union of $E(\core)$, the edge sets $E(T_r)$, and
the edge sets of the tree components.
\end{lemma}
\begin{proof}
\emph{(a) $J$ is a tree.}
If $J$ contained a cycle $Z$, then in $\Gp[\core\cup V(Z)]$ the nodes of $Z$
have two neighbors on $Z$, and the core nodes keep their at least two neighbors
in $\Gp[\core]$.
Proposition~\ref{prop:peel} gives $V(Z)\subseteq\core$, contradicting
$Z\subseteq J$.

\emph{(b) $J$ has at least one edge to $\core$.}
$J$ is a whole component of $K-\core$, so every edge between $J$ and the rest
of $K$ ends in $\core$. Since $K$ is connected and contains a core node, there
is at least one such edge.

\emph{(c) $J$ has at most one edge to $\core$.}
Suppose there are two different edges $(q_1,c_1)$ and $(q_2,c_2)$ with
$q_i\in J$ and $c_i\in\core$.
Take a path $\pi$ from $q_1$ to $q_2$ in $J$ (a single node if $q_1=q_2$) and
form $c_1-q_1-\pi-q_2-c_2$.
If $c_1\ne c_2$, this is a path whose internal nodes, those of $\pi$, have two
neighbors on it.
If $c_1=c_2$, the two edges differ, so $q_1\ne q_2$ and it is a cycle on which
every node of $\pi$ has two neighbors.
In both cases every node of $\Gp[\core\cup V(\pi)]$ has at least two
neighbors, and Proposition~\ref{prop:peel} gives $V(\pi)\subseteq\core$,
contradicting $\pi\subseteq J$.

By (a)--(c), each $J$ is joined by a single edge $(q,r)$ to a single core node
$r$, and $T_r$ is $r$ together with all components $J$ joined to $r$ and their
joining edges.
$T_r$ is a tree, since trees each joined to $r$ by one edge form no cycle.
(i) Each periphery node lies in exactly one $J$, hence in exactly one $T_r$.
(ii) A neighbor of a periphery node $v\in J$ lies in $J$ or in $\core$, and by
(c) the only core neighbor is $r$.
(iii) Let $e=(u,v)\in E(\Gp)$.
If $u,v\in\core$, then $e\in E(\core)$. If one endpoint is a periphery node, $e$
lies in the unique $T_r$ of that node by (ii). Otherwise $e$ lies in a tree
component.
The three classes are disjoint.
\end{proof}

By Corollary~\ref{cor:treecomp} and Lemma~\ref{lem:structure}, every input to
\TreeDP{} is a tree, and the edges outside $E(\core)$ form a forest.

\subsection{Optimal Tree Partitioning}
\label{app:treedp}

\begin{lemma}[Exact tree DP]
\label{lem:treedp}
Suppose $\hl{v}\le\capA$ for every node $v$ of a tree $T$.
\TreeDP{} computes $\Topt{T}$ and a feasible cut set that attains it, in
$O(n\capA^2)$ time for a tree with $n$ nodes.
\end{lemma}
\begin{proof}
\TreeDP{} is the tree knapsack of \citet{lukes1974efficient}.
Root $T$ at a node $\rho$ ($\rho=r$ for $T_r$).
For a node $v$ with children $u_1,\dots,u_d$, let $T_v^{(i)}$ be $v$ together
with the subtrees of its first $i$ children, and let $f_v^{(i)}(\beta)$, for
$\beta\in\{0,\dots,\capA\}$, be the minimum $\wset{F}$ over cut sets $F$ of
$T_v^{(i)}$ such that the block of $v$ has load exactly $\beta$ and every block
has load at most $\capA$ ($\infty$ if none exists).
Initially $f_v^{(0)}(\hl{v})=0$ and $f_v^{(0)}(\beta)=\infty$ otherwise.
Adding the child $u=u_i$, joined by an edge of weight $w$, with
$g=f_u^{(d_u)}$, where $d_u$ is the number of children of $u$:
\begin{align*}
  f_v^{(i)}(\beta)=\min\Bigl(&f_v^{(i-1)}(\beta)+w+\min_{\beta'}g(\beta'),\\
  &\min_{\beta_1+w+\beta_2=\beta}f_v^{(i-1)}(\beta_1)+g(\beta_2)\Bigr),
\end{align*}
where the first term cuts $(v,u)$ and the second keeps it.
The answer is $\Topt{T}=\min_\beta f_\rho^{(d)}(\beta)$.

A cut set of $T_v^{(i)}$ decomposes uniquely into a cut set of $T_v^{(i-1)}$,
a cut set of the subtree of $u$, and the choice for $(v,u)$.
If $(v,u)$ is cut, the blocks are those of the two parts.
If it is kept, the blocks of $v$ and $u$ merge into one block of load
$\beta_1+w+\beta_2$, since a kept edge counts toward the load.
In both cases, the cut set is feasible exactly when both parts are feasible and
the block of $v$ has load at most $\capA$. The total cut weight is the sum of the
two subproblem costs, plus $w$ if $(v,u)$ is cut. The parts interact only through
$\beta_1$ and $\beta_2$, so the recursion is exact.
Backtracking recovers an optimal cut set.
Each of the $n-1$ merges takes $O(\capA^2)$ time.
\end{proof}

\subsection{Lower Bound for Any Feasible Partition}
\label{app:upper}

\begin{lemma}[Restriction]
\label{lem:restrict}
Let $P$ be a feasible partition and $T$ an attached tree or a tree component.
Then $\wset{\Cut{P}\cap E(T)}\ge\Topt{T}$.
\end{lemma}
\begin{proof}
Let $F=\Cut{P}\cap E(T)$, the edges of $T$ whose endpoints lie in different
regions.
We show that $F$ is a feasible cut set of $T$.
Let $Y$ be a block of $T-F$.

(1) \emph{$Y$ lies in a single region $S$.}
Any two nodes of $Y$ are joined by a path in $E(T)\setminus F$, and each edge
on it has both endpoints in one region.

(2) \emph{$\loadT{T}{Y}\le\load{S}$.}
Since $Y\subseteq S$, $E_T(Y)\subseteq\Eind{S}$, and all weights are
nonnegative, we have
\[
  \loadT{T}{Y}\le\load{S}\le\capA.
\]

(3) By (2), $F$ is feasible, so $\wset{F}\ge\Topt{T}$.
\end{proof}

If $T=T_r$ and $r\in Y$, $\hl{r}$ appears on both sides, since $r\in S$. The
core edges of $r$ are not in $\loadT{T}{Y}$ but may be in $\load{S}$, which only
enlarges the right-hand side.
A region may contain several blocks of $T$. The proof uses only that each block
lies in one region.

\begin{proposition}[Upper bound]
\label{prop:upper}
Suppose $\hl{x}\le\capA$ for every $x\in V\setminus\hubs$.
Then for every feasible partition $P$,
\[
  \wset{\Cut{P}}\ \ge\ \sum_T\Topt{T},
\]
where $T$ ranges over the tree components and the attached trees of $\Gp$.
Hence $\CovOPT\le1-\sum_T\Topt{T}/\mp$.
\end{proposition}
\begin{proof}
Each node in a region of its own has load $\hl{x}\le\capA$, so a feasible
partition exists. There are finitely many, so the optimum exists.
By Lemma~\ref{lem:structure}~(iii), the edge sets of the trees are pairwise
disjoint, so by Lemma~\ref{lem:restrict}
\begin{align*}
  \wset{\Cut{P}} &\ge \sum_T\wset{\Cut{P}\cap E(T)}\\
  &\ge \sum_T\Topt{T}.
\end{align*}
This holds for every feasible $P$, in particular for an optimal one.
\end{proof}

\subsection{Feasibility and Cut of Algorithm~\ref{alg:partition}}
\label{app:alg}

\begin{lemma}[Component additivity]
\label{lem:additive}
(i) $\core\cap K=\core_K$ for every component $K$.
(ii) Every tree component and every attached tree lies within one component, so
$\sum_T\Topt{T}=\sum_K\Ttot(K)$, $\wset{E(\core)}=\sum_K\wset{E(\core_K)}$, and
$\mp=\sum_K\mp(K)$.
(iii) For every partition $P$,
$\wset{\Cut{P}}=\sum_K\wset{\Cut{P}\cap E(K)}$.
\end{lemma}
\begin{proof}
(i) Whether a node is deleted depends only on its current neighbors, which lie
in its component.
Peeling $\Gp$ is thus a union of peelings of the $\Gp[K]$, interleaved in some
order. By Corollary~\ref{cor:order} the order does not matter, so
$\core\cap K=\core_K$.
(ii) A tree component is itself a component.
An attached tree $T_r$ consists of $r$ and nodes connected to $r$, so it lies
in the component of $r$. By (i), the attached trees computed on $\Gp[K]$ are
those computed on $\Gp$.
Core edges, all other edges, and each $\hl{x}$ belong to one component.
(iii) There are no edges between components, and the sets $E(K)$ are pairwise
disjoint.
\end{proof}

\begin{lemma}[Small components]
\label{lem:small}
If $\load{K}\le\capA$, then $\Ttot(K)=0$.
\end{lemma}
\begin{proof}
Let $T$ be a tree component or an attached tree in $K$, and take $F=\emptyset$.
The whole tree is one block of load $\sum_{v\in T}\hl{v}+\wset{E(T)}$.
The nodes of $T$ lie in $K$ and its edges are edges of $\Gp[K]$, so these terms
appear, distinct, in $\load{K}=\wset{E(K)}+\sum_{x\in K}\hl{x}$, whose other
terms are nonnegative.
Hence the load is at most $\load{K}\le\capA$, $F=\emptyset$ is feasible, and
$\Topt{T}=0$.
For $T_r$, the core edges of $r$ are not in $T_r$ but are in $\load{K}$, which
only enlarges the right-hand side.
\end{proof}

\begin{lemma}[Split of a component]
\label{lem:split}
Let $K$ be a component with $\hl{x}\le\capA$ for every $x\in K$, and let
$\Apart$ satisfy~\eqref{eq:star}.
The split of $K$ is a feasible partition of $K$, and the weight of its cut
edges is at most $\Ttot(K)+\wset{E(\core_K)}$.
The singleton partitioner $\Asingle$, which puts every core node in a group of
its own, satisfies~\eqref{eq:star}.
\end{lemma}
\begin{proof}
We work in $\Gp[K]$. By Lemma~\ref{lem:additive}, its core, attached trees,
and loads are those of $\Gp$ restricted to $K$.
If $\core_K=\emptyset$, $K$ is a tree (Corollary~\ref{cor:treecomp}), and
Steps~3 and~5 below apply with $T=K$.

\emph{Step 1: $\res{x}\le\capA$.}
If trees are attached to $x$, $R_x$ is a block of a feasible cut set of $T_x$,
and $\res{x}=\load{R_x}=\loadT{T_x}{R_x}\le\capA$: by
Lemma~\ref{lem:structure}~(ii), (iii) and Lemma~\ref{lem:treefact}, the edges
of $\Gp$ inside $R_x$ are exactly $E_{T_x}(R_x)$.
Otherwise $\res{x}=\hl{x}\le\capA$.
Hence $\Asingle$ satisfies~\eqref{eq:star}: a singleton group has no core edge,
and its left-hand side is $\res{x}\le\capA$.

\emph{Step 2: the output partitions $K$.}
By Lemma~\ref{lem:structure}~(i), every node lies in exactly one of: a tree
component, a block of some $T_r$ not containing $r$, or some $R_x$. Each
$R_x$ lies in exactly one group $M_j$.

\emph{Step 3: blocks not containing a core node are feasible.}
Let a region $S$ be a block $Y$ of a tree component, or a block $Y$ of an
attached tree $T_r$ with $r\notin Y$, and let $T$ be that tree.
By Lemma~\ref{lem:structure}~(ii) and (iii), the edges of $\Eind{S}$ are edges
of $T$, and by Lemma~\ref{lem:treefact} those with both endpoints in $Y$ are
not cut, so $\Eind{S}=E_T(Y)$ and $\load{S}=\loadT{T}{Y}\le\capA$.

\emph{Step 4: core regions are feasible.}
Let $S_j=\bigcup_{x\in M_j}R_x$ and $e=(u,v)\in\Eind{S_j}$.
If $u,v\in\core$, then $e\in E(\core)\cap\Eind{M_j}$.
If $u$ is a periphery node, then by Lemma~\ref{lem:structure}~(ii)
$e\in E(T_r)$ for the attached tree $T_r$ of $u$, so $v\in V(T_r)$. The only
nodes of $T_r$ in core regions are those of $R_r$, so $u,v\in R_r$ and
$r\in M_j$, and by Lemma~\ref{lem:treefact} $e\in E_{T_r}(R_r)$.
Conversely, the edges of $E(\core)\cap\Eind{M_j}$ and of $E_{T_r}(R_r)$,
$r\in M_j$, all lie in $\Eind{S_j}$, and these sets are pairwise disjoint
(Lemma~\ref{lem:structure}~(iii)).
Hence
\begin{align*}
  \load{S_j} &= \wset{E(\core)\cap\Eind{M_j}}+\sum_{x\in M_j}\res{x}\\
  &\le \capA,
\end{align*}
by~\eqref{eq:star}. For a core node $x$ without attached trees,
$R_x=\{x\}$ and $\res{x}=\hl{x}$.

\emph{Step 5: the cut.}
Let $e$ be a cut edge.
By Lemma~\ref{lem:structure}~(iii), $e\in E(\core_K)$ or $e$ is an edge of a
tree $T$.
In the latter case, if $e\notin F_T$, the cut set \TreeDP{} returns for $T$,
then both endpoints of $e$ lie in one block, and a block always lies in one
region, a contradiction.
So the cut edges lie in $E(\core_K)\cup\bigcup_T F_T$, and their weight is at
most $\wset{E(\core_K)}+\sum_T\wset{F_T}=\wset{E(\core_K)}+\Ttot(K)$, since
each $F_T$ is optimal (Lemma~\ref{lem:treedp}).
\end{proof}

\begin{lemma}[Algorithm~\ref{alg:partition}]
\label{lem:alg}
Suppose $\hl{x}\le\capA$ for every $x\in V\setminus\hubs$ and $\Apart$
satisfies~\eqref{eq:star}.
The output $\Pone$ of Algorithm~\ref{alg:partition} is a feasible partition,
and
\[
  \wset{\Cut{\Pone}}\le\sum_{K\in L}\bigl(\Ttot(K)+\wset{E(\core_K)}\bigr).
\]
\end{lemma}
\begin{proof}
\emph{Step 1: partition.}
Every node lies in exactly one component. A large component is partitioned by
its split (Lemma~\ref{lem:split}), and a small component goes whole into
exactly one bin.

\emph{Step 2: regions of large components are feasible.}
For a region $S$ of the split of $K\in L$, $S\subseteq K$, so the edges of $\Gp$
inside $S$ are edges of $\Gp[K]$ and $\load{S}$ is the same in $\Gp$ and in
$\Gp[K]$. $\hl{x}$ depends only on the edges between $x$ and $\hubs$.
Lemma~\ref{lem:split} gives $\load{S}\le\capA$.

\emph{Step 3: bins are feasible.}
A bin is a union $S=K_{j_1}\cup\dots\cup K_{j_q}$ of whole small components.
There are no edges between components, so
$\Eind{S}=\bigcup_\ell E(K_{j_\ell})$ and
$\load{S}=\sum_\ell\load{K_{j_\ell}}\le\capA$, by the first-fit rule.
First fit always succeeds: each small component has load at most $\capA$ and
fits at worst into a new bin.

\emph{Step 4: the cut.}
A cut edge lies in some component $K$, since no edges join components.
A small component lies whole in one bin, so $K\in L$, and the edge is cut by
the split of $K$.
By Lemmas~\ref{lem:additive}~(iii) and~\ref{lem:split},
$\wset{\Cut{\Pone}}=\sum_{K\in L}\wset{\Cut{\Pone}\cap E(K)}\le
\sum_{K\in L}(\Ttot(K)+\wset{E(\core_K)})$.
\end{proof}

\subsection{Proof of Theorem~\ref{thm:partition}}
\label{app:thm1}

In Theorem~\ref{thm:partition}, $\Ttot$ sums $\Topt{T}$ over the trees passed to
\TreeDP, namely the tree components and attached trees of the large components,
so $\Ttot=\sum_{K\in L}\Ttot(K)$.
By Lemmas~\ref{lem:additive}~(ii) and~\ref{lem:small}, the trees of small
components contribute zero, so $\Ttot=\sum_T\Topt{T}$ over all tree components
and attached trees of $\Gp$.
Also $\wset{E(\coreL)}=\sum_{K\in L}\wset{E(\core_K)}$, since no edges join
components.

\begin{proof}[Proof of Theorem~\ref{thm:partition}]
\emph{Left inequality.}
By Lemma~\ref{lem:alg},
$\wset{\Cut{\Pone}}\le\sum_{K\in L}\Ttot(K)+\sum_{K\in L}\wset{E(\core_K)}
=\Ttot+\wset{E(\coreL)}$.
\emph{Middle inequality.}
$\Pone$ is feasible (Lemma~\ref{lem:alg}), so $\Cov{\Pone}\le\CovOPT$.
\emph{Right inequality.}
By Proposition~\ref{prop:upper} and the identity above,
$\CovOPT\le1-\Ttot/\mp$.
Regions need not be connected, so the bins of Algorithm~\ref{alg:partition}
are regions of a feasible partition, and the bound applies to $\Pone$ as well.
\end{proof}

The gap between the two sides is $\wset{E(\coreL)}/\mp$, and it comes from the
cores of the large components only.
Bin packing neither tightens nor loosens the upper bound, which depends only on
$\hubs$, $\capA$, and the graph. It reduces the number of regions without
cutting any triple.

\subsection{Remarks}
\label{app:remarks}

\paragraph{Recursive spectral bisection satisfies~\eqref{eq:star}.}
The core partitioner of Algorithm~\ref{alg:partition} runs on the core of one
component, with $\res{x}$ as node weights.
It keeps a stack of groups, starting from the whole core, and repeats on each
group $M$: if $M$ is disconnected in $\Gp[\core]$, it is replaced by its
connected components. Otherwise, if
$\wset{E(\core)\cap\Eind{M}}+\sum_{x\in M}\res{x}\le\capA$ or $|M|=1$, $M$ is
output. Otherwise $M$ is bisected by a sweep over its Fiedler
vector~\citep{fiedler1973algebraic,pothen1990partitioning}, which puts at
least one node on each side.

\begin{proposition}
\label{prop:spectral}
If $\hl{x}\le\capA$ for every node $x$ of the component, recursive spectral
bisection terminates, and its groups partition the core and
satisfy~\eqref{eq:star}.
\end{proposition}
\begin{proof}
Each replacement splits a group into nonempty proper subsets that partition it,
so the groups always partition the core, every step shrinks a group, and the
procedure terminates.
A non-singleton group is output only if it satisfies~\eqref{eq:star}.
For a singleton group $\{x\}$, the left-hand side reduces to
$\res{x}\le\capA$ by Step~1 of the proof of Lemma~\ref{lem:split}.
\end{proof}

\paragraph{Trees at one attachment point must be merged.}
\TreeDP{} solves $T_r$ with all trees attached to $r$ at once.
If each tree attached to $r$ were solved separately, each root block would have
load at most $\capA$, but all of them contain $r$ and must go into the same
region, and their union may exceed $\capA$. Step~4 of Lemma~\ref{lem:split}
would then fail.
The merging is thus needed for feasibility.
For the upper bound, Lemma~\ref{lem:restrict} also holds for each tree
separately, but the sum of the separate optima is at most the optimum of the
merged tree, since a feasible cut set of the merged tree restricts to a
feasible cut set of each tree. The bound remains valid but is looser.

\paragraph{Why not Kundu--Misra.}
One could fold each tree edge into the weight of its child,
$c(v)=w(v,\mathrm{parent}(v))+\hl{v}$, and apply the tree partitioning
algorithm of \citet{kundu1977linear}.
This charges every block not containing the root with the edge to its parent,
which is cut and does not count toward any region load.
The resulting constraint is stricter than the true one: a cut set feasible under
$c$ is truly feasible, but not conversely.
The lower bound therefore remains valid, but the upper bound does not.
For example, take the path $3-1-0-2$ with unit edge weights, $\hl{v}=0$, and
$\capA=1$.
The partition $\{\{3,1\},\{0,2\}\}$ is feasible and cuts one of three edges,
so $\CovOPT=2/3$.
Rooted at $0$, $c(1)=c(3)=1$, so the block $\{3,1\}$ has weight $2>\capA$ under
$c$, and the optimum under $c$ cuts two edges, giving the invalid upper bound
$1/3$.

\section{Partition Algorithm}
\label{app:algorithm}

\begin{figure}[t]
  \centering
  \includegraphics[width=\columnwidth]{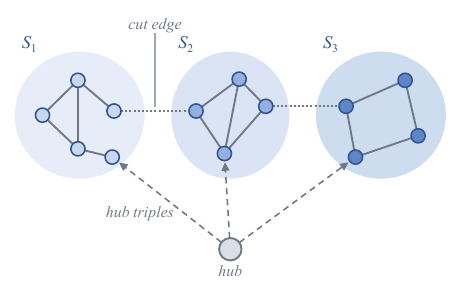}
  \caption{Partition. Entities are assigned to disjoint regions. Cut edges between regions are left uncovered, and hub nodes are removed before partitioning, with their triples counted toward the region of the non-hub endpoint.}
  \label{fig:partition-sketch}
\end{figure}

In this appendix, we present the full algorithm that partitions a KG with a
coverage guarantee.
The algorithm works in three steps: we first move hub nodes out of the
partition, then separate the tree-like part of the remaining graph from its
core, and finally partition each connected component.
After removing hubs, $\Gp$ breaks into connected components.
Large components ($\load{K}>\capA$) go through the algorithm below. Small
components are packed together by first-fit bin packing, which cuts nothing
and brings the number of non-empty regions close to the budget.
Within each large component, we use dynamic programming~\citep{lukes1974efficient}
to obtain an optimal partition of the forest part, and split the core with
recursive spectral bisection~\citep{fiedler1973algebraic,pothen1990partitioning}.
The forest part is thus solved exactly, and only the core is handled
heuristically.
Figure~\ref{fig:partition-sketch} illustrates the resulting regions.

\begin{algorithm}[t]
\small
\caption{Capacity-bounded KG partition}
\label{alg:partition}
\begin{algorithmic}[1]
\Require $\KG$, hub set $\hubs$, capacity $\capA$, core partitioner $\Apart$
\Ensure partition $\Pone$ of $V\setminus\hubs$
\State $\Gp\gets\KG-\hubs$, $\hl{x}\gets$ weight of edges between $x$ and $\hubs$
\State $\Pone\gets\emptyset$, $\mathit{Bins}\gets\emptyset$
\For{each connected component $K$ of $\Gp$}
  \If{$\load{K}\le\capA$} \Comment{small: keep whole}
    \State place $K$ into $\mathit{Bins}$ by first fit
  \Else \Comment{large: split}
    \State $\core\gets$ 2-core of $\Gp[K]$
    \If{$\core=\emptyset$} \Comment{$K$ is a tree}
      \State $F\gets\TreeDP(K,h,\capA)$, add the blocks of $K-F$ to $\Pone$
    \Else
      \For{each core node $r$ with trees of $\Gp[K]-\core$ attached}
        \State $T_r\gets r$ together with all trees attached to $r$
        \State $F\gets\TreeDP(T_r,h,\capA)$ \Comment{forest: exact}
        \State add the blocks of $T_r-F$ to $\Pone$, except the block $R_r$ containing $r$
      \EndFor
      \State $R_x\gets\{x\}$ for every other core node $x$
      \State $\res{x}\gets\load{R_x}$ for every $x\in\core$ \label{alg:res}
      \State $M_1,\dots,M_t\gets\Apart(\core,\mathrm{res},\capA)$ \Comment{core: satisfies~\eqref{eq:star}}
      \State add $\bigcup_{x\in M_j}R_x$ to $\Pone$, for $j=1,\dots,t$
    \EndIf
  \EndIf
\EndFor
\State \Return $\Pone\cup\mathit{Bins}$
\end{algorithmic}
\end{algorithm}

We prove that the coverage of Algorithm~\ref{alg:partition} is bounded from
above and below (Theorem~\ref{thm:partition}, Appendix~\ref{app:proof}).
Equivalently, its gap to the optimum is bounded by the weight of the core edges
of the large components.

\subsection{Comparison of Partition Algorithms}
\label{app:partition-compare}

\begin{figure*}[t]
  \centering
  \includegraphics[width=\textwidth]{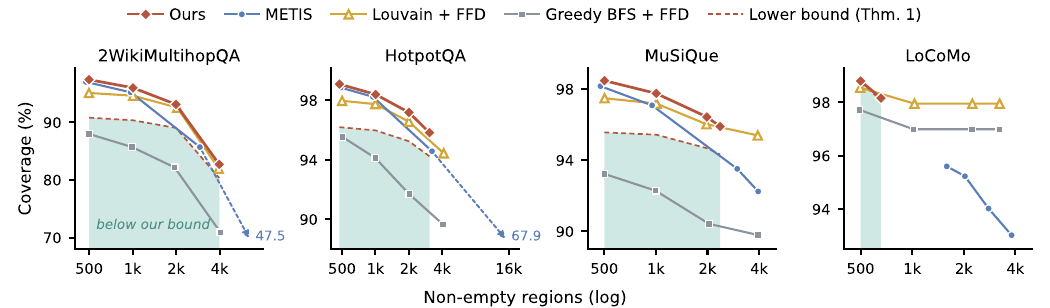}
  \caption{Coverage of partition algorithms against the number of non-empty regions (log scale) as the target $\budget$ varies from 500 to 4{,}000. The dashed line is the lower bound of Theorem~\ref{thm:partition} for our partition, and the shaded area lies below it. Arrows mark METIS points below the plotted range, with their coverage.}
  \label{fig:partition-compare}
\end{figure*}

We compare our partition with three standard partitioners on the KGs of the four
datasets: METIS \citep{karypis1998fast}, with triple counts as edge weights and
loads as vertex weights, Louvain community detection \citep{blondel2008fast},
whose oversized communities are split recursively and then packed by first-fit
decreasing, and greedy BFS growth from high-degree seeds, followed by the same
packing.
All methods share the same hub handling and capacity $\capA$, so the comparison
isolates the partitioner, and we tune each baseline so that its number of
non-empty regions lies within 5\% of the target $\budget$ whenever possible.
Table~\ref{tab:partition-compare} reports two budgets, and
Figure~\ref{fig:partition-compare} varies $\budget$ from 500 to 4{,}000.

\ours{} attains the highest coverage in all 16 settings. In five of them,
$\budget$ exceeds the number of regions that our partition can form under the hub
loads, so it uses fewer regions than the baselines.
At $\budget\approx500$ on the three multi-hop datasets, METIS trails ours by 0.2
to 0.4 points, Louvain by 1.0 to 2.3 points, and greedy BFS by 3.5 to 9.4 points.
METIS, however, cannot meet small capacities near the target: in 7 of the 16
settings, it needs 46\% to 294\% more regions than $\budget$, and its coverage
drops to 47.5\% on 2WikiMultihopQA at $\budget=4{,}000$.
At $\budget\approx2{,}000$ on the three multi-hop datasets, greedy BFS trails ours
by 5.5 to 11.0 points and METIS needs 46\% to 62\% more regions than $\budget$,
while Louvain trails by 0.4 to 0.6 points.
Since these KGs are nearly tree-structured, standard partitioners also cover most
triples. The distinct properties of ours are that it never exceeds the budget by
more than 1\% and certifies its gap to the optimum through
Theorem~\ref{thm:partition}.
On LOCOMO, all three baselines fall below this lower bound, and greedy BFS falls
below it on all four datasets.

\input{tables/partition_compare}

\section{The Second Layer}
\label{app:second}

The second layer partitions each region of $\Pone$ into groups
(Section~\ref{sec:querygen}) with capacity $\capB\le\capA$.

\paragraph{Hub-load truncation.}
At capacity $\capB$, a node may carry more than $\capB$ hub triples.
We fix in advance a rule that keeps $\capB$ designated hub triples of every
node with $\hl{x}>\capB$.
Let $\hb{x}=\min(\hl{x},\capB)$.

\paragraph{Algorithm.}
Let $\Gpone$ be $\Gp$ with the edges of $\Cut{\Pone}$ removed, that is, the
union of the $\Gp[S]$ for $S\in\Pone$.
The second layer runs the split branch of Algorithm~\ref{alg:partition}, with
capacity $\capB$ and node weights $\hb{x}$, on every connected component of
$\Gpone$, and outputs all resulting groups as $\Ptwo$.
Groups from different components are never merged.
Every component of $\Gpone$ lies in one region, so $\Ptwo$ is nested in
$\Pone$.
The edges of $\Cut{\Pone}$ are not counted in any group load.
Triples cut between groups are given to the synthesizer as triples of both
groups.

\paragraph{No packing at the second level.}
Components are not packed together at this level: a group is the unit of query
synthesis, and a group spanning unconnected components would mix unrelated
knowledge into one query.
Each group receives one anchor.
If unconnected components were packed into one group, the anchor would lie in
one of them, and the others would have no anchor.
The first level has no such issue: a region is only the unit of a refinement
call, and anchors are chosen per group.

\paragraph{Anchors and passage order.}
The anchor of a group, the entity carrying the most triples of the group (its
edges inside the group plus its hub triples), orders the passages and receives
a fallback question (Section~\ref{sec:querygen}).
Passages enter a region through their title entities.
The focus passage of an anchor is the passage titled by it or, if there is none,
the passage from which the most region triples were extracted.
Passages are ordered with the focus passages of the anchors first, in group
order, followed by the other passages of the region in corpus order, and are
added in this order while the total stays within 1,500 words. A passage that
would exceed the limit is skipped.
On LOCOMO, a passage enters the regions of the triples extracted from it, and
the source passages of the anchors' triples come first.

\section{Refinement Details}
\label{app:refine-details}

\paragraph{Retrieval and answerability.}
The partition already fixes the scope of each call, so retrieval is redundant.
The answerability judgment is made per query against the subgraph retrieved for
that query, which does not fit a batch in which all queries share one scope and
one call.

\paragraph{One fact per edit.}
We ask for one fact per triple, with an entity or a normalized value as the
object.

\paragraph{Insertion into a linked entity pair.}
The graph stores at most one edge per ordered entity pair.
An inserted triple is skipped if its two entities are already linked, in either
direction, by the same relation after normalization.
If the existing edge in the same direction carries a different relation, an LLM
judge checks whether the source passages of the region support the existing
triple.
If they do, the two relations are merged into one label (``old; new''). Otherwise,
i.e., when the passages contradict the existing triple or are insufficient to
verify it, the new relation overwrites the old one.
In both cases, the embedding of the edge is recomputed.

\paragraph{Source passages of new entities.}
When an edit creates a new entity, we record its source passage using the best
information each method provides: for \ours{}, the passage cited by the edit, for
\qbase{}, whose edits cite no passage, the passage in the question's context
that mentions the entity (or all context passages if none does), and for
\graphrefine{}, the source passage of the judged triple.

\paragraph{Edit cap.}
Every edit must cite a passage of $\ctx{S}$ as evidence, and we accept at most
$\min(240, \max(30, n))$ edits per batch, where $n$ is the number of queries in
the batch.

\paragraph{Coverage of the refiner's input.}
Because every covered triple lies in exactly one region, every covered triple
of a region with queries is placed before the refiner in exactly one batch.
Whether the queries of that region actually check it is a separate matter,
measured in Section~\ref{sec:main-results}.

\paragraph{Order of regions and repeated calls.}
Regions are refined in a fixed order, and the calls of later regions are sent in
advance on the current KG so that they run in parallel.
Before the edits of a region are written back, its input is rebuilt from the
updated KG. If the edits of earlier regions have changed it, the region is asked
again on the new input and the earlier reply is discarded.
The edits of each region thus come from one reply, given on the KG as updated by
the regions before it.
This happens for 2, 3, 5, and 103 regions on 2WikiMultihopQA, HotpotQA, MuSiQue,
and LOCOMO, respectively. On MuSiQue, 3 calls are also repeated after a truncated
output could not be parsed.
The discarded calls are included in the call and token counts of
Table~\ref{tab:cost}.
Calls that fail in transport are retried and not counted.
The judgment calls, for \texttt{replace\_edge()} and for insertions into a linked
entity pair, are counted in a separate row and included only in the total.

\section{Datasets}
\label{app:datasets}

Table~\ref{tab:datasets} gives the statistics of the four datasets, their KGs,
and the first-level partitions of \ours{}.

We set the hub threshold to the 99th percentile of the weighted degree. On
LOCOMO, we additionally treat the speakers as hubs, since most of its triples
(86.2\%) involve one of them.
The refinement calls use an output limit of 32,768 tokens.
We set $\capB=5$ using 122 questions from the seen half of 2WikiMultihopQA.
They are half, drawn at random, of the 244 questions that fail on the original KG
because a needed fact is missing from it or wrong, while their supporting
sentences state every needed fact.
Among $\capB\in\{3,5,10\}$, we chose the value for which the entity of a missing
fact is most often the anchor of its group (84, 84, and 80 of 122, ties go to the
larger $\capB$).
No unseen question was used.

\begin{figure}[t]
  \centering
  \includegraphics[width=\columnwidth]{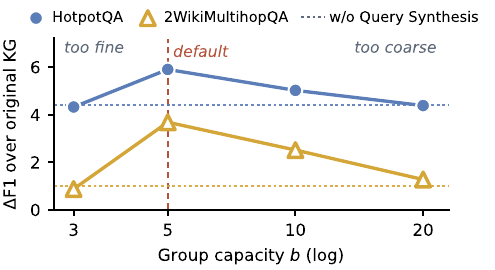}
  \caption{Downstream gain of \ours{} over the original KG (F1, mean of the two
  triple retrievers) under different group capacities $\capB$. The dashed line
  marks the default $\capB=5$. Dotted lines: \ours{} \textit{w/o Query Synthesis}.}
  \label{fig:b_sweep}
\end{figure}
The reader is Llama-3.1-8B-Instruct as served by DeepInfra
(Meta-Llama-3.1-8B-Instruct-Turbo).
When the reader's output contains no answer, we ask it once more for a final
answer, for all KGs alike.
A retriever call that fails is scored 0.

\begin{table*}[t]
\centering
\small
\setlength{\tabcolsep}{4pt}  %
\caption{Statistics of the datasets, their KGs, and the first-level partitions.
Corpus passages: distinct passage IDs. The LOCOMO corpus consists of 5,882
dialogue turns, 272 observations, and 272 session summaries.
Questions: distinct evaluation questions. The 1,000 evaluation rows of HotpotQA
contain duplicated IDs, and on LOCOMO we use the first 1,000 of its 1,533
questions.
A / B: the two halves of Section~\ref{sec:settings}. \qbase{} refines the KG
with A.
On 2WikiMultihopQA, the 244 questions that fail on the original KG because a
needed fact is missing from it or wrong, while their supporting sentences state
every needed fact, are split evenly between the halves, and the other 756
questions are assigned at random. On the other datasets, the halves are a random
split (seed 2026 throughout).
Triples: $\wset{E}$, without self-loops.
Hub threshold: the 99th percentile of the weighted degree. On LOCOMO, the 18
speakers are also hubs.}
\label{tab:datasets}
\begin{tabular}{lcccc}
\toprule
 & 2WikiMultihopQA & HotpotQA & MuSiQue & LOCOMO \\
\midrule
Corpus passages & 6,119 & 9,221 & 11,655 & 6,424 \\
Evaluation questions & 1,000 & 944 & 1,000 & 1,000 \\
A / B & 500 / 500 & 472 / 472 & 500 / 500 & 500 / 500 \\
KG extraction model & Qwen2.5-3B-Instruct & AutoGraph-R1~\citep{tsang2025autographr1} & AutoGraph-R1 & Qwen2.5-3B-Instruct \\
Triples & 38,600 & 42,248 & 50,480 & 7,619 \\
\midrule
Hub threshold & 15 & 10 & 10 & 6 \\
$\budget$ & 500 & 472 & 500 & 500 \\
Capacity $\capA$ & 123 & 111 & 149 & 16 \\
Non-empty regions & 500 & 473 & 501 & 500 \\
$\Cov{\Pone}$ & 0.9742 & 0.9909 & 0.9847 & 0.9880 \\
\bottomrule
\end{tabular}
\end{table*}

\section{Baselines}
\label{app:baselines}

\paragraph{DeepRefine.}
We run the official implementation of DeepRefine~\citep{huang2026deeprefine} with
its own prompts (Appendix~\ref{app:prompts}) and DeepSeek-V4.1-Flash, without
fine-tuning, whereas the original policy is trained with reinforcement learning.
For each question, the model judges whether the question is answerable from the
top-10 retrieved triples.
If it is, the KG is left unchanged. Otherwise, the subgraph is expanded and
judged again, for up to three rounds in total with at most 10, 30, and 50
triples, and the model then analyzes the errors and generates actions.
The actions are inserting an edge, deleting an edge, and replacing a node.
An insertion between two entities that are already linked leaves the KG
unchanged, as in the original implementation.
The prompt asks for at most 10 actions, and we execute the first five, the
default of the official evaluation script.
Besides the question and the retrieved triples, the model receives the source
text that comes with the question: its candidate passages on the three multi-hop
datasets, and its annotated evidence turns on LOCOMO.
It does not receive the answer.
We process all questions of the seen half in file order, each on the KG edited by
the previous ones, whereas the original work selects a subset of the benchmark
questions.
Inserted edges are embedded in the same way as the edges of the original KG.
After a node replacement, we drop index entries of edges no longer in the graph.

\paragraph{GraphRefine.}
We reimplement GraphRefine~\citep{kim2026graphrefine} with its refiner prompt
(Appendix~\ref{app:prompts}) and DeepSeek-V4.1-Flash, without fine-tuning, whereas
the original work fine-tunes Llama-2-7B.
Each triple of the original KG that links two different entities is judged in one
call, with the passages it was extracted from, up to 8,000 characters, and
without any benchmark question.
The model returns one of four operations: keep the triple, delete it, fix its
meaning, or rewrite its wording. No operation adds a triple.
All judgments are made on the original KG, and their results are written back
together.
An entity in the output is mapped to the existing entity of the same name, or
added if there is none.
As the KG stores one edge per ordered entity pair, an output whose pair is
already taken is dropped (572 outputs on 2WikiMultihopQA, 831 on HotpotQA, 950 on
MuSiQue, and 339 on LOCOMO).
A triple whose response cannot be parsed is kept.

\section{Significance Tests}
\label{app:significance}

Table~\ref{tab:significance} compares \ours{} with both baselines and with the
original KG by paired permutation tests over questions, for each retrieval
setting and dataset and for the questions of the four datasets pooled.

\input{tables/significance}

\section{Coverage in Practice}
\label{app:coverage-practice}

The guarantees above concern partition coverage.
Two losses separate it from realized query coverage.
First, the anchor candidates exclude the entities of $\Nset$
(Appendix~\ref{app:hubs}), so a group whose entities all lie in $\Nset$ has
no eligible anchor.
Second, the synthesizer may return no question for a group with an anchor.
Table~\ref{tab:coverage-practice} reports the first level and both losses.

\begin{table*}[t]  %
\centering
\small
\setlength{\tabcolsep}{6pt}
\caption{Partition coverage and the losses of query synthesis. On LOCOMO, most triples involve a speaker and are hub triples, which are not edges of $\Gp$.}
\label{tab:coverage-practice}
\begin{tabular}{lcccc}
\toprule
 & 2Wiki & HotpotQA & MuSiQue & LOCOMO \\
\midrule
\multicolumn{5}{l}{\emph{First level}} \\
Capacity $\capA$ & 123 & 111 & 149 & 16 \\
Non-empty regions & 500 & 473 & 501 & 500 \\
$\Cov{\Pone}$ & 0.9742 & 0.9909 & 0.9847 & 0.9880 \\
Lower bound, Theorem~\ref{thm:partition} & 0.9082 & 0.9620 & 0.9556 & 0.9873 \\
Upper bound, Theorem~\ref{thm:partition} & 0.9999 & 0.9999 & 1.0000 & 0.9917 \\
Forest edges / edges of $\Gp$ & 87.8\% & 94.5\% & 93.9\% & 96.1\% \\
Forest edges / $\mp$ & 73.4\% & 80.0\% & 78.0\% & 13.1\% \\
Gap $\wset{E(\coreL)}/\mp$ & 0.0916 & 0.0379 & 0.0444 & 0.0044 \\
\midrule
\multicolumn{5}{l}{\emph{Query synthesis}} \\
Groups without an eligible anchor & 3 & 28 & 41 & 33 \\
Anchored groups with no question & 100 & 1,196 & 2,898 & 3 \\
Non-empty regions with a query & 500 / 500 & 473 / 473 & 501 / 501 & 499 / 500 \\
\bottomrule
\end{tabular}
\end{table*}

\subsection{Entities Covered and Edited}
\label{app:coverage-def}

Table~\ref{tab:coverage-entities} counts entities of the original KG.
For \qbase{}, the entities covered are the head and tail entities of the
original triples whose source passages include a gold passage of one of its
queries. For \ours{}, they are the head and tail entities of the original
triples whose source passages include a passage that the synthesizer returned
as supporting one of its queries.
The entities edited are the original entities among the endpoints of the
accepted edits.
Both percentages are taken over all entities of the original KG.
The two methods use the same number of refinement units: 500/500 on
2WikiMultihopQA, 472/473 on HotpotQA, 500/501 on MuSiQue, and 500/499 on LOCOMO
(\qbase{}/\ours{}).
On LOCOMO, one region holds a single entity that cannot serve as an anchor, so it
receives no query and no call.

\section{Cost Analysis}
\label{app:cost}
Table~\ref{tab:cost} reports the cost of \ours{}, DeepRefine, and GraphRefine,
estimated from the token counts of logged calls with the same throughput
constants for all methods.
Query synthesis accounts for most of the tokens of \ours{}, as it issues one call
per group with the context of the whole region.
Since regions are disjoint, the calls of \ours{} can run in parallel, and we
estimate its time for 128 parallel calls, whereas DeepRefine processes questions
sequentially as its edits accumulate, and GraphRefine judges each triple
independently.
\ours{} synthesizes 14,937 to 98,044 queries per dataset.

\input{tables/cost}

\section{Seen and Edited Parts of the KG}
\label{app:coverage}

Table~\ref{tab:coverage-full} reports how much of the KG each method sees and
edits.
A triple is seen by DeepRefine if it appears in the KG context of one of its
calls, and by \ours{} if it lies in the region of a refinement call.
Each triple shown in a call is matched to the original KG by the names of its
head, relation, and tail, or else by the names of its head and tail. Triples
that match none, such as those added by earlier edits, are not counted.
The entities seen are the endpoints of the matched triples, and the entities
edited are the original entities among the endpoints of the net changes to the
KG.
DeepRefine sees 18.6\% to 48.6\% of the entities, more than its query coverage in
Table~\ref{tab:coverage-entities}, as retrieval also returns triples from other
passages, and edits 1.5\% to 2.1\% of the entities on the multi-hop datasets and
16.5\% on LOCOMO.
\ours{} sees 96.8\% to 99.99\% of the entities and edits 27.6\% to 37.7\%.

\begin{table*}[t]
\centering
\small
\setlength{\tabcolsep}{3pt}  %
\caption{Gold-passage shares and the part of the KG seen and edited by each method (counts and percentages).}
\label{tab:coverage-full}
\begin{tabular}{lcccc}
\toprule
 & 2WikiMultihopQA & HotpotQA & MuSiQue & LOCOMO \\
\midrule
Questions (all / seen half) & 1,000 / 500 & 944 / 472 & 1,000 / 500 & 1,000 / 500 \\
Corpus passages & 6,119 & 9,221 & 11,655 & 6,424 \\
Gold passages / corpus (all questions) & 2,339 (38.23\%) & 1,870 (20.28\%) & 1,456 (12.49\%) & 918 (14.29\%) \\
Gold passages / corpus (seen half) & 1,189 (19.43\%) & 936 (10.15\%) & 873 (7.49\%) & 559 (8.70\%) \\
\midrule
Triples in the original KG, $\wset{E}$ & 38,600 & 42,248 & 50,480 & 7,619 \\
Triples from gold passages / $\wset{E}$ (all questions) & 19,609 (50.80\%) & 7,956 (18.83\%) & 6,452 (12.78\%) & 1,064 (13.97\%) \\
Triples from gold passages / $\wset{E}$ (seen half) & 10,283 (26.64\%) & 3,982 (9.43\%) & 3,927 (7.78\%) & 672 (8.82\%) \\
Entities in the original KG & 37,662 & 52,356 & 63,373 & 6,918 \\
\midrule
Refinement units of \qbase{} (questions) & 500 & 472 & 500 & 500 \\
Refinement units of \ours{} (batches) & 500 & 473 & 501 & 499 \\
\midrule
Triples seen by \qbase{} / $\wset{E}$ & 12,682 (32.85\%) & 12,618 (29.87\%) & 11,013 (21.82\%) & 3,589 (47.11\%) \\
Triples seen by \ours{} / $\wset{E}$ & 37,604 (97.42\%) & 41,477 (98.18\%) & 49,266 (97.60\%) & 7,481 (98.19\%) \\
Entities seen by \qbase{} / entities & 12,654 (33.60\%) & 13,699 (26.17\%) & 11,792 (18.61\%) & 3,365 (48.64\%) \\
Entities seen by \ours{} / entities & 37,659 (99.99\%) & 50,661 (96.76\%) & 61,632 (97.25\%) & 6,888 (99.57\%) \\
Entities edited by \qbase{} / entities & 565 (1.50\%) & 1,111 (2.12\%) & 1,070 (1.69\%) & 1,144 (16.54\%) \\
Entities edited by \ours{} / entities & 11,597 (30.79\%) & 19,738 (37.70\%) & 20,096 (31.71\%) & 1,907 (27.57\%) \\
\bottomrule
\end{tabular}
\end{table*}

\section{Quality of Edits}
\label{app:edit-quality}

We sample edits and synthesized questions and label them with an LLM judge
(Claude Opus 5.5, temperature 0).
The judge prompts are shown in Figures~\ref{fig:judge-edit}
and~\ref{fig:judge-question}.

\input{tables/edit_quality}

\paragraph{Edits.}
For each dataset, we sample 50 edits that write a triple into the KG from
\ours{} and from DeepRefine (seed 2026).
The judge receives the edit and the passages the refiner saw when making it,
$\ctx{S}$ for \ours{} and the context paragraphs of the question for DeepRefine,
without marking the passage the edit cites.
It labels the edit as supported if a passage states the fact, possibly in other
words, unsupported if no passage states it, and contradicted if a passage states
an incompatible fact.

As shown in Table~\ref{tab:edit-quality}, 90.0\% of the edits of \ours{} are
supported and none is contradicted, against 68.5\% supported for DeepRefine.
A frequent error of DeepRefine is to write content of the question into the KG:
asked what James did on 16 March 2022, it inserts this date, while the passage
says only ``yesterday''.
\ours{} withholds the answers of the synthesizer from the refiner
(Section~\ref{sec:querygen}), and none of its sampled edits writes content of a
question into the KG.

\paragraph{Questions.}
We also sample 50 defect questions per dataset and give the judge the question
with the triples and passages of its region, without the answer of the
synthesizer.
Of these questions, 86.0\% can be answered from the passages, and 56.5\% target a
fact that is missing from or incorrect in the triples while the passages state
it.
Most of the remaining questions ask for facts that the triples already state.

\paragraph{Case study.}
Table~\ref{tab:case-study} shows two edits in an example region of
2WikiMultihopQA, which contains the musician Keith Emerson.
Before refinement, the triples state that he reunited with his bandmate Greg
Lake but not when, and they attach a description of his band, Emerson, Lake \&
Palmer, to Emerson himself.
Among the questions synthesized for this region, one asks ``When did Keith
Emerson reunite with Greg Lake for a duo tour?'', and another asks ``What
relation does the triple `Keith Emerson | was one of the best-known progressive
rock groups of | the era' incorrectly state?''
The refiner inserts the year 2010, citing the sentence ``He reunited with ELP
bandmate Greg Lake in 2010 for a duo tour, culminating in a one-off ELP reunion
show in London to celebrate the band's 40th anniversary.''
It also moves the description to the band, citing ``Emerson, Lake \& Palmer were
commercially successful through much of the 1970s, becoming one of the best-known
progressive rock groups of the era.''

\begin{table*}[t]
\centering
\small
\setlength{\tabcolsep}{4pt}
\caption{Two edits in an example region of 2WikiMultihopQA. Triples are written as head | relation | tail.}
\label{tab:case-study}
\begin{tabular}{@{}ll@{}}
\toprule
\multicolumn{2}{@{}l}{\texttt{insert\_edge()}: a missing fact} \\
\midrule
Before & Keith Emerson | reunited with ELP bandmate | Greg Lake \\
Added & Keith Emerson | reunited with Greg Lake for a duo tour in | 2010 \\
\midrule
\multicolumn{2}{@{}l}{\texttt{replace\_edge()}: an incorrect fact} \\
\midrule
Before & Keith Emerson | was one of the best-known progressive rock groups of | the era \\
After & Emerson, Lake \& Palmer | was one of the best-known progressive rock groups of | the era \\
\bottomrule
\end{tabular}
\end{table*}

\section{Edit Budget in the Ablations}
\label{app:edit-budget}
\ours{} \emph{w/o Query Synthesis} receives in every region the same edit cap as
\ours{}, computed from the number of queries \ours{} synthesizes for that region.
Under this budget, it proposes 37\% to 67\% as many edits as \ours{}, and the
cap truncates 2.0\% to 9.6\% of its proposals, against 3.3\% to 9.8\% for
\ours{}.
The drop in Table~\ref{tab:ablation} thus does not stem from a smaller budget:
without queries, the refiner finds fewer edits to make.
\ours{} \emph{w/o Partition} applies the same cap formula to its own regions,
whose overlapping queries give it a budget 6\% to 85\% larger than that of
\ours{}.
On LOCOMO, where passages enter a region through the triples extracted from
them, \ours{} \emph{w/o Query Synthesis} orders the source passages of the region
triples by the largest within-region degree of an endpoint of the triples they
support, instead of by title entity.

\section{KGs Built by DeepSeek-V4.1-Flash}
\label{app:reextract}

\paragraph{Extraction.}
We build the KG of each dataset with DeepSeek-V4.1-Flash as the extractor,
through the same constructor and prompt as the original KGs. Only the extraction
model changes.
Table~\ref{tab:reextract-setup} gives the sizes of the original KGs and of the
KGs built by DeepSeek-V4.1-Flash (DeepSeek KGs below).

\paragraph{Setup of \ours{}.}
\ours{} uses the same hub rule, $\capB=5$, and the capacities $\capA$ of the
original KGs, except on LOCOMO.
On the DeepSeek KG of LOCOMO, an entity that is not a hub has hub load 17, above
$\capA=16$, so following Section~\ref{sec:partition} we take the smallest
$\capA$ that satisfies the premise of Theorem~\ref{thm:partition}, $\capA=17$.
We make two changes.
First, the regions that the partition cuts from large components are packed
together with the small components by the bin packing of
Section~\ref{sec:partition}. This only repacks blocks that are already cut, so
no further edge is cut.
Second, the write-back follows two more rules: an entity created by an edit is
linked to an existing entity with the same normalized name, and an insertion is
skipped when the two entities, or entities with the same normalized names, are
already linked by an equivalent relation.
Table~\ref{tab:reextract-setup} also gives the number of regions and the
write-back statistics.
Between 48.3\% and 80.1\% of valid edits are skipped because an equivalent
relation already exists.

\paragraph{Results.}
As in the ablations, we report the two triple retrievers, which reflect the
changes to the KG most directly. ToG retrieves the top 20 paths on both the
original and the DeepSeek KGs, as the latter are larger.
Table~\ref{tab:reextract-full} gives their F1 on the original and DeepSeek KGs
without and with \ours{}, on all questions.
Averaged over the two, \ours{} improves F1 by 4.62 points on the original KGs
and by 1.28 points on the DeepSeek KGs (both $p<0.001$).
On the DeepSeek KGs, the gain is 1.43 points with Subgraph ($p=0.002$) and 1.12
points with ToG ($p=0.044$). On the original KGs, it is 3.53 and 5.70 points
(both $p<0.001$).

\paragraph{Cost.}
Table~\ref{tab:reextract-cost} gives the calls, tokens, and cost of \ours{} on
the DeepSeek KGs, at the list price of DeepSeek-V4.1-Flash (\$0.20 and \$0.60
per million input and output tokens).
These costs are upper bounds, as cached input tokens are billed at a lower price
that the logs do not record.
Evaluation calls are not included.

\begin{table*}[t]
\centering
\small
\caption{Sizes of the original and DeepSeek KGs, the partition of \ours{} on the
DeepSeek KGs, and its write-back. Triples and entities are counted on the
exported KGs (relation edges and entity nodes), so the triple counts of the
original KGs differ slightly from Table~\ref{tab:datasets}. On LOCOMO, the
speakers are also hubs. Valid edits: edits that pass the evidence, format, and
edit-cap checks. Skipped: insertions whose two entities are already linked by an
equivalent relation. New edges: insertions written as a new edge.}
\label{tab:reextract-setup}
\begin{tabular}{lcccc}
\toprule
 & 2WikiMultihopQA & HotpotQA & MuSiQue & LOCOMO \\
\midrule
Triples, original KG & 38,667 & 44,723 & 53,032 & 7,635 \\
Triples, DeepSeek KG & 70,185 & 125,879 & 139,225 & 18,190 \\
Entities, original KG & 37,662 & 52,356 & 63,373 & 6,918 \\
Entities, DeepSeek KG & 57,294 & 105,573 & 122,330 & 15,675 \\
\midrule
Hub threshold & 22 & 18 & 16 & 10 \\
Capacity $\capA$ & 123 & 111 & 149 & 17 \\
Regions & 530 & 1,038 & 865 & 974 \\
\midrule
Valid edits & 67,179 & 120,885 & 120,820 & 30,529 \\
Skipped & 49,325 (73.4\%) & 93,926 (77.7\%) & 96,759 (80.1\%) & 14,753 (48.3\%) \\
New edges & 12,343 & 19,484 & 16,802 & 9,229 \\
\bottomrule
\end{tabular}
\end{table*}

\begin{table*}[t]
\centering
\small
\caption{F1 (\%) of Subgraph (top-$\topk=10$) and ToG (top-$\topk=20$) on the
original and DeepSeek KGs without and with \ours{}, on all questions. Bold: the
difference from the KG above has $p<0.05$ (paired permutation test, not
corrected for multiple comparisons).}
\label{tab:reextract-full}
\begin{tabular}{llcccc}
\toprule
Retriever & KG & 2WikiMultihopQA & HotpotQA & MuSiQue & LOCOMO \\
\midrule
\multirow{4}{*}{Subgraph} & Original & 40.26 & 35.09 & 13.46 & 25.53 \\
 & Original + \ours{} & \textbf{42.97} & \textbf{40.97} & \textbf{16.30} & \textbf{28.36} \\
 & DeepSeek & 44.43 & 42.60 & 18.38 & 30.41 \\
 & DeepSeek + \ours{} & 45.33 & 43.90 & \textbf{20.06} & \textbf{32.24} \\
\midrule
\multirow{4}{*}{ToG} & Original & 45.89 & 31.62 & 12.81 & 24.29 \\
 & Original + \ours{} & \textbf{50.32} & \textbf{41.83} & \textbf{16.79} & \textbf{28.73} \\
 & DeepSeek & 50.67 & 46.78 & 22.60 & 29.01 \\
 & DeepSeek + \ours{} & 52.56 & 47.42 & 23.19 & 30.36 \\
\bottomrule
\end{tabular}
\end{table*}

\begin{table*}[t]
\centering
\small
\caption{Cost of \ours{} on the DeepSeek KGs, at list price (upper bounds).
Judgment: the judgment of existing relations (Appendix~\ref{app:refine-details}).}
\label{tab:reextract-cost}
\begin{tabular}{llrrrr}
\toprule
Dataset & Part & Calls & Input tokens (M) & Output tokens (M) & Cost (\$) \\
\midrule
\multirow{3}{*}{2WikiMultihopQA} & Synthesis & 12,907 & 50.60 & 10.44 & 16.38 \\
 & Refinement & 546 & 3.77 & 7.36 & 5.17 \\
 & Judgment & 5,364 & 8.91 & 0.21 & 1.91 \\
\midrule
\multirow{3}{*}{HotpotQA} & Synthesis & 24,562 & 84.93 & 18.99 & 28.38 \\
 & Refinement & 1,072 & 6.41 & 13.23 & 9.22 \\
 & Judgment & 7,156 & 10.20 & 0.27 & 2.20 \\
\midrule
\multirow{3}{*}{MuSiQue} & Synthesis & 42,945 & 135.67 & 16.80 & 37.21 \\
 & Refinement & 907 & 6.91 & 13.92 & 9.73 \\
 & Judgment & 7,051 & 12.23 & 0.27 & 2.61 \\
\midrule
\multirow{3}{*}{LOCOMO} & Synthesis & 10,542 & 12.58 & 2.78 & 4.18 \\
 & Refinement & 1,129 & 2.09 & 2.65 & 2.01 \\
 & Judgment & 6,354 & 5.73 & 0.22 & 1.28 \\
\bottomrule
\end{tabular}
\end{table*}

\renewcommand{\dbltopfraction}{0.9}
\section{Prompts}
\label{app:prompts}

\ours{} uses the prompts of Figures~\ref{fig:prompt-synthesis} (query synthesis),
\ref{fig:prompt-refine} (refinement), and~\ref{fig:prompt-judge} (judgment of
existing triples), and \ours{} \textit{w/o Query Synthesis} refines with that of
Figure~\ref{fig:prompt-noq}.
Figure~\ref{fig:prompt-deeprefine} gives the prompts of DeepRefine,
Figure~\ref{fig:prompt-graphrefine} that of GraphRefine, and
Figures~\ref{fig:judge-edit} and~\ref{fig:judge-question} those of the LLM judges
(Appendix~\ref{app:edit-quality}).
Names in blue are filled in for each call.

\clearpage
\begin{figure*}[!htbp]
\begin{promptbox}{Prompt Template for Query Synthesis}
\promptrole{System:}
\begin{lstlisting}[style=prompt]
You check a knowledge graph against source passages and write questions about its
defects. You use only the triples and passages given, not outside knowledge.
\end{lstlisting}
\promptrole{User:}
\begin{lstlisting}[style=prompt]
Knowledge-graph triples of this part of the graph (subject | relation | object):
`\promptvar{TRIPLES}`

Source passages:
`\promptvar{PASSAGES}`

This group (work on this group only):
Anchor: `\promptvar{ANCHOR}`
Entities of the group:
`\promptvar{ENTITIES}`
Triples of the group (those with a group entity as subject or object):
`\promptvar{GROUP\_TRIPLES}`

Find every defect of the triples about this group's entities. Go through the group's
entities one by one, every entity listed, not only the anchor: for each entity, compare
what the passages state about it with the triples about it, and find every fact about it
that the passages state and the triples miss (missing) or state wrongly (wrong). For each
defect, write one question that the passages answer but the triples cannot answer or
answer wrongly; give its short answer, the ids of the passages it rests on, and the defect
type (missing / wrong). There is no limit on the number of questions. Only if you truly
find no defect for this group, write one ordinary question about the anchor that the
passages answer, and mark it "none".

List each defect exactly once. Never output a question you have already written in this
response, and never restate the same defect in different words. When you have listed every
defect you can find, stop immediately and close the list.

Return JSON only:
{"questions": [
  {"question": "question text", "answer": "short answer", "passages": ["P2"], "defect": "missing"}
]}
\end{lstlisting}
\tcblower
\promptrole{Output:}
\begin{lstlisting}[style=promptoutput]
{"questions": [
  {"question": "question text", "answer": "short answer", "passages": ["P2"], "defect": "missing"}
]}
\end{lstlisting}
\end{promptbox}
\caption{Prompt for defect-oriented query synthesis (Section~\ref{sec:querygen}), sent once per group.}
\label{fig:prompt-synthesis}
\end{figure*}

\begin{figure*}[!htbp]
\begin{promptbox}{Prompt Template for Region-Batched Refinement}
\promptrole{System:}
\begin{lstlisting}[style=prompt]
You check a knowledge graph against source passages for a batch of questions. You
judge only from the triples and passages given, not from outside knowledge.
\end{lstlisting}
\promptrole{User:}
\begin{lstlisting}[style=prompt]
Knowledge-graph triples of this part of the graph (subject | relation | object):
`\promptvar{TRIPLES}`

Source passages:
`\promptvar{PASSAGES}`

Questions:
`\promptvar{QUERIES}`

List the edits that would let the triples answer the questions. Two operations:
- insert: a fact the passages state explicitly that none of the triples gives.
- replace: a triple of the list above that the passages contradict; give the old
  triple exactly as listed and the corrected triple, which keeps at least one of the
  old triple's two entities. Use replace only when the passages contradict the old
  triple. Do not use it to reword a triple, or to add more specific information
  (add that with insert).

Rules for every triple you write:
- One triple states one fact. If a sentence gives several facts, write several
  triples.
- The object is an entity or a canonical value (a date, a place, a number, a
  nationality, a name), not a descriptive phrase.
- When you refer to an entity that already appears in the triples, use its name
  exactly as written there.
- Do not propose a triple the list above already contains.

Every edit names the question it is for, the passage it rests on (its id, such as
P2) and quotes, word for word, the sentence of that passage that supports it. At
most `\promptvar{MAX\_EDITS}` edits. If nothing needs changing, give an empty list.

Return JSON only:
{"edits": [
  {"qid": "Q2", "op": "insert", "triple": ["subject", "relation", "object"], "passage": "P1", "evidence": "quoted sentence"},
  {"qid": "Q3", "op": "replace", "old": ["subject", "relation", "object"], "triple": ["subject", "relation", "object"], "passage": "P2", "evidence": "quoted sentence"}
]}
\end{lstlisting}
\tcblower
\promptrole{Output:}
\begin{lstlisting}[style=promptoutput]
{"edits": [
  {"qid": "Q2", "op": "insert", "triple": ["subject", "relation", "object"], "passage": "P1", "evidence": "quoted sentence"},
  {"qid": "Q3", "op": "replace", "old": ["subject", "relation", "object"], "triple": ["subject", "relation", "object"], "passage": "P2", "evidence": "quoted sentence"}
]}
\end{lstlisting}
\end{promptbox}
\caption{Prompt for region-batched refinement (Section~\ref{sec:refine}), sent once per region with all its queries.}
\label{fig:prompt-refine}
\end{figure*}

\begin{figure*}[!htbp]
\begin{promptbox}{Prompt Template for Judging an Existing Triple}
\promptrole{System:}
\begin{lstlisting}[style=prompt]
You check edits made to a knowledge graph against the source passages the
editor was given. You judge only from the passages, not from outside knowledge.
\end{lstlisting}
\promptrole{User:}
\begin{lstlisting}[style=prompt]
An editing system changed a knowledge graph while working on this question:
`\promptvar{QUESTION}`

The edit:
`\promptvar{EDIT}`

Source passages:
`\promptvar{PASSAGES}`

Judge the edit against the passages:
- "correct": the passages support the edit. An inserted fact is stated in the
  passages (the wording may differ); a deleted fact is wrong according to the
  passages, or repeats a fact that is stated better elsewhere; a replaced
  entity name and its new name refer to the same entity.
- "incorrect": the passages contradict the edit, or the edit is plainly wrong:
  an inserted fact the passages state differently, a deleted fact the passages
  state, a replacement that merges two different entities.
- "unknown": the passages do not say enough to tell.

Return JSON only:
{"verdict": "correct" or "incorrect" or "unknown", "reason": "one short sentence"}
\end{lstlisting}
\tcblower
\promptrole{Output:}
\begin{lstlisting}[style=promptoutput]
{"verdict": "correct" or "incorrect" or "unknown", "reason": "one short sentence"}
\end{lstlisting}
\end{promptbox}
\caption{Prompt for judging an existing triple during refinement, sent before a replacement removes the triple and when an insertion meets an edge with a different relation (Appendix~\ref{app:refine-details}). The edit filled in is the existing triple, written as an insertion.}
\label{fig:prompt-judge}
\end{figure*}

\begin{figure*}[!htbp]
\begin{promptbox}{Prompt Template for Refinement without Query Synthesis}
\promptrole{System:}
\begin{lstlisting}[style=prompt]
You check a knowledge graph against source passages. You
judge only from the triples and passages given, not from outside knowledge.
\end{lstlisting}
\promptrole{User:}
\begin{lstlisting}[style=prompt]
Knowledge-graph triples of this part of the graph (subject | relation | object):
`\promptvar{TRIPLES}`

Source passages:
`\promptvar{PASSAGES}`

List the edits to the triples. Two operations:
- insert: a fact the passages state explicitly that none of the triples gives.
- replace: a triple of the list above that the passages contradict; give the old
  triple exactly as listed and the corrected triple, which keeps at least one of the
  old triple's two entities. Use replace only when the passages contradict the old
  triple. Do not use it to reword a triple, or to add more specific information
  (add that with insert).

Rules for every triple you write:
- One triple states one fact. If a sentence gives several facts, write several
  triples.
- The object is an entity or a canonical value (a date, a place, a number, a
  nationality, a name), not a descriptive phrase.
- When you refer to an entity that already appears in the triples, use its name
  exactly as written there.
- Do not propose a triple the list above already contains.

Every edit names the passage it rests on (its id, such as P2) and quotes, word for
word, the sentence of that passage that supports it. At most `\promptvar{MAX\_EDITS}` edits. If
nothing needs changing, give an empty list.

Return JSON only:
{"edits": [
  {"op": "insert", "triple": ["subject", "relation", "object"], "passage": "P1", "evidence": "quoted sentence"},
  {"op": "replace", "old": ["subject", "relation", "object"], "triple": ["subject", "relation", "object"], "passage": "P2", "evidence": "quoted sentence"}
]}
\end{lstlisting}
\tcblower
\promptrole{Output:}
\begin{lstlisting}[style=promptoutput]
{"edits": [
  {"op": "insert", "triple": ["subject", "relation", "object"], "passage": "P1", "evidence": "quoted sentence"},
  {"op": "replace", "old": ["subject", "relation", "object"], "triple": ["subject", "relation", "object"], "passage": "P2", "evidence": "quoted sentence"}
]}
\end{lstlisting}
\end{promptbox}
\caption{Prompt for the refinement of \ours{} \textit{w/o Query Synthesis} (Section~\ref{sec:ablation}), sent once per region.}
\label{fig:prompt-noq}
\end{figure*}

\begin{figure*}[!htbp]
\begin{promptbox}{Prompt Template for DeepRefine}[\scriptsize]
\promptrole{System:}
\begin{lstlisting}[style=prompt]
As an advanced judgement assistant, your task is to judge whether the given question is answerable based on the provided KG context.

Evaluate whether the given question is answerable based on the provided KG context. Output your judgment in the following format:
`\prompttag{<judge>}`Yes`\prompttag{</judge>}` or `\prompttag{<judge>}`No`\prompttag{</judge>}`

**Important:** You must think carefully about the question and the KG context before making your judgment. And output your judgment result directly in the specified format.
\end{lstlisting}
\promptrole{User (first turn, answerability judgment):}
\begin{lstlisting}[style=prompt]
Question: `\promptvar{question}`
Knowledge Graph (KG) context: `\promptvar{triples\_string}`
\end{lstlisting}
\promptrole{User (second and third turns, judgment after expansion):}
\begin{lstlisting}[style=prompt]
Additional Knowledge Graph (KG) context:
`\promptvar{triples\_string}`

Using the original question and all KG context in this conversation, judge answerability again.
Output only `\prompttag{<judge>}`Yes`\prompttag{</judge>}` or `\prompttag{<judge>}`No`\prompttag{</judge>}`.
\end{lstlisting}
\promptrole{User (error abduction):}
\begin{lstlisting}[style=prompt]
As an advanced error abduction assistant, your task is to analyze the error reasons based on the given interaction history.

Analyze the reasons of the unanswerable questions based on the given interaction history from the incompleteness, incorrectness, and redundancy perspectives. Output your analysis in the following format:
`\prompttag{<abduction>}`...`\prompttag{</abduction>}`

**Important:** You must think carefully about the interaction history before making your analysis. And output your analysis result directly in the specified format.

The KG expansion stage is complete.
Using the original question, all KG context, and judgement results already present in this conversation,
analyze why the question was initially unanswerable.
\end{lstlisting}
\promptrole{User (action generation):}
\begin{lstlisting}[style=prompt]
As an advanced knowledge graph refinement assistant, your task is to generate a series of actions (**within 10 actions**) to refine the given KG to make it more suitable for answering the given question.

Based on the given KG and the analysed error reasons, refine the given KG to make it more easily for retrieval and answering the given question. You have the following three types of actions to conduct:

- insert_edge(subject, relation, object): Insert a new edge into the KG to complete the missing information.
- delete_edge(subject, relation, object): Delete an edge from the KG to remove the redundant information or conflicting information.
- replace_node(old_entity, new_entity): Replace an entity in the KG to correct the errors or deal with disambiguation.

Output a series of actions (**within 10 actions**) in the following format:
`\prompttag{<refinement>}`insert_edge("...", "...", "...")|delete_edge("...", "...", "...")|replace_node("...", "...")|...`\prompttag{</refinement>}`

**Important:** You must think carefully about the given KG and the analysed error reasons before making your refinement. DO NOT DELETE ANY IRRELEVANT TRIPLES FROM THE ORIGINAL KG. TRY TO KEEP THE ORIGINAL KG AS MUCH AS POSSIBLE. DO NOT GENERATE TOO MANY ACTIONS. And output your refinement result directly in the specified format.

Given the Original Text:
`\promptvar{original\_text}`

Using the original question, accumulated KG context, and the abduction immediately above, generate the graph refinement actions.
\end{lstlisting}
\promptrole{User (format retry, if the response cannot be parsed):}
\begin{lstlisting}[style=prompt]
Your previous output could not be parsed. You MUST wrap your refinement actions inside `\prompttag{<refinement>}`...`\prompttag{</refinement>}` tags. Use ONLY the following functions, separated by |:
  insert_edge("subject", "relation", "object")
  delete_edge("subject", "object")
  replace_node("old_entity", "new_entity")
Example:
`\prompttag{<refinement>}`insert_edge("Albert Einstein", "born_in", "Ulm") | delete_edge("Albert Einstein", "Berlin")`\prompttag{</refinement>}`
Try again. Output ONLY the `\prompttag{<refinement>}`...`\prompttag{</refinement>}` block.
\end{lstlisting}
\tcblower
\promptrole{Output:}
\begin{lstlisting}[style=promptoutput]
`\prompttag{<judge>}`Yes`\prompttag{</judge>}` or `\prompttag{<judge>}`No`\prompttag{</judge>}`
`\prompttag{<abduction>}`...`\prompttag{</abduction>}`
`\prompttag{<refinement>}`insert_edge("...", "...", "...")|delete_edge("...", "...", "...")|replace_node("...", "...")|...`\prompttag{</refinement>}`
\end{lstlisting}
\end{promptbox}
\caption{Prompts of the DeepRefine baseline (Appendix~\ref{app:baselines}), sent as the turns of one conversation per question.}
\label{fig:prompt-deeprefine}
\end{figure*}

\begin{figure*}[!htbp]
\begin{promptbox}{Prompt Template for GraphRefine}
\promptrole{User:}
\begin{lstlisting}[style=prompt]
Given a source document and a candidate triple extracted from it, decide how to refine the triple based only on the document.

Choose exactly one operation: KEEP, DELETE, FIX, or REWRITE.
- KEEP: The triple is supported by the document and its representation is appropriate; keep it unchanged.
- DELETE: The triple is not supported by the document or is factually wrong; remove it.
- FIX: The document supports a similar fact, but the candidate triple's meaning is incorrect (e.g., wrong entity or relation); correct it to match the document.
- REWRITE: The fact is supported, but the triple's representation is ambiguous, imprecise, or verbose; rewrite it to a clearer and more consistent form without changing the meaning.

Return ONLY one item in the exact format:
['OPERATION', ['ENTITY 1', 'RELATIONSHIP', 'ENTITY 2']]
If OPERATION is DELETE, return:
['DELETE', ['NULL', 'NULL', 'NULL']]

Do not output any additional text. Do not explain your decision.

document: `\promptvar{TEXT}`
triple: `\promptvar{TRIPLE}`
output:
\end{lstlisting}
\tcblower
\promptrole{Output:}
\begin{lstlisting}[style=promptoutput]
['OPERATION', ['ENTITY 1', 'RELATIONSHIP', 'ENTITY 2']]
\end{lstlisting}
\end{promptbox}
\caption{Prompt of the GraphRefine baseline (Appendix~\ref{app:baselines}), sent once per triple without a system prompt.}
\label{fig:prompt-graphrefine}
\end{figure*}

\begin{figure*}[p]
\begin{promptbox}{Prompt Template for Judging an Edit}
\promptrole{System:}
\begin{lstlisting}[style=prompt]
You check edits made to a knowledge graph against the text the editor could read. Judge only from the passages and triples given. Do not use outside knowledge.
\end{lstlisting}
\promptrole{User:}
\begin{lstlisting}[style=prompt]
A knowledge graph was edited. Decide whether the passages support the new triple.

## Edit
Operation: `\promptvar{OP}`
New triple: `\promptvar{NEW}``\promptvar{OLD}`

## Passages the editor could read
`\promptvar{PASSAGES}`

## Other triples in the final graph that contain the head entity "`\promptvar{HEAD}`" (the new triple itself is left out)
`\promptvar{EXISTING}`

## Label the new triple (choose one)
- supported: some passage states the fact in the new triple. A paraphrase or an equivalent wording counts. A fact that can only be reached by further inference or calculation does not count.
- unsupported: no passage states the fact, even if you believe it is true in reality.
- contradicted: a passage states something that conflicts with the fact.
If the head or the tail is a vague expression (such as "the person" or "the city") that the passages do not tie to one specific entity, label it unsupported.
Read the triple from head to tail. The relation may be a verb phrase ("A | founded | B": A founded B) or the name of an attribute of the head ("A | spouse | B": the spouse of A is B). If the only sensible reading has head and tail swapped, or the relation is attached to the wrong entity, the fact is not supported. Awkward wording alone is not an error.

## Further questions
- redundant: answer only if the label is supported. "yes" if one of the other triples in the final graph expresses the same fact, possibly in other words; otherwise "no". Use null if the label is not supported.
- old_wrong: answer only for a replace operation. "yes" if the passages contradict the old triple; otherwise "no". Use null for an insert.

Reply with one JSON object and nothing else:
{"evidence": "<the sentence of the passages that decides the label, copied word for word, or an empty string>", "reason": "<one or two sentences>", "label": "supported | unsupported | contradicted", "redundant": "yes | no" or null, "old_wrong": "yes | no" or null}
\end{lstlisting}
\tcblower
\promptrole{Output:}
\begin{lstlisting}[style=promptoutput]
{"evidence": "<the sentence of the passages that decides the label, copied word for word, or an empty string>", "reason": "<one or two sentences>", "label": "supported | unsupported | contradicted", "redundant": "yes | no" or null, "old_wrong": "yes | no" or null}
\end{lstlisting}
\end{promptbox}
\caption{Prompt of the LLM judge for edits (Appendix~\ref{app:edit-quality}). The fields \texttt{redundant} and \texttt{old\_wrong} are not used.}
\label{fig:judge-edit}
\end{figure*}

\begin{figure*}[p]
\begin{promptbox}{Prompt Template for Judging a Question}
\promptrole{System:}
\begin{lstlisting}[style=prompt]
You check questions written about one part of a knowledge graph. Judge only from the triples and passages given. Do not use outside knowledge.
\end{lstlisting}
\promptrole{User:}
\begin{lstlisting}[style=prompt]
Below are a question, the knowledge-graph triples of one region, and the passages of that region.

## Question
`\promptvar{QUESTION}`

## Triples of the region
`\promptvar{TRIPLES}`

## Passages of the region
`\promptvar{PASSAGES}`

## Decide two things independently
- answerable: "yes" if the question can be answered from the passages alone; otherwise "no".
- defect_real: "yes" if both hold: (1) a fact needed to answer the question is missing from the triples or stated wrongly in them, and (2) the passages state that fact correctly. Otherwise "no". A fact counts as present only if a triple, or several triples together, express all of it, possibly in other words. If the triples give only part of the answer, the fact counts as missing.

Reply with one JSON object and nothing else:
{"needed_fact": "<the fact needed to answer the question>", "evidence": "<the sentence of the passages that states it, copied word for word, or an empty string>", "triple": "<the id of the triple that already states it or states it wrongly, or an empty string>", "reason": "<one or two sentences>", "answerable": "yes | no", "defect_real": "yes | no"}
\end{lstlisting}
\tcblower
\promptrole{Output:}
\begin{lstlisting}[style=promptoutput]
{"needed_fact": "<the fact needed to answer the question>", "evidence": "<the sentence of the passages that states it, copied word for word, or an empty string>", "triple": "<the id of the triple that already states it or states it wrongly, or an empty string>", "reason": "<one or two sentences>", "answerable": "yes | no", "defect_real": "yes | no"}
\end{lstlisting}
\end{promptbox}
\caption{Prompt of the LLM judge for synthesized questions (Appendix~\ref{app:edit-quality}).}
\label{fig:judge-question}
\end{figure*}

%% file: tables/partition_compare.tex
\begin{table*}[t]
\centering
\small
\setlength{\tabcolsep}{4pt}
\caption{Coverage (\%) of partition algorithms at two budgets, with the number of non-empty regions in parentheses. $^\dagger$: more than 5\% above the target $\budget$, as METIS cannot meet the capacity with fewer regions. LOCOMO admits at most 657 regions under our partition, so only $\budget\approx500$ is shown. The last row is the lower bound of Theorem~\ref{thm:partition} for our partition.}
\label{tab:partition-compare}
\begin{tabular}{lccccccc}
\toprule
 & \multicolumn{2}{c}{2WikiMultihopQA} & \multicolumn{2}{c}{HotpotQA} & \multicolumn{2}{c}{MuSiQue} & \multicolumn{1}{c}{LOCOMO} \\
\cmidrule(lr){2-3}\cmidrule(lr){4-5}\cmidrule(lr){6-7}\cmidrule(lr){8-8}
Method & $\budget\approx500$ & $\budget\approx2{,}000$ & $\budget\approx500$ & $\budget\approx2{,}000$ & $\budget\approx500$ & $\budget\approx2{,}000$ & $\budget\approx500$ \\
\midrule
Ours & 97.4 (500) & 93.1 (1,995) & 99.1 (473) & 97.2 (2,008) & 98.5 (501) & 96.4 (1,984) & 98.8 (500) \\
METIS & 97.0 (475) & 85.7 (2,924$^\dagger$) & 98.9 (485) & 94.6 (3,246$^\dagger$) & 98.2 (475) & 93.5 (2,983$^\dagger$) & 95.6 (1,591$^\dagger$) \\
Louvain + FFD & 95.1 (499) & 92.6 (2,037) & 98.0 (500) & 96.6 (2,005) & 97.5 (502) & 96.0 (1,972) & 98.5 (497) \\
Greedy BFS + FFD & 88.0 (499) & 82.2 (1,954) & 95.6 (501) & 91.7 (2,026) & 93.2 (500) & 90.4 (2,039) & 97.7 (492) \\
\midrule
Lower bound (Thm.~\ref{thm:partition}) & 90.8 & 89.0 & 96.2 & 95.2 & 95.6 & 94.7 & 98.7 \\
\bottomrule
\end{tabular}
\end{table*}

%% file: tables/significance.tex
\begin{table*}[t]
\centering
\small
\setlength{\tabcolsep}{4pt}  %
\caption{Paired permutation tests (10,000 random sign flips, two-sided) for the six retrieval settings of Table~\ref{tab:main}. Each cell shows the F1 difference between \ours{} and a baseline or the original KG in percentage points, with the $p$-value in parentheses. Positive values favor \ours{}. Bold marks $p<0.05$. \emph{Pooled} tests all questions of the four datasets together. The $p$-values are not corrected for multiple comparisons.}
\label{tab:significance}
\begin{tabular}{llccccc}
\toprule
Split & Retrieval setting & Pooled & 2WikiMultihopQA & HotpotQA & MuSiQue & LOCOMO \\
\midrule
\multicolumn{7}{l}{\textit{\ours{} vs.\ \qbase{}}} \\
Unseen & Subgraph & \textbf{+4.95 ($<$.001)} & \textbf{+4.06 (.019)} & \textbf{+6.87 ($<$.001)} & +2.11 (.096) & \textbf{+6.87 ($<$.001)} \\
 & ToG & \textbf{+3.82 ($<$.001)} & +3.97 (.0505) & \textbf{+7.18 ($<$.001)} & +0.44 (.745) & \textbf{+3.87 (.010)} \\
 & HippoRAG & \textbf{+2.44 (.009)} & +3.41 (.095) & \textbf{+4.92 (.019)} & $-$0.73 (.694) & +2.29 (.156) \\
 & HippoRAG2 & +0.34 (.670) & +0.52 (.764) & +1.99 (.238) & $-$2.65 (.102) & +1.60 (.252) \\
 & ToG (top-20) & \textbf{+3.10 ($<$.001)} & +2.65 (.186) & \textbf{+5.77 (.007)} & $-$0.65 (.665) & \textbf{+4.80 (.002)} \\
 & Subgraph (2-hop) & \textbf{+4.93 ($<$.001)} & +3.24 (.101) & \textbf{+10.51 ($<$.001)} & $-$0.80 (.605) & \textbf{+7.06 ($<$.001)} \\
\addlinespace
Seen & Subgraph & \textbf{$-$2.56 (.003)} & $-$2.30 (.201) & \textbf{$-$4.30 (.027)} & \textbf{$-$3.92 (.013)} & +0.18 (.907) \\
 & ToG & \textbf{$-$6.98 ($<$.001)} & \textbf{$-$7.52 ($<$.001)} & \textbf{$-$10.32 ($<$.001)} & \textbf{$-$10.45 ($<$.001)} & +0.19 (.897) \\
 & HippoRAG & \textbf{$-$5.05 ($<$.001)} & $-$1.09 (.629) & \textbf{$-$6.97 ($<$.001)} & \textbf{$-$8.55 ($<$.001)} & \textbf{$-$3.69 (.013)} \\
 & HippoRAG2 & \textbf{$-$3.01 ($<$.001)} & +0.89 (.607) & \textbf{$-$3.89 (.030)} & \textbf{$-$5.74 (.001)} & \textbf{$-$3.33 (.025)} \\
 & ToG (top-20) & \textbf{$-$5.80 ($<$.001)} & \textbf{$-$4.74 (.034)} & \textbf{$-$4.50 (.034)} & \textbf{$-$12.56 ($<$.001)} & $-$1.32 (.376) \\
 & Subgraph (2-hop) & \textbf{$-$8.57 ($<$.001)} & \textbf{$-$6.53 (.002)} & \textbf{$-$13.41 ($<$.001)} & \textbf{$-$15.22 ($<$.001)} & +0.62 (.719) \\
\midrule
\multicolumn{7}{l}{\textit{\ours{} vs.\ \graphrefine{}}} \\
Unseen & Subgraph & \textbf{+3.00 ($<$.001)} & +1.74 (.335) & \textbf{+5.82 (.005)} & +1.19 (.314) & \textbf{+3.40 (.012)} \\
 & ToG & \textbf{+4.05 ($<$.001)} & +2.81 (.178) & \textbf{+7.08 ($<$.001)} & \textbf{+3.64 (.005)} & +2.84 (.051) \\
 & HippoRAG & \textbf{+3.44 ($<$.001)} & \textbf{+5.32 (.008)} & +4.22 (.063) & +2.78 (.117) & +1.47 (.312) \\
 & HippoRAG2 & +0.84 (.291) & $-$0.16 (.932) & +1.54 (.330) & $-$0.14 (.934) & +2.15 (.115) \\
 & ToG (top-20) & \textbf{+3.97 ($<$.001)} & \textbf{+4.42 (.041)} & \textbf{+4.14 (.042)} & \textbf{+3.63 (.009)} & \textbf{+3.72 (.012)} \\
 & Subgraph (2-hop) & \textbf{+3.12 ($<$.001)} & +1.44 (.496) & \textbf{+5.79 (.007)} & +0.74 (.542) & \textbf{+4.64 (.001)} \\
\addlinespace
Seen & Subgraph & \textbf{+2.65 ($<$.001)} & +1.98 (.237) & +2.58 (.188) & +2.28 (.064) & \textbf{+3.74 (.004)} \\
 & ToG & \textbf{+4.43 ($<$.001)} & +3.55 (.087) & \textbf{+5.29 (.008)} & +2.75 (.076) & \textbf{+6.15 ($<$.001)} \\
 & HippoRAG & \textbf{+3.53 ($<$.001)} & \textbf{+5.42 (.013)} & +3.28 (.113) & \textbf{+5.89 (.001)} & $-$0.49 (.722) \\
 & HippoRAG2 & +0.77 (.338) & +1.97 (.286) & $-$0.44 (.767) & $-$1.33 (.407) & \textbf{+2.82 (.044)} \\
 & ToG (top-20) & \textbf{+5.11 ($<$.001)} & +3.47 (.121) & \textbf{+9.04 ($<$.001)} & \textbf{+3.51 (.018)} & \textbf{+4.64 ($<$.001)} \\
 & Subgraph (2-hop) & \textbf{+4.73 ($<$.001)} & \textbf{+6.05 (.002)} & \textbf{+6.55 (.002)} & +1.21 (.379) & \textbf{+5.20 ($<$.001)} \\
\midrule
\multicolumn{7}{l}{\textit{\ours{} vs.\ the original KG}} \\
Unseen & Subgraph & \textbf{+3.63 ($<$.001)} & \textbf{+3.48 (.045)} & \textbf{+6.32 ($<$.001)} & \textbf{+3.10 (.004)} & +1.78 (.181) \\
 & ToG & \textbf{+4.84 ($<$.001)} & \textbf{+4.25 (.037)} & \textbf{+7.51 ($<$.001)} & \textbf{+4.09 ($<$.001)} & \textbf{+3.66 (.011)} \\
 & HippoRAG & \textbf{+3.27 ($<$.001)} & \textbf{+4.37 (.035)} & +4.20 (.052) & \textbf{+4.19 (.019)} & +0.36 (.805) \\
 & HippoRAG2 & +1.28 (.112) & $-$0.13 (.940) & +1.14 (.494) & +2.12 (.202) & +1.96 (.158) \\
 & ToG (top-20) & \textbf{+4.40 ($<$.001)} & +2.81 (.162) & \textbf{+6.79 (.001)} & \textbf{+3.45 (.011)} & \textbf{+4.68 ($<$.001)} \\
 & Subgraph (2-hop) & \textbf{+5.39 ($<$.001)} & +3.23 (.114) & \textbf{+10.63 ($<$.001)} & \textbf{+4.30 ($<$.001)} & \textbf{+3.69 (.007)} \\
\addlinespace
Seen & Subgraph & \textbf{+3.43 ($<$.001)} & +1.94 (.254) & \textbf{+5.44 (.002)} & \textbf{+2.58 (.034)} & \textbf{+3.86 (.001)} \\
 & ToG & \textbf{+4.88 ($<$.001)} & \textbf{+5.05 (.022)} & \textbf{+4.32 (.027)} & \textbf{+3.96 (.004)} & \textbf{+6.16 ($<$.001)} \\
 & HippoRAG & \textbf{+4.18 ($<$.001)} & \textbf{+6.17 (.009)} & \textbf{+5.35 (.009)} & \textbf{+5.36 (.003)} & $-$0.10 (.947) \\
 & HippoRAG2 & +1.18 (.119) & +2.51 (.136) & $-$0.75 (.627) & +0.77 (.602) & +2.08 (.139) \\
 & ToG (top-20) & \textbf{+7.00 ($<$.001)} & \textbf{+6.04 (.004)} & \textbf{+13.62 ($<$.001)} & \textbf{+4.51 (.002)} & \textbf{+4.19 (.003)} \\
 & Subgraph (2-hop) & \textbf{+5.75 ($<$.001)} & \textbf{+6.64 ($<$.001)} & \textbf{+8.35 ($<$.001)} & \textbf{+3.23 (.020)} & \textbf{+4.94 ($<$.001)} \\
\bottomrule
\end{tabular}
\end{table*}

%% file: tables/cost.tex
\begin{table*}[t]
\centering
\small
\caption{Cost of \ours{}, \qbase{}, and \graphrefine{}. Times are estimated from the token counts of logged calls with the same throughput constants for all methods, for 128 parallel calls. \qbase{} runs sequentially, as its edits accumulate question by question. The refinement calls of \ours{} include discarded calls (Appendix~\ref{app:refine-details}).}
\label{tab:cost}
\begin{tabular}{llrrrr}
\toprule
Dataset & Method & Calls & Input tokens (M) & Output tokens (M) & Time (s) \\
\midrule
\multirow{6}{*}{2WikiMultihopQA} & \ours{}: synthesis & 6,371 & 25.40 & 4.21 & 442 \\
 & \ours{}: refinement & 502 & 2.39 & 4.10 & 278 \\
 & \ours{}: judgment & 5,065 & 9.27 & 0.19 & 105 \\
 & \ours{}: total & 11,938 & 37.06 & 8.51 & 824 \\
 & \qbase{} & 1,869 & 1.93 & 0.12 & 1,787 \\
 & \graphrefine{} & 38,600 & 16.50 & 0.96 & 221 \\
\midrule
\multirow{6}{*}{HotpotQA} & \ours{}: synthesis & 16,924 & 73.27 & 7.77 & 610 \\
 & \ours{}: refinement & 476 & 3.45 & 8.69 & 473 \\
 & \ours{}: judgment & 8,647 & 18.77 & 0.32 & 133 \\
 & \ours{}: total & 26,047 & 95.49 & 16.78 & 1,216 \\
 & \qbase{} & 1,879 & 2.00 & 0.16 & 1,992 \\
 & \graphrefine{} & 42,248 & 16.69 & 0.90 & 236 \\
\midrule
\multirow{6}{*}{MuSiQue} & \ours{}: synthesis & 22,313 & 108.53 & 8.96 & 800 \\
 & \ours{}: refinement & 509 & 3.70 & 8.95 & 438 \\
 & \ours{}: judgment & 7,218 & 15.72 & 0.27 & 170 \\
 & \ours{}: total & 30,040 & 127.95 & 18.18 & 1,408 \\
 & \qbase{} & 1,917 & 2.37 & 0.19 & 2,196 \\
 & \graphrefine{} & 50,480 & 19.07 & 1.05 & 280 \\
\midrule
\multirow{6}{*}{LOCOMO} & \ours{}: synthesis & 6,010 & 6.64 & 0.85 & 164 \\
 & \ours{}: refinement & 602 & 1.01 & 1.42 & 228 \\
 & \ours{}: judgment & 3,000 & 2.41 & 0.10 & 32 \\
 & \ours{}: total & 9,612 & 10.06 & 2.37 & 424 \\
 & \qbase{} & 1,727 & 1.28 & 0.13 & 1,720 \\
 & \graphrefine{} & 7,619 & 2.88 & 0.16 & 43 \\
\bottomrule
\end{tabular}
\end{table*}

%% file: tables/edit_quality.tex
\begin{table*}[t]
\centering
\small
\setlength{\tabcolsep}{6pt}
\setlength{\aboverulesep}{0pt}\setlength{\belowrulesep}{0pt}
\renewcommand{\arraystretch}{1.15}
\caption{Quality of edits and of synthesized questions, labeled by an LLM judge on 50 sampled edits per dataset and method and 50 sampled questions per dataset. Defect real: the question targets a fact that is missing from or incorrect in the triples while the passages state it. Answerable: the question can be answered from the passages.}
\label{tab:edit-quality}
\begin{tabular}{l|cccc|c}
\toprule
\rowcolor{headergray} & \multicolumn{3}{c|}{Multi-hop QA} & \multicolumn{1}{c|}{Conversation QA} & Overall \\
\hhline{>{\arrayrulecolor{headergray}}-|>{\arrayrulecolor{black}}---|-|-}
\rowcolor{headergray}\multirow{-2}{*}{} & 2WikiMultihopQA & HotpotQA & MuSiQue & LOCOMO & All \\
\midrule
\rowcolor{headergray}\multicolumn{6}{c}{\textit{Supported edits (\%)}} \\
\midrule
\cellcolor{oursrow}\ours & 90.0 & 86.0 & 92.0 & 92.0 & 90.0 \\
\cellcolor{qbaserow}\qbase & 78.0 & 84.0 & 62.0 & 50.0 & 68.5 \\
\midrule
\rowcolor{headergray}\multicolumn{6}{c}{\textit{\ours{} questions (\%)}} \\
\midrule
Defect real & 46.0 & 60.0 & 68.0 & 52.0 & 56.5 \\
Answerable & 84.0 & 82.0 & 80.0 & 98.0 & 86.0 \\
\bottomrule
\end{tabular}
\end{table*}

%% file: main_arxiv.bbl
\begin{thebibliography}{48}
\providecommand{\natexlab}[1]{#1}

\bibitem[{Bai et~al.(2025)Bai, Fan, Hu, Zong, Li, Tsang, Luo, Yim, Huang, Zhou,
  Qin, Zheng, Peng, Yao, Yang, Wu, Ji, Zhang, Chen, and
  Song}]{bai2025autoschemakg}
Jiaxin Bai, Wei Fan, Qi~Hu, Qing Zong, Chunyang Li, Hong~Ting Tsang, Hongyu
  Luo, Yauwai Yim, Haoyu Huang, Xiao Zhou, Feng Qin, Tianshi Zheng, Xi~Peng,
  Xin Yao, Huiwen Yang, Leijie Wu, Yi~Ji, Gong Zhang, Renhai Chen, and Yangqiu
  Song. 2025.
\newblock \href {https://arxiv.org/abs/2505.23628} {{AutoSchemaKG}: Autonomous
  knowledge graph construction through dynamic schema induction from web-scale
  corpora}.
\newblock \emph{arXiv preprint arXiv:2505.23628}.

\bibitem[{Blondel et~al.(2008)Blondel, Guillaume, Lambiotte, and
  Lefebvre}]{blondel2008fast}
Vincent~D Blondel, Jean-Loup Guillaume, Renaud Lambiotte, and Etienne Lefebvre.
  2008.
\newblock \href {https://doi.org/10.1088/1742-5468/2008/10/P10008} {Fast
  unfolding of communities in large networks}.
\newblock \emph{Journal of Statistical Mechanics: Theory and Experiment},
  2008(10):P10008.

\bibitem[{Bordes et~al.(2013)Bordes, Usunier, Garcia-Duran, Weston, and
  Yakhnenko}]{bordes2013transe}
Antoine Bordes, Nicolas Usunier, Alberto Garcia-Duran, Jason Weston, and Oksana
  Yakhnenko. 2013.
\newblock \href
  {https://proceedings.neurips.cc/paper_files/paper/2013/file/1cecc7a77928ca8133fa24680a88d2f9-Paper.pdf}
  {Translating embeddings for modeling multi-relational data}.
\newblock In \emph{Advances in Neural Information Processing Systems},
  volume~26. Curran Associates, Inc.

\bibitem[{Chen et~al.(2025)Chen, Jiang, Li, Yuan, Kong, Ouyang, and
  Dong}]{chen2025graphgen}
Zihong Chen, Wanli Jiang, Jinzhe Li, Zhonghang Yuan, Huanjun Kong, Wanli
  Ouyang, and Nanqing Dong. 2025.
\newblock \href {https://arxiv.org/abs/2505.20416} {{GraphGen}: Enhancing
  supervised fine-tuning for {LLMs} with knowledge-driven synthetic data
  generation}.
\newblock \emph{Preprint}, arXiv:2505.20416.

\bibitem[{Chhikara et~al.(2025)Chhikara, Khant, Aryan, Singh, and
  Yadav}]{chhikara2025mem0}
Prateek Chhikara, Dev Khant, Saket Aryan, Taranjeet Singh, and Deshraj Yadav.
  2025.
\newblock \href {https://arxiv.org/abs/2504.19413} {{Mem0}: Building
  production-ready {AI} agents with scalable long-term memory}.
\newblock \emph{Preprint}, arXiv:2504.19413.

\bibitem[{Dai et~al.(2023)Dai, Zhao, Ma, Luan, Ni, Lu, Bakalov, Guu, Hall, and
  Chang}]{dai2023promptagator}
Zhuyun Dai, Vincent~Y Zhao, Ji~Ma, Yi~Luan, Jianmo Ni, Jing Lu, Anton Bakalov,
  Kelvin Guu, Keith Hall, and Ming-Wei Chang. 2023.
\newblock \href {https://openreview.net/forum?id=gmL46YMpu2J} {{Promptagator}:
  Few-shot dense retrieval from 8 examples}.
\newblock In \emph{The Eleventh International Conference on Learning
  Representations}.

\bibitem[{DeepSeek-AI et~al.(2026)DeepSeek-AI, Xu, Li, Lin, Xue, Xian, Xu, Wu,
  Zhang, Deng, Yu, Jin, Lin, Dong, Wang, Feng, Lu, Zhao, Deng, Zhang, Xu, Zhao,
  Shao, Wang, Zhang, Dai, Yang, Chen, Huang, Wu, Li, Li, Fu, Zhou, Zhou, Lin,
  Yuan, Xia, Dai, Hao, Li, Chen, Cao, Fan, Meng, Li, Zhang, Ma, Shen, Li, Yu,
  Zhang, Deng, Xu, Xu, Zhong, Guo, Jiang, Li, Qin, Wen, Liang, Huang, Liu,
  Zhang, Luo, Yang, Xu, Yuan, Huang, Luo, Cai, Chen, Ji, Zhang, Wang, Wu, Ding,
  Tang, Wang, Cao, Gao, Qu, Zeng, Yang, Jin, Zhang, Zou, Yu, Zhou, Chen, Huang,
  Zhao, Tang, Zhou, Tong, Li, Zhu, Wang, Ye, Li, Xu, Ding, Lu, Hu, Yan, Zhai,
  Chen, Hu, Zhou, Xu, Xiang, Yun, Yuan, Cheng, Zhu, Wang, Chen, Hu, Yu, Guo,
  Pei, Sun, Jiang, Qiu, Zhou, Liu, Li, Li, Song, Guo, Dong, Chen, Gao, Guan,
  Yuan, Hong, Xu, Zhao, Ji, Zhang, Zhou, Yu, Zhang, Wang, Zhang, Wang, Gao,
  Zhao, Xu, Guo, Luo, Fu, Deng, Wang, Zhang, Chen, Chen, Huang, Ma, Wang, Di,
  Mei, Ye, Cui, Zhang, Zhang, Tang, Zhang, Wei, Chen, Liu, Zhou, Xu, Yang,
  Wang, Chen, Shentu, Wang, Ning, Huang, Cong, Wang, Xin, Ren, Yan, Zhang,
  Kang, Tang, Wang, Li, Zhu, Li, Chen, Du, Guo, Xu, Ding, Hu, Tian, Yu, Zhu,
  Xu, Yang, Xia, Lu, Geng, Hong, Ge, Zhang, Sun, Pan, Wang, Chen, Xu, Tian,
  Shen, Zhang, X., Liu, Lu, Zhou, Chen, Cai, Nie, Chen, Hu, Lin, Ran, Liu, Jia,
  Bai, Feng, Xu, Liu, Hu, Ma, Wang, Feng, Gong, Lin, Yu, Zhou, Yang, Wang, Guo,
  Pan, Yu, Cao, Lin, Chen, Chen, Zhou, Ni, Yun, Jin, Pei, Ye, Lin, Ji, Cui,
  Yue, Yu, Xiong, Zeng, Liu, Zhang, Xu, Zeng, Zhao, Liu, Liang, Pang, Luo, Yao,
  Gao, Shao, Yang, Zhang, Wang, Huang, Yan, Zhang, Gao, He, Li, Li, Wang,
  Zhang, Wei, Bi, Liu, Wang, Qu, Chen, Zhang, Nie, Zou, Li, Guo, Chu, Cheng,
  Liu, Xie, Xu, Liu, Liu, Yu, Li, Yao, Chen, Jiang, Yang, Yang, Chen, Wang,
  Zhong, Su, Liu, Lin, Fan, Zhao, Fu, Yan, Jiang, Wu, M., Wang, Gao, Yang,
  Zhang, Ma, Huang, Li, Li, Meng, Zhao, Sun, Wang, Ye, Yin, Wu, Qian, Tao, Yu,
  Zhang, Jiang, Wang, Ding, Shi, Peng, Zhai, Wu, Xiong, Wang, He, Zhou, Luo,
  Zhong, Wang, Wang, Zhang, Chen, Tan, Wei, Ma, Yang, Liu, Cai, Wei, Wang,
  Yang, Zhuo, Guo, Wu, Wu, Zhang, Bian, Cheng, Ou, Sun, Xu, Sun, Li, Liu, Yao,
  Han, Wang, Wu, Meng, Zou, Li, Wang, Xiao, Xiong, Chen, Cao, Wang, Chen,
  Zhang, Lin, Xiao, Gu, Chen, Huang, Luo, You, Chen, Xiang, Liu, Zhou, Zhou,
  Guo, Huang, Bai, Z., Ni, Wang, Zhao, Ren, Zhao, Sha, Wang, Zhang, Du, Fu, Xu,
  Xie, Liu, Zhang, Dong, Hao, Wang, Gou, Ma, Li, Shao, Huang, Li, Lu, Huang,
  Chen, Chen, Pan, Wu, Ren, He, Li, Zhang, Xu, Wang, Gu, Zhu, Zhang, Li, Hou,
  Lyu, Wang, Xie, Zhang, Gao, Pan, Li, Yao, Chen, Wu, Ling, Hou, Chen, Li, Qi,
  Ji, Wei, Xia, Xie, Tan, Guo, Zhai, Zhou, Tan, Li, Luo, Song, Cai, Liang,
  Zhou, Gao, Shao, Chen, Yang, Chen, Zhang, Zhou, Wang, Liu, Sun, Ling, Zheng,
  Yang, Xu, Su, Xia, Ding, Zhuo, Ma, Zhu, Cai, Yao, Zhang, Li, Lin, Wang,
  Zhang, Li, Wang, Yin, Han, Cao, Wang, Ma, Wang, Lin, Sun, Zhang, Ying, Xiang,
  Wang, Mao, Jiang, Jin, Chen, Tao, Sun, Wu, Zou, Lei, Zhang, Sun, Yin, Xiao,
  An, Li, Wang, Lin, Hou, Lin, Meng, Huang, Peng, Li, Zhang, Sun, Wang, Ye,
  Zhang, Zhang, Cao, Chen, Zhou, Xu, Xia, Xu, Shao, Zhang, Ma, Tang, Lou, Chen,
  Piao, Chen, Xiong, Xuan, Yang, Xu, Zha, Ma, Lin, Yan, Xie, Sheng, Zhu, Zhang,
  Ju, Lin, Gao, Sun, Yan, Wu, Wang, Qu, Yan, and
  Wan}]{deepseekai2026deepseekv41flash}
DeepSeek-AI, Anyi Xu, B.~Li, Bangcai Lin, Bing Xue, BingCheng Xian, Bingzheng
  Xu, Bochao Wu, Bowei Zhang, Boyi Deng, C.~C. Yu, Chao Jin, Chaofan Lin, Chen
  Dong, Chenbing Wang, Chenfan Feng, Chengda Lu, Chenggang Zhao, Chengqi Deng,
  and 573 others. 2026.
\newblock \href {https://arxiv.org/abs/2609.19969} {{DeepSeek-V4.1-Flash}:
  Pushing the limits of {KV} cache compression}.
\newblock \emph{Preprint}, arXiv:2609.19969.

\bibitem[{Dong et~al.(2025)Dong, Kertkeidkachorn, Liu, and
  Shirai}]{dong2025refining}
Na~Dong, Natthawut Kertkeidkachorn, Xin Liu, and Kiyoaki Shirai. 2025.
\newblock \href {https://aclanthology.org/2025.genaik-1.9/} {Refining noisy
  knowledge graph with large language models}.
\newblock In \emph{Proceedings of the Workshop on Generative {AI} and Knowledge
  Graphs ({G}en{AIK})}, pages 78--86, Abu Dhabi, UAE. International Committee
  on Computational Linguistics.

\bibitem[{Edge et~al.(2025)Edge, Trinh, Cheng, Bradley, Chao, Mody, Truitt,
  Metropolitansky, Ness, and Larson}]{edge2024graphrag}
Darren Edge, Ha~Trinh, Newman Cheng, Joshua Bradley, Alex Chao, Apurva Mody,
  Steven Truitt, Dasha Metropolitansky, Robert~Osazuwa Ness, and Jonathan
  Larson. 2025.
\newblock \href {https://arxiv.org/abs/2404.16130} {From local to global: A
  graph {RAG} approach to query-focused summarization}.
\newblock \emph{Preprint}, arXiv:2404.16130.

\bibitem[{Fiedler(1973)}]{fiedler1973algebraic}
Miroslav Fiedler. 1973.
\newblock \href {https://doi.org/10.21136/CMJ.1973.101168} {Algebraic
  connectivity of graphs}.
\newblock \emph{Czechoslovak Mathematical Journal}, 23(2):298--305.

\bibitem[{Gao et~al.(2026)Gao, Geng, Hua, Hu, Juan, Liu, Liu, Qiu, Qi, Ren, Wu,
  WANG, Xiao, Zhou, Zhang, Zhang, Xiang, Fang, Zhao, Liu, Qian, Wang, Hu, Wang,
  Wu, Ji, and Wang}]{gao2026selfevolving}
{Huan-ang} Gao, Jiayi Geng, Wenyue Hua, Mengkang Hu, Xinzhe Juan, Hongzhang
  Liu, Shilong Liu, Jiahao Qiu, Xuan Qi, Qihan Ren, Yiran Wu, Hongru WANG, Han
  Xiao, Yuhang Zhou, Shaokun Zhang, Jiayi Zhang, Jinyu Xiang, Yixiong Fang,
  Qiwen Zhao, and 8 others. 2026.
\newblock \href {https://openreview.net/forum?id=CTr3bovS5F} {A survey of
  self-evolving agents: What, when, how, and where to evolve on the path to
  artificial super intelligence}.
\newblock \emph{Transactions on Machine Learning Research}.
\newblock Survey Certification.

\bibitem[{Gao et~al.(2024)Gao, Xiong, Gao, Jia, Pan, Bi, Dai, Sun, Wang, and
  Wang}]{gao2023ragsurvey}
Yunfan Gao, Yun Xiong, Xinyu Gao, Kangxiang Jia, Jinliu Pan, Yuxi Bi, Yi~Dai,
  Jiawei Sun, Meng Wang, and Haofen Wang. 2024.
\newblock \href {https://arxiv.org/abs/2312.10997} {Retrieval-augmented
  generation for large language models: A survey}.
\newblock \emph{Preprint}, arXiv:2312.10997.

\bibitem[{Garey and Johnson(1979)}]{garey1979computers}
Michael~R. Garey and David~S. Johnson. 1979.
\newblock \emph{Computers and Intractability: A Guide to the Theory of
  {NP}-Completeness}.
\newblock W. H. Freeman, New York.

\bibitem[{Ghanem and Cruz(2025)}]{ghanem2025enhancing}
Hussam Ghanem and Christophe Cruz. 2025.
\newblock \href {https://arxiv.org/abs/2502.05239} {Enhancing knowledge graph
  construction: Evaluating with emphasis on hallucination, omission, and graph
  similarity metrics}.
\newblock \emph{Preprint}, arXiv:2502.05239.

\bibitem[{Grattafiori et~al.(2024)Grattafiori, Dubey, Jauhri, Pandey, Kadian,
  Al-Dahle, Letman, Mathur, Schelten, Vaughan, Yang, Fan, Goyal, Hartshorn,
  Yang, Mitra, Sravankumar, Korenev, Hinsvark, Rao, Zhang, Rodriguez,
  Gregerson, Spataru, Roziere, Biron, Tang, Chern, Caucheteux, Nayak, Bi,
  Marra, McConnell, Keller, Touret, Wu, Wong, Ferrer, Nikolaidis, Allonsius,
  Song, Pintz, Livshits, Wyatt, Esiobu, Choudhary, Mahajan, Garcia-Olano,
  Perino, Hupkes, Lakomkin, AlBadawy, Lobanova, Dinan, Smith, Radenovic,
  Guzmán, Zhang, Synnaeve, Lee, Anderson, Thattai, Nail, Mialon, Pang,
  Cucurell, Nguyen, Korevaar, Xu, Touvron, Zarov, Ibarra, Kloumann, Misra,
  Evtimov, Zhang, Copet, Lee, Geffert, Vranes, Park, Mahadeokar, Shah, van~der
  Linde, Billock, Hong, Lee, Fu, Chi, Huang, Liu, Wang, Yu, Bitton, Spisak,
  Park, Rocca, Johnstun, Saxe, Jia, Alwala, Prasad, Upasani, Plawiak, Li,
  Heafield, Stone, El-Arini, Iyer, Malik, Chiu, Bhalla, Lakhotia,
  Rantala-Yeary, van~der Maaten, Chen, Tan, Jenkins, Martin, Madaan, Malo,
  Blecher, Landzaat, de~Oliveira, Muzzi, Pasupuleti, Singh, Paluri, Kardas,
  Tsimpoukelli, Oldham, Rita, Pavlova, Kambadur, Lewis, Si, Singh, Hassan,
  Goyal, Torabi, Bashlykov, Bogoychev, Chatterji, Zhang, Duchenne, Çelebi,
  Alrassy, Zhang, Li, Vasic, Weng, Bhargava, Dubal, Krishnan, Koura, Xu, He,
  Dong, Srinivasan, Ganapathy, Calderer, Cabral, Stojnic, Raileanu, Maheswari,
  Girdhar, Patel, Sauvestre, Polidoro, Sumbaly, Taylor, Silva, Hou, Wang,
  Hosseini, Chennabasappa, Singh, Bell, Kim, Edunov, Nie, Narang, Raparthy,
  Shen, Wan, Bhosale, Zhang, Vandenhende, Batra, Whitman, Sootla, Collot,
  Gururangan, Borodinsky, Herman, Fowler, Sheasha, Georgiou, Scialom,
  Speckbacher, Mihaylov, Xiao, Karn, Goswami, Gupta, Ramanathan, Kerkez,
  Gonguet, Do, Vogeti, Albiero, Petrovic, Chu, Xiong, Fu, Meers, Martinet,
  Wang, Wang, Tan, Xia, Xie, Jia, Wang, Goldschlag, Gaur, Babaei, Wen, Song,
  Zhang, Li, Mao, Coudert, Yan, Chen, Papakipos, Singh, Srivastava, Jain,
  Kelsey, Shajnfeld, Gangidi, Victoria, Goldstand, Menon, Sharma, Boesenberg,
  Baevski, Feinstein, Kallet, Sangani, Teo, Yunus, Lupu, Alvarado, Caples, Gu,
  Ho, Poulton, Ryan, Ramchandani, Dong, Franco, Goyal, Saraf, Chowdhury,
  Gabriel, Bharambe, Eisenman, Yazdan, James, Maurer, Leonhardi, Huang, Loyd,
  Paola, Paranjape, Liu, Wu, Ni, Hancock, Wasti, Spence, Stojkovic, Gamido,
  Montalvo, Parker, Burton, Mejia, Liu, Wang, Kim, Zhou, Hu, Chu, Cai, Tindal,
  Feichtenhofer, Gao, Civin, Beaty, Kreymer, Li, Adkins, Xu, Testuggine, David,
  Parikh, Liskovich, Foss, Wang, Le, Holland, Dowling, Jamil, Montgomery,
  Presani, Hahn, Wood, Le, Brinkman, Arcaute, Dunbar, Smothers, Sun, Kreuk,
  Tian, Kokkinos, Ozgenel, Caggioni, Kanayet, Seide, Florez, Schwarz, Badeer,
  Swee, Halpern, Herman, Sizov, Guangyi, Zhang, Lakshminarayanan, Inan,
  Shojanazeri, Zou, Wang, Zha, Habeeb, Rudolph, Suk, Aspegren, Goldman, Zhan,
  Damlaj, Molybog, Tufanov, Leontiadis, Veliche, Gat, Weissman, Geboski, Kohli,
  Lam, Asher, Gaya, Marcus, Tang, Chan, Zhen, Reizenstein, Teboul, Zhong, Jin,
  Yang, Cummings, Carvill, Shepard, McPhie, Torres, Ginsburg, Wang, Wu, U,
  Saxena, Khandelwal, Zand, Matosich, Veeraraghavan, Michelena, Li, Jagadeesh,
  Huang, Chawla, Huang, Chen, Garg, A, Silva, Bell, Zhang, Guo, Yu, Moshkovich,
  Wehrstedt, Khabsa, Avalani, Bhatt, Mankus, Hasson, Lennie, Reso, Groshev,
  Naumov, Lathi, Keneally, Liu, Seltzer, Valko, Restrepo, Patel, Vyatskov,
  Samvelyan, Clark, Macey, Wang, Hermoso, Metanat, Rastegari, Bansal,
  Santhanam, Parks, White, Bawa, Singhal, Egebo, Usunier, Mehta, Laptev, Dong,
  Cheng, Chernoguz, Hart, Salpekar, Kalinli, Kent, Parekh, Saab, Balaji,
  Rittner, Bontrager, Roux, Dollar, Zvyagina, Ratanchandani, Yuvraj, Liang,
  Alao, Rodriguez, Ayub, Murthy, Nayani, Mitra, Parthasarathy, Li, Hogan,
  Battey, Wang, Howes, Rinott, Mehta, Siby, Bondu, Datta, Chugh, Hunt, Dhillon,
  Sidorov, Pan, Mahajan, Verma, Yamamoto, Ramaswamy, Lindsay, Lindsay, Feng,
  Lin, Zha, Patil, Shankar, Zhang, Zhang, Wang, Agarwal, Sajuyigbe, Chintala,
  Max, Chen, Kehoe, Satterfield, Govindaprasad, Gupta, Deng, Cho, Virk,
  Subramanian, Choudhury, Goldman, Remez, Glaser, Best, Koehler, Robinson, Li,
  Zhang, Matthews, Chou, Shaked, Vontimitta, Ajayi, Montanez, Mohan, Kumar,
  Mangla, Ionescu, Poenaru, Mihailescu, Ivanov, Li, Wang, Jiang, Bouaziz,
  Constable, Tang, Wu, Wang, Wu, Gao, Kleinman, Chen, Hu, Jia, Qi, Li, Zhang,
  Zhang, Adi, Nam, Yu, Wang, Zhao, Hao, Qian, Li, He, Rait, DeVito, Rosnbrick,
  Wen, Yang, Zhao, and Ma}]{grattafiori2024llama3}
Aaron Grattafiori, Abhimanyu Dubey, Abhinav Jauhri, Abhinav Pandey, Abhishek
  Kadian, Ahmad Al-Dahle, Aiesha Letman, Akhil Mathur, Alan Schelten, Alex
  Vaughan, Amy Yang, Angela Fan, Anirudh Goyal, Anthony Hartshorn, Aobo Yang,
  Archi Mitra, Archie Sravankumar, Artem Korenev, Arthur Hinsvark, and 542
  others. 2024.
\newblock \href {https://arxiv.org/abs/2407.21783} {The {Llama} 3 herd of
  models}.
\newblock \emph{arXiv preprint arXiv:2407.21783}.

\bibitem[{Han et~al.(2025)Han, Wang, Shomer, Guo, Ding, Lei, Halappanavar,
  Rossi, Mukherjee, Tang, He, Hua, Long, Zhao, Shah, Javari, Xia, and
  Tang}]{han2025graphrag}
Haoyu Han, Yu~Wang, Harry Shomer, Kai Guo, Jiayuan Ding, Yongjia Lei, Mahantesh
  Halappanavar, Ryan~A. Rossi, Subhabrata Mukherjee, Xianfeng Tang, Qi~He,
  Zhigang Hua, Bo~Long, Tong Zhao, Neil Shah, Amin Javari, Yinglong Xia, and
  Jiliang Tang. 2025.
\newblock \href {https://arxiv.org/abs/2501.00309} {Retrieval-augmented
  generation with graphs ({GraphRAG})}.
\newblock \emph{Preprint}, arXiv:2501.00309.

\bibitem[{Ho et~al.(2020)Ho, Duong~Nguyen, Sugawara, and
  Aizawa}]{ho2020constructing}
Xanh Ho, Anh-Khoa Duong~Nguyen, Saku Sugawara, and Akiko Aizawa. 2020.
\newblock \href {https://doi.org/10.18653/v1/2020.coling-main.580}
  {Constructing a multi-hop {QA} dataset for comprehensive evaluation of
  reasoning steps}.
\newblock In \emph{Proceedings of the 28th International Conference on
  Computational Linguistics}, pages 6609--6625, Barcelona, Spain (Online).
  International Committee on Computational Linguistics.

\bibitem[{Huang et~al.(2026)Huang, Bai, Liu, Wei, Jing, Tsang, Gao, Xie, Li,
  and Song}]{huang2026deeprefine}
Haoyu Huang, Jiaxin Bai, Shujie Liu, Yang Wei, Huihao Jing, Hong~Ting Tsang,
  Yisen Gao, Zhongwei Xie, Yufei Li, and Yangqiu Song. 2026.
\newblock \href {https://arxiv.org/abs/2605.10488} {{DeepRefine}: Agentic
  knowledge refinement via reinforcement learning}.
\newblock \emph{arXiv preprint arXiv:2605.10488}.

\bibitem[{Jim{\'e}nez~Guti{\'e}rrez et~al.(2024)Jim{\'e}nez~Guti{\'e}rrez, Shu,
  Gu, Yasunaga, and Su}]{jimenezgutierrez2024hipporag}
Bernal Jim{\'e}nez~Guti{\'e}rrez, Yiheng Shu, Yu~Gu, Michihiro Yasunaga, and
  Yu~Su. 2024.
\newblock \href {https://arxiv.org/abs/2405.14831} {{HippoRAG}:
  Neurobiologically inspired long-term memory for large language models}.
\newblock In \emph{Advances in Neural Information Processing Systems
  (NeurIPS)}.

\bibitem[{Jim{\'e}nez~Guti{\'e}rrez et~al.(2025)Jim{\'e}nez~Guti{\'e}rrez, Shu,
  Qi, Zhou, and Su}]{jimenezgutierrez2025hipporag2}
Bernal Jim{\'e}nez~Guti{\'e}rrez, Yiheng Shu, Weijian Qi, Sizhe Zhou, and
  Yu~Su. 2025.
\newblock \href {https://arxiv.org/abs/2502.14802} {From {RAG} to memory:
  Non-parametric continual learning for large language models}.
\newblock In \emph{International Conference on Machine Learning (ICML)}.

\bibitem[{Karypis and Kumar(1998)}]{karypis1998fast}
George Karypis and Vipin Kumar. 1998.
\newblock \href {https://doi.org/10.1137/S1064827595287997} {A fast and high
  quality multilevel scheme for partitioning irregular graphs}.
\newblock \emph{SIAM Journal on Scientific Computing}, 20(1):359--392.

\bibitem[{Kim et~al.(2026)Kim, Yang, Hwang, Lee, and Lee}]{kim2026graphrefine}
Donghyun Kim, Hyeongjun Yang, Seokju Hwang, Kyong-Ho Lee, and Chanhee Lee.
  2026.
\newblock \href {https://doi.org/10.18653/v1/2026.acl-long.1353} {{LLM}s as
  knowledge graph refiners: Mitigating factual inconsistencies in generative
  knowledge extraction}.
\newblock In \emph{Proceedings of the 64th Annual Meeting of the Association
  for Computational Linguistics (Volume 1: Long Papers)}, pages 29358--29378.
  Association for Computational Linguistics.

\bibitem[{Kundu and Misra(1977)}]{kundu1977linear}
Sukhamay Kundu and Jayadev Misra. 1977.
\newblock \href {https://doi.org/10.1137/0206012} {A linear tree partitioning
  algorithm}.
\newblock \emph{SIAM Journal on Computing}, 6(1):151--154.

\bibitem[{Lewis et~al.(2020)Lewis, Perez, Piktus, Petroni, Karpukhin, Goyal,
  K\"{u}ttler, Lewis, Yih, Rockt\"{a}schel, Riedel, and Kiela}]{lewis2020rag}
Patrick Lewis, Ethan Perez, Aleksandra Piktus, Fabio Petroni, Vladimir
  Karpukhin, Naman Goyal, Heinrich K\"{u}ttler, Mike Lewis, Wen-tau Yih, Tim
  Rockt\"{a}schel, Sebastian Riedel, and Douwe Kiela. 2020.
\newblock \href
  {https://proceedings.neurips.cc/paper_files/paper/2020/file/6b493230205f780e1bc26945df7481e5-Paper.pdf}
  {Retrieval-augmented generation for knowledge-intensive {NLP} tasks}.
\newblock In \emph{Advances in Neural Information Processing Systems},
  volume~33, pages 9459--9474. Curran Associates, Inc.

\bibitem[{Li et~al.(2026)Li, Fu, Ai, Jiang, Wu, Wu, Zhao, Song, and
  He}]{li2026coevokg}
Zhaoyang Li, Zenghuang Fu, Qiuyuan Ai, Ping Jiang, Haoyu Wu, Minghui Wu, Chenxu
  Zhao, Jie Song, and Guannan He. 2026.
\newblock \href {https://arxiv.org/abs/2608.01904} {{CoEvoKG}: Co-evolving
  knowledge graphs with self-evolving search agents}.
\newblock \emph{Preprint}, arXiv:2608.01904.

\bibitem[{Lukes(1974)}]{lukes1974efficient}
J.~A. Lukes. 1974.
\newblock \href {https://doi.org/10.1147/rd.183.0217} {Efficient algorithm for
  the partitioning of trees}.
\newblock \emph{IBM Journal of Research and Development}, 18(3):217--224.

\bibitem[{Maharana et~al.(2024)Maharana, Lee, Tulyakov, Bansal, Barbieri, and
  Fang}]{maharana2024locomo}
Adyasha Maharana, Dong-Ho Lee, Sergey Tulyakov, Mohit Bansal, Francesco
  Barbieri, and Yuwei Fang. 2024.
\newblock \href {https://doi.org/10.18653/v1/2024.acl-long.747} {Evaluating
  very long-term conversational memory of {LLM} agents}.
\newblock In \emph{Proceedings of the 62nd Annual Meeting of the Association
  for Computational Linguistics (Volume 1: Long Papers)}, pages 13851--13870,
  Bangkok, Thailand. Association for Computational Linguistics.

\bibitem[{Maoliniyazi et~al.(2026)Maoliniyazi, Ma, and
  Meng}]{maoliniyazi2026kger}
Aishan Maoliniyazi, Chaohong Ma, and Xiaofeng Meng. 2026.
\newblock \href {https://doi.org/10.1109/icassp55912.2026.11463012} {{KGER}:
  Knowledge graph error detection and refinement with reinforcement learning}.
\newblock In \emph{ICASSP 2026 - 2026 IEEE International Conference on
  Acoustics, Speech and Signal Processing (ICASSP)}, page 2276–2280. IEEE.

\bibitem[{Misra et~al.(2026)Misra, Udandarao, Gupta, Kumar, Mukherjee, and
  Mutharaju}]{misra2026kgcqual}
Nipun Misra, Vikranth Udandarao, Aanchal Gupta, Yogender Kumar, Manuj
  Mukherjee, and Raghava Mutharaju. 2026.
\newblock \href {https://arxiv.org/abs/2607.10212} {{KGCQual}: An interpretable
  framework for evaluating the knowledge graph construction quality from text}.
\newblock \emph{Preprint}, arXiv:2607.10212.

\bibitem[{Mo et~al.(2025)Mo, Yu, Kazdan, Mpala, Yu, Kanatsoulis, and
  Koyejo}]{mo2025kggen}
Belinda Mo, Kyssen Yu, Joshua Kazdan, Proud Mpala, Lisa Yu, Charilaos~I.
  Kanatsoulis, and Sanmi Koyejo. 2025.
\newblock \href {https://openreview.net/forum?id=YyhRJXxbpi} {{KGG}en:
  Extracting knowledge graphs from plain text with language models}.
\newblock In \emph{The Thirty-ninth Annual Conference on Neural Information
  Processing Systems}.

\bibitem[{Paulheim(2017)}]{paulheim2017refinement}
Heiko Paulheim. 2017.
\newblock \href {https://doi.org/10.3233/SW-160218} {Knowledge graph
  refinement: A survey of approaches and evaluation methods}.
\newblock \emph{Semantic Web}, 8(3):489--508.

\bibitem[{Petroni et~al.(2019)Petroni, Rockt{\"a}schel, Riedel, Lewis, Bakhtin,
  Wu, and Miller}]{petroni2019lama}
Fabio Petroni, Tim Rockt{\"a}schel, Sebastian Riedel, Patrick Lewis, Anton
  Bakhtin, Yuxiang Wu, and Alexander Miller. 2019.
\newblock \href {https://doi.org/10.18653/v1/D19-1250} {Language models as
  knowledge bases?}
\newblock In \emph{Proceedings of the 2019 Conference on Empirical Methods in
  Natural Language Processing and the 9th International Joint Conference on
  Natural Language Processing ({EMNLP}-{IJCNLP})}, pages 2463--2473, Hong Kong,
  China. Association for Computational Linguistics.

\bibitem[{Pothen et~al.(1990)Pothen, Simon, and Liou}]{pothen1990partitioning}
Alex Pothen, Horst~D. Simon, and Kang-Pu Liou. 1990.
\newblock \href {https://doi.org/10.1137/0611030} {Partitioning sparse matrices
  with eigenvectors of graphs}.
\newblock \emph{SIAM Journal on Matrix Analysis and Applications},
  11(3):430--452.

\bibitem[{Rasmussen et~al.(2025)Rasmussen, Paliychuk, Beauvais, Ryan, and
  Chalef}]{rasmussen2025zep}
Preston Rasmussen, Pavlo Paliychuk, Travis Beauvais, Jack Ryan, and Daniel
  Chalef. 2025.
\newblock \href {https://arxiv.org/abs/2501.13956} {{Zep}: A temporal knowledge
  graph architecture for agent memory}.
\newblock \emph{Preprint}, arXiv:2501.13956.

\bibitem[{Saeedizade et~al.(2022)Saeedizade, Torabian, and
  Minaei-Bidgoli}]{saeedizade2022kgrefiner}
Mohammad~Javad Saeedizade, Najmeh Torabian, and Behrouz Minaei-Bidgoli. 2022.
\newblock \href {https://doi.org/10.18653/v1/2022.sustainlp-1.3} {{KGR}efiner:
  Knowledge graph refinement for improving accuracy of translational link
  prediction methods}.
\newblock In \emph{Proceedings of the Third Workshop on Simple and Efficient
  Natural Language Processing ({S}ustai{NLP})}, pages 10--16, Abu Dhabi, United
  Arab Emirates (Hybrid). Association for Computational Linguistics.

\bibitem[{Subagdja et~al.(2024)Subagdja, Shanthoshigaa, Wang, and
  Tan}]{subagdja2024refining}
Budhitama Subagdja, D.~Shanthoshigaa, Zhaoxia Wang, and Ah-Hwee Tan. 2024.
\newblock \href {https://doi.org/10.1145/3640313} {Machine learning for
  refining knowledge graphs: A survey}.
\newblock \emph{ACM Computing Surveys}, 56(6):1–38.

\bibitem[{Sun et~al.(2024{\natexlab{a}})Sun, Xu, Tang, Wang, Lin, Gong, Ni,
  Shum, and Guo}]{sun2024thinkongraph}
Jiashuo Sun, Chengjin Xu, Lumingyuan Tang, Saizhuo Wang, Chen Lin, Yeyun Gong,
  Lionel~M. Ni, Heung-Yeung Shum, and Jian Guo. 2024{\natexlab{a}}.
\newblock \href {https://arxiv.org/abs/2307.07697} {Think-on-graph: Deep and
  responsible reasoning of large language model on knowledge graph}.
\newblock In \emph{International Conference on Learning Representations
  (ICLR)}.

\bibitem[{Sun et~al.(2024{\natexlab{b}})Sun, Xu, Zha, Liu, and
  Dong}]{sun2024headtotail}
Kai Sun, Yifan Xu, Hanwen Zha, Yue Liu, and Xin~Luna Dong. 2024{\natexlab{b}}.
\newblock \href {https://doi.org/10.18653/v1/2024.naacl-long.18} {Head-to-tail:
  How knowledgeable are large language models ({LLM}s)? {A}.{K}.{A}. will
  {LLM}s replace knowledge graphs?}
\newblock In \emph{Proceedings of the 2024 Conference of the {N}orth {A}merican
  Chapter of the {A}ssociation for {C}omputational {L}inguistics: Human
  Language Technologies (Volume 1: Long Papers)}, pages 311--325, Mexico City,
  Mexico. Association for Computational Linguistics.

\bibitem[{Trivedi et~al.(2022)Trivedi, Balasubramanian, Khot, and
  Sabharwal}]{trivedi2022musique}
Harsh Trivedi, Niranjan Balasubramanian, Tushar Khot, and Ashish Sabharwal.
  2022.
\newblock \href {https://doi.org/10.1162/tacl_a_00475} {{MuSiQue}: Multihop
  questions via single-hop question composition}.
\newblock \emph{Transactions of the Association for Computational Linguistics},
  10:539--554.

\bibitem[{Tsang et~al.(2025)Tsang, Bai, Huang, Xiao, Zheng, Xu, Liu, and
  Song}]{tsang2025autographr1}
Hong~Ting Tsang, Jiaxin Bai, Haoyu Huang, Qiao Xiao, Tianshi Zheng, Baixuan Xu,
  Shujie Liu, and Yangqiu Song. 2025.
\newblock \href {https://arxiv.org/abs/2510.15339} {{AutoGraph-R1}: End-to-end
  reinforcement learning for knowledge graph construction}.
\newblock \emph{arXiv preprint arXiv:2510.15339}.

\bibitem[{Wang et~al.(2023)Wang, Kordi, Mishra, Liu, Smith, Khashabi, and
  Hajishirzi}]{wang2023selfinstruct}
Yizhong Wang, Yeganeh Kordi, Swaroop Mishra, Alisa Liu, Noah~A. Smith, Daniel
  Khashabi, and Hannaneh Hajishirzi. 2023.
\newblock \href {https://doi.org/10.18653/v1/2023.acl-long.754} {Self-instruct:
  Aligning language models with self-generated instructions}.
\newblock In \emph{Proceedings of the 61st Annual Meeting of the {A}ssociation
  for {C}omputational {L}inguistics (Volume 1: Long Papers)}, pages
  13484--13508, Toronto, Canada. Association for Computational Linguistics.

\bibitem[{Xu et~al.(2025)Xu, Liang, Mei, Gao, Tan, and Zhang}]{xu2025amem}
Wujiang Xu, Zujie Liang, Kai Mei, Hang Gao, Juntao Tan, and Yongfeng Zhang.
  2025.
\newblock \href {https://openreview.net/forum?id=FiM0M8gcct} {{A-Mem}: Agentic
  memory for {LLM} agents}.
\newblock In \emph{The Thirty-ninth Annual Conference on Neural Information
  Processing Systems}.

\bibitem[{Yang et~al.(2026)Yang, Zhou, Xiao, Dong, Zhuang, Zhang, Wang, Hong,
  Yuan, Xiang, Chen, Zhou, Zhang, Liu, Su, Wang, Chang, and
  Huang}]{yang2026graphmemory}
Chang Yang, Chuang Zhou, Yilin Xiao, Su~Dong, Luyao Zhuang, Yujing Zhang, Zhu
  Wang, Zijin Hong, Zheng Yuan, Zhishang Xiang, Shengyuan Chen, Huachi Zhou,
  Qinggang Zhang, Ninghao Liu, Jinsong Su, Xinrun Wang, Yi~Chang, and Xiao
  Huang. 2026.
\newblock \href {https://arxiv.org/abs/2602.05665} {Graph-based agent memory:
  Taxonomy, techniques, and applications}.
\newblock \emph{Preprint}, arXiv:2602.05665.

\bibitem[{Yang et~al.(2018)Yang, Qi, Zhang, Bengio, Cohen, Salakhutdinov, and
  Manning}]{yang2018hotpotqa}
Zhilin Yang, Peng Qi, Saizheng Zhang, Yoshua Bengio, William Cohen, Ruslan
  Salakhutdinov, and Christopher~D. Manning. 2018.
\newblock \href {https://doi.org/10.18653/v1/D18-1259} {{HotpotQA}: A dataset
  for diverse, explainable multi-hop question answering}.
\newblock In \emph{Proceedings of the 2018 Conference on Empirical Methods in
  Natural Language Processing}, pages 2369--2380, Brussels, Belgium.
  Association for Computational Linguistics.

\bibitem[{Yao et~al.(2019)Yao, Mao, and Luo}]{yao2019kgbert}
Liang Yao, Chengsheng Mao, and Yuan Luo. 2019.
\newblock \href {https://arxiv.org/abs/1909.03193} {{KG-BERT}: {BERT} for
  knowledge graph completion}.
\newblock \emph{Preprint}, arXiv:1909.03193.

\bibitem[{Zhang and Soh(2024)}]{zhang2024edc}
Bowen Zhang and Harold Soh. 2024.
\newblock \href {https://doi.org/10.18653/v1/2024.emnlp-main.548} {Extract,
  define, canonicalize: An {LLM}-based framework for knowledge graph
  construction}.
\newblock In \emph{Proceedings of the 2024 Conference on Empirical Methods in
  Natural Language Processing}, pages 9820--9836, Miami, Florida, USA.
  Association for Computational Linguistics.

\bibitem[{Zhao et~al.(2025{\natexlab{a}})Zhao, Wu, Yue, Wu, Xu, Yue, Lin, Wang,
  Wu, Zheng, and Huang}]{zhao2025absolutezero}
Andrew Zhao, Yiran Wu, Yang Yue, Tong Wu, Quentin Xu, Yang Yue, Matthieu Lin,
  Shenzhi Wang, Qingyun Wu, Zilong Zheng, and Gao Huang. 2025{\natexlab{a}}.
\newblock \href {https://openreview.net/forum?id=neZSGqhxDa} {Absolute zero:
  Reinforced self-play reasoning with zero data}.
\newblock In \emph{The Thirty-ninth Annual Conference on Neural Information
  Processing Systems}.

\bibitem[{Zhao et~al.(2025{\natexlab{b}})Zhao, Li, Zhang, Cheng, and
  Xu}]{zhao2025trail}
Xinkui Zhao, Haode Li, Yifan Zhang, Guanjie Cheng, and Yueshen Xu.
  2025{\natexlab{b}}.
\newblock \href {https://arxiv.org/abs/2508.04474} {{TRAIL}: Joint inference
  and refinement of knowledge graphs with large language models}.
\newblock \emph{Preprint}, arXiv:2508.04474.

\end{thebibliography}
